\documentclass[
  draft,
]{agujournal2025}

\usepackage{amssymb}
\usepackage{amsmath}
\usepackage{booktabs}
\usepackage{multirow}
\usepackage{array}
\usepackage{xurl}
\usepackage[final]{pdfpages}

\definecolor{WRRTableGray}{RGB}{235,238,244}

\begin{document}

%\journalname{Water Resources Research}

% Your title can be multiple lines long.
\title{TG-PFT: A Topography-Guided Progressive Focused Transformer for Flood Map Downscaling}

% \authors{%
%                   Your First Author Name\affil{their author footnote number, e.g., 1 or 1,2}\thanks{their additional affilation address and/or funding information},
% 	          % Repeat the above for each author, with commas between authors, e.g.:
%                   Your Second Author Name\affil{their author footnote number, e.g., 2 or 2,3}\thanks{their affiliation address and/or funding information}
% 	      }
\authors{%
\mbox{Zihao Luo}\affil{1},
\mbox{Zhonghou Xu}\affil{2},
\mbox{Conrad Zorn}\affil{1},
\mbox{Emily M. Lane}\affil{3},
\mbox{Trevor Carey-Smith}\affil{4},
\mbox{Jingfeng Zhang}\affil{5,6},
\mbox{Yifan Yang}\affil{7,1}
}      

% Repeat for all authors:	      
% \affiliation{1}{their affiliation when they (co-)wrote the paper} % First argument is their footnote number, as above.
\affiliation{1}{Department of Civil and Environmental Engineering, University of Auckland, Auckland, New Zealand}
\affiliation{2}{Earth Sciences New Zealand, Hamilton, New Zealand}
\affiliation{3}{Earth Sciences New Zealand, Christchurch, New Zealand}
\affiliation{4}{Earth Sciences New Zealand, Wellington, New Zealand}
\affiliation{5}{Institute of Trustworthy Embodied AI, Fudan University, Shanghai, China}
\affiliation{6}{Shanghai Key Laboratory of Multimodal Embodied AI, Shanghai, China}
\affiliation{7}{State Key Laboratory of Water Resources Engineering and Management,\\ Wuhan University, Wuhan, China}

% Corresponding author. Do not prepend with ``SI Corresponding author: '' in published version.
% \authoraddr{%
%                       % e.g., their full name, their department, their academic institution, their building, their City, State, Zip, Country. (theiremail\@ their institution)
%                       Corresponding author name, address, etc.
%                    }
\correspondingauthor{Zhonghou Xu}{zhonghou.xu@earthsciences.nz}
\authoraddr{Zhonghou Xu, zhonghou.xu@earthsciences.nz}

\authorrunninghead{Ignored.} % Ignored.

% Key points.  
%   Takes three arguments.  Remember to specifiy them all, using {} for no item.
%
\keypoints%
% {}{}{}
%    % First key point, etc.
    {A new flood map downscaling model with multi-scale topographic guidance and training focused on flooded cells is proposed}
    {The proposed model accurately reproduces fine-grid flood maps of water depth and flow velocities and outperforms three existing models}
    % {Increasing the downscaling factor increases the speed-up to approximately 145 times that of the fine-grid simulation, without compromising performance}
    % {Increasing the downscaling factor from 2 to 16 increases the speed-up over the fine-grid simulation from about 3 to 145 times without compromising performance}
    {From a downscaling factor of 2 to 16, the speed-up over the fine-grid simulation rises from 3 to 145 times without compromising performance}
%    {Summarize the main points and conclusions of the article}
%    {Each must be 140 characters or fewer with no special characters or punctuation and must be complete sentences}

% Call after \authors.

% Title running heads will be ignored, too:
\titlerunninghead{Ignored.}

% Key points was here

\maketitle

% Two options for abstracts: one with an abstract only and one with a plain language summary included.
%
%\begin{abstract}
%    Abstract text body.
%\end{abstract}

% \bigskip  % Remove; for demo purposes only.
% OR:

\begin{abstract}
    Flood warning and emergency response require timely, accurate, and spatially detailed flood maps.
    Fine-grid hydrodynamic simulations provide such maps but are computationally expensive.
    Coarse-grid simulations are faster but less accurate and lack spatial detail.
    Flood map downscaling addresses this trade-off by refining coarse-grid flood maps onto a fine grid.
    Recent studies use deep learning models from image super-resolution to learn this refinement.
    However, these studies do not fully exploit the fine-grid topography as guidance and overlook the severe imbalance between dry and flooded cells.
    We therefore propose the Topography-Guided Progressive Focused Transformer (TG-PFT) with multi-scale topographic guidance, which fuses the fine-grid topography at every scale during upsampling.
    To mitigate the imbalance between dry and flooded cells, we introduce an ordinal classification term and severity-balanced sampling.
    TG-PFT is trained on 18 flood scenarios forced by spatially and temporally varying design rainfall and a mean high water spring tide in the Gisborne catchment, New Zealand, and evaluated on six other scenarios and Ex-Tropical Cyclone Gabrielle.
    Results show that TG-PFT accurately reproduces the flooded extent and the values of the fine-grid water depth and flow velocities, while outperforming three existing flood map downscaling models.
    From a downscaling factor of 2 to 16, the speed-up over the fine-grid simulation rises from 2.78 to 144.79 with no observed decline in performance.
    We release the paired coarse- and fine-grid flood maps of the water depth and the flow velocities at four downscaling factors as a public benchmark to advance research on flood map downscaling.
     \begin{plainlanguagesummary}
            To warn people about floods, we must know quickly where water will go, how deep it will be, and how fast it will flow.
            Flood simulations with computational cells a few meters wide can capture flooded buildings, roads, and fine-scale topography, but take many hours. 
            Larger cells reduce simulation time, but lose these details.
            Flood map downscaling refines the coarse map of a fast simulation into a more detailed one, like increasing the resolution of a photo.
            Recent studies do this with deep learning, and we improve it in two ways.
            First, our model incorporates detailed catchment topographic features throughout the refinement, ensuring the terrain continues to guide where water flows, rather than using it only at the start.
            Second, most cells in a flood map are dry, so models trained on these maps can overlook flooded areas.
            We address this by training our model to focus more on flooded cells.
            In the Gisborne catchments, New Zealand, the model accurately reproduces water depth and flow velocity, outperforming three existing models, including simulations of the recent Cyclone Gabrielle.
            With the largest cells of 128 m, downscaling to 8 m is up to about 145 times faster than the detailed simulation.
            % Hydrodynamic models calculate how water moves between the cells of a grid.
            % Computational cells a few meters wide can capture flooded buildings, roads, and fine-scale topography, but the simulation takes many hours.
            % Larger cells reduce simulation time, but lose these important details, smoothing out the terrain and obscuring features.
            % Flood map downscaling runs a fast simulation and refines its coarse map into a more detailed one, much like increasing the resolution of a photo.
            % Downscaling 128 m cells to 8 m is about 145 times faster than the detailed simulation.
            % We share our data to support future research. 
     \end{plainlanguagesummary}
     %
     % Do not put more abstract text body here!
\end{abstract}

\section{Introduction}
\label{sec:Introduction}

Flooding is one of the most frequent and damaging natural hazards worldwide~\cite{delforge2025dat} and one of the costliest in Aotearoa New Zealand~\cite{crawford2022standardised}.
In February 2023, Ex-Tropical Cyclone Gabrielle struck the country, causing 11 deaths and nearly 2000 injuries~\cite{wilson2023cyclone} and leaving more than 400 buildings uninhabitable~\cite{pelmard2026regional}.
Insurance claims amounted to nearly NZ\$1.8 billion~\cite{ICNZ2024Claims,pelmard2026regional}, and Hawke's Bay and Tair\={a}whiti, the most heavily affected regions, accounted for close to 70\% of total claims~\cite{ICNZ2023Payouts}.
In Tair\={a}whiti, which includes the city of Gisborne, the flooding destroyed eight bridges, seriously damaged 54 others, and cut off road access throughout~\cite{GDCRecoveryReport1_2023}.
Timely emergency measures such as flood warning, evacuation, and traffic management can reduce such impacts, but all depend on the answers to three questions: where the flooding will occur, how severe it will be, and how long it will last~\cite{he2023deep}.
Answering these questions places high demands on the efficiency, accuracy, and spatial resolution of flood forecasting.

High-resolution flood maps are produced by physically based hydrodynamic models on fine grids with cells a few meters wide~\cite{harang2026flood}.
A fine-grid simulation of large catchments is computationally expensive because it requires a fine spatial discretization, small time steps for stability, and the repeated solution of large numerical systems~\cite{behroozi2026physically}.
It is too slow for real-time forecasting~\cite{he2023deep,bryant2024resolution}, and even more so for an ensemble to capture the uncertainty of the forecast~\cite{cloke2009ensemble}.
A coarse-grid simulation is fast enough, but its flood maps tend to misrepresent the flooded extent and the water depth~\cite{bryant2024resolution} and lack the spatial detail needed for decision making, such as which buildings are flooded, which roads are cut, and where to evacuate.
Therefore, flood forecasting needs an approach that produces fine-grid flood maps at the computational cost of a coarse-grid simulation.

Flood map downscaling meets this need by refining the flood maps simulated by a hydrodynamic model on a coarse grid onto the fine grid~\cite{schumann2014downscaling,he2023deep,bryant2024resolution}.
% Flood map downscaling meets this need by running a hydrodynamic model on a coarse grid and then refining the results onto the fine grid~\cite{schumann2014downscaling,he2023deep,bryant2024resolution}.
% Early methods~\cite{schumann2014downscaling,sampson2015high,rucker2021downscaling} performed this refinement with predefined hydraulic rules such as mass conservation, and recent studies~\cite{he2023deep,song2025swinflood,song2026enhancing,neo2026flood} instead use deep learning models to learn through image super-resolution.
Early methods~\cite{schumann2014downscaling,sampson2015high,rucker2021downscaling} performed this refinement with predefined hydraulic rules such as mass conservation.
Recent studies~\cite{he2023deep,song2025swinflood,song2026enhancing,neo2026flood} instead use deep learning models from image super-resolution to learn the refinement.
From the perspective of computer vision, flood map downscaling is a guided super-resolution problem, in which a low-resolution image is refined under the guidance of a high-resolution image of the same scene.
For example, in environmental mapping, a high-resolution satellite image guides the super-resolution of a low-resolution tree height map~\cite{lutio2019guided}.
In flood map downscaling, the fine-grid topography guides the refinement of the coarse-grid flood map, not as another observation of the flood, but as a physical control on it, governing where the water collects and how fast it moves~\cite{he2023deep}.

Despite the rapid development of deep learning for flood map downscaling, several gaps remain in recent studies.
First, by controlling the wet-dry interfaces and the channelized flow, the fine-grid topography can help the refinement preserve both local fidelity and global consistency~\cite{behroozi2026physically}.
The deep learning models of recent flood map downscaling studies utilize it only once, at the input~\cite{he2023deep,yin2024fast,song2025rapid,song2025swinflood,herath2025subgrid,song2026enhancing,neo2026flood}, or not at all~\cite{choi2025flo,shen2026attention}, and thus do not fully exploit it as guidance.
Second, the flooded cells often occupy only a small fraction of a catchment-wide flood map~\cite{choi2025flo,silwal2026comprehensive}, so the data are severely imbalanced between the dry and the flooded cells.
A deep learning model trained on such imbalanced data is biased toward the dry majority and neglects the flooded cells~\cite{he2009learning,johnson2019survey}, a challenge well documented in flood mapping~\cite{silwal2026comprehensive} and precipitation downscaling~\cite{wang2022customized,singh2026correcting}.
By contrast, this imbalance has not been explicitly explored in flood map downscaling.
Third, most of the recent studies train their deep learning models on spatially uniform rainfall~\cite{he2023deep,song2025rapid,song2025swinflood,song2026enhancing,shen2026attention}, which is valid for small catchments, but is often not realistic for large catchments covering thousands of square kilometers.
Finally, several of them evaluate their models primarily with metrics aggregated over all cells~\cite{yin2024fast,herath2025subgrid,song2026enhancing,neo2026flood}, which can conceal local failures even when the aggregate score is high~\cite{behroozi2026physically}.

In this study, we propose a flood mapping framework in which a physically based hydrodynamic model, here BG-Flood~\cite{bosserelle2022bg}, is run on a coarse grid and the results are refined onto the fine grid by a deep learning model, the Topography-Guided Progressive Focused Transformer (TG-PFT).
We build TG-PFT on SwinIR~\cite{liang2021swinir} and PFT~\cite{long2025progressive} and introduce multi-scale topographic guidance, through which the fine-grid topography is fused at every scale between the coarse and the fine grid during the refinement.
% To address the imbalance between the dry and the flooded cells, we combine the mean absolute error with an ordinal classification term, a binary cross-entropy at each flooding severity level, in the loss function.
To address the imbalance between dry and flooded cells, we combine the mean absolute error with an ordinal classification term in the loss function.
The former penalizes errors in the predicted values, and the latter classifies each cell into levels of flooding severity.
We further select the training samples using severity-balanced sampling instead of uniform random sampling.

% We conduct experiments in the Gisborne catchment, where 24 flood scenarios are simulated by BG-Flood on the fine and coarse grids.
We conduct experiments in the Waipaoa, Waimat\={a}, and Taruheru catchments around the city of Gisborne, hereafter the Gisborne catchments, where 24 flood scenarios are simulated by BG-Flood on the fine and coarse grids.
The flood scenarios are forced by spatially and temporally varying design rainfall of return periods from 2 to 1000 years and by a time-varying mean high water spring tide.
TG-PFT is then trained and validated on 18 of these flood scenarios and evaluated on the other 6 and on Cyclone Gabrielle, both over all cells and at each flooding severity level.
Our experiments demonstrate that TG-PFT accurately refines the water depth and the flow velocities from the coarse-grid flood map onto the fine grid, with a critical success index (CSI) of 0.766--0.908 and 0.602--0.815, a Nash-Sutcliffe efficiency (NSE) of 0.804--0.985 and 0.684--0.925, and a root mean square error (RMSE) of 0.056--0.154~m and 0.033--0.070~m/s, respectively.
TG-PFT also outperforms three existing flood map downscaling models of different architectures, UNet~\cite{he2023deep}, SwinFlood~\cite{song2025swinflood}, and RSwinUNet~\cite{song2026enhancing}, on the 100-year flood scenario and on Cyclone Gabrielle under the same experimental setting.
We further show that each component of TG-PFT contributes to its downscaling performance.
Moreover, at a downscaling factor of 16, the framework runs about 145 times faster than the fine-grid simulation without compromising the downscaling performance.
Our key contributions are as follows: 
\begin{itemize}
    \item TG-PFT, a flood map downscaling model with multi-scale topographic guidance.
    
    \item The use of an ordinal classification term and severity-balanced sampling to address the imbalance between dry and flooded cells in flood map downscaling.

    \item An evaluation of TG-PFT by flooding severity level, time step, and topography, beyond metrics aggregated over all cells.
    % \item A comparative study of existing flood map downscaling models with different architectures under the same experimental setting.

    \item A public benchmark dataset of paired coarse- and fine-grid flood maps of the water depth and the flow velocities in the $x$ and $y$ directions at four downscaling factors, simulated by BG-Flood under spatially and temporally varying design rainfall and a time-varying mean high water spring tide.
\end{itemize}

\section{Related Work}
\label{sec:RelatedWork}

\subsection{Flood Map Downscaling}
\label{subsec:FloodMapDownscaling}

Flood map downscaling refines coarse-grid flood maps onto a fine grid and, combined with the coarse-grid simulation, serves as a surrogate for the fine-grid simulation~\cite{fraehr2022upskilling,song2026enhancing}.
% Flood map downscaling refines coarse-grid flood maps onto a fine grid and thereby serves as a surrogate for the fine-grid simulation~\cite{fraehr2022upskilling,song2026enhancing}.
Early studies post-processed the coarse-grid flood maps with the fine-grid digital elevation model (DEM) to obtain the fine-grid water depth~\cite{schumann2014downscaling,sampson2015high}.
Subsequent studies introduced hydraulic rules, such as the head loss due to friction~\cite{rucker2021downscaling} and the horizontal projection of the water surface~\cite{bryant2024resolution}, to extend the flooding beyond the coarse-grid flooded extent.
Other studies used classical machine learning models, such as artificial neural networks~\cite{carreau2021pca} and sparse Gaussian processes~\cite{fraehr2022upskilling,fraehr2023development,fraehr2024assessment,tan2025efficient}, to learn the refinement from paired coarse- and fine-grid simulations.

In recent years, a range of deep learning models have been used for flood map downscaling, as summarized in Table~\ref{tab:relatedmodels}.
By the architecture they are built on, they fall into four families: UNets, post-upsampling models, Swin Transformer UNets, and latent diffusion models.
Most of them are built on UNet~\cite{ronneberger2015u}, with residual blocks~\cite{he2023deep,yin2024fast}, dense blocks~\cite{song2025rapid}, attention modules~\cite{herath2025subgrid,shen2026attention}, or adversarial training~\cite{yin2024fast,shen2026attention}.
FLO-SR~\cite{choi2025flo} and SwinFlood~\cite{song2025swinflood} are built on EDSR~\cite{lim2017enhanced} and SwinIR~\cite{liang2021swinir}, respectively, two post-upsampling super-resolution models that extract features at the input resolution and upsample them at the end~\cite{wang2020deep}.
RSwinUNet~\cite{song2026enhancing} is a residual variant of Swin-Unet~\cite{cao2022swin}, which is built with Swin Transformer~\cite{liu2021swin}.
The models of these three families are deterministic, giving one prediction for each input.
Flood-LDM~\cite{neo2026flood}, in contrast, is a probabilistic generative model built on the latent diffusion model~\cite{rombach2022high}, which produces its prediction through a sequence of denoising steps.
Our proposed TG-PFT is also a deterministic model.
Therefore, Section~\ref{subsec:ComparisonwithExistingDownscalingModels} compares TG-PFT with UNet~\cite{he2023deep}, SwinFlood~\cite{song2025swinflood}, and RSwinUNet~\cite{song2026enhancing}, one model from each of the three deterministic families.

\begin{table}[!t]
\centering
\renewcommand{\arraystretch}{1.15}
\setlength{\tabcolsep}{2pt}
\setlength{\fboxsep}{4pt}
\begin{minipage}{\dimexpr\linewidth-2\fboxsep\relax}
\setlength{\abovecaptionskip}{2pt}
\caption{
Deep learning models of recent flood map downscaling studies.
$L_1$ and $L_2$ are the mean absolute and the mean squared errors, and n.s. means not stated in the study.
GAN is a generative adversarial network, TWI the topographic wetness index, AOI the area of interest, and IDF intensity-duration-frequency.
}
\label{tab:relatedmodels}
\centering
\fontsize{7.5}{9}\selectfont
\begin{tabular}{@{}>{\raggedright\arraybackslash}p{50pt}>{\raggedright\arraybackslash}p{58pt}>{\raggedright\arraybackslash}p{82pt}>{\raggedright\arraybackslash}p{54pt}>{\raggedright\arraybackslash}p{62pt}>{\raggedright\arraybackslash}p{63pt}@{}}
\toprule
\multicolumn{1}{@{}>{\raggedright\arraybackslash}m{50pt}}{\textbf{Model}} &
\multicolumn{1}{>{\raggedright\arraybackslash}m{58pt}}{\textbf{Architecture}} &
\multicolumn{1}{>{\raggedright\arraybackslash}m{82pt}}{\textbf{Fine-grid topographic features}} &
\multicolumn{1}{>{\raggedright\arraybackslash}m{54pt}}{\textbf{Loss\newline function}} &
\multicolumn{1}{>{\raggedright\arraybackslash}m{62pt}}{\textbf{Study area}} &
\multicolumn{1}{>{\raggedright\arraybackslash}m{63pt}@{}}{\textbf{Training rainfall}} \\
\midrule
\multicolumn{6}{@{}l}{\textbf{UNets}} \\
\citeA{he2023deep} & UNet with residual units & Elevation, slope, building coverage, catchment area & $L_2$ & Eastern Hong Kong, 352.2~km$^2$ & Uniform and constant \\
\citeA{yin2024fast} & UNet with residual blocks; UNet generator and a discriminator (GAN) & Elevation, slope & UNet: n.s.; GAN: $L_2$~+ adversarial & Downstream Miami River, n.s. & None (inflow hydrographs and tides) \\
DenseUNet \cite{song2025rapid} & UNet with dense blocks & Elevation, slope, TWI, land use & $L_1$ & Upper Shenzhen River, 19~km$^2$ & Uniform and constant design rainfall \\
SGUnet \cite{herath2025subgrid} & UNet with attention blocks & DEM & $L_2$ & Three Australian catchments, 760--1197~km$^2$ & Rain-on-grid in one catchment, inflows in all three \\
CBAM-GAN \cite{shen2026attention} & UNet generator with attention modules and a discriminator (GAN) & None & Smooth $L_1$~+ adversarial~+ perceptual~+ total variation~+ empty-region & Central Shanghai, about 114~km$^2$ & Design rainfall from one intensity formula \\
\midrule
\multicolumn{6}{@{}l}{\textbf{Post-upsampling models}} \\
FLO-SR \cite{choi2025flo} & EDSR-based & None & $L_1$ & Houston, about 100 by 65~km; Portland, about 9~km$^2$ & One historical event per city \\
SwinFlood \cite{song2025swinflood} & SwinIR-based & DEM, land use, slope, aspect, TWI & $L_2$ & Upper Shenzhen River, n.s. & Design rainfall from IDF curves \\
\midrule
\multicolumn{6}{@{}l}{\textbf{Swin Transformer UNets}} \\
RSwinUNet \cite{song2026enhancing} & Residual Swin-Unet & DEM, DEM minus its local mean, slope, aspect, TWI, drainage & $L_1$ & Upper Shenzhen River, 19~km$^2$; Richmond River, 1361.3~km$^2$ & Synthetic rainfall \\
\midrule
\multicolumn{6}{@{}l}{\textbf{Latent diffusion models}} \\
Flood-LDM \cite{neo2026flood} & Latent diffusion model & DEM & $L_2$ & As SGUnet & As SGUnet \\
\midrule
\multicolumn{6}{@{}l}{\textbf{This study}} \\
TG-PFT & PFT with multi-scale topographic guidance & DEM, roughness length, slope, aspect, TWI, AOI mask & $L_1$~+ ordinal classification term & Gisborne catchments, 2652~km$^2$ & Spatially and temporally varying design rainfall \\
\bottomrule
\end{tabular}
\end{minipage}%
\end{table}

\subsection{Image Super-Resolution}
\label{subsec:ImageSuperResolution}

Single-image super-resolution reconstructs a high-resolution image from a low-resolution one.
SRCNN~\cite{dong2015image} pioneered deep learning for this task with a convolutional neural network.
% Convolutional neural networks then became much deeper with residual learning~\cite{kim2016accurate,lim2017enhanced} and added channel attention~\cite{zhang2018image}.
Convolutional neural networks then grew to many more layers with residual learning~\cite{kim2016accurate,lim2017enhanced} and added channel attention~\cite{zhang2018image}.
SwinIR~\cite{liang2021swinir} adopted Swin Transformer~\cite{liu2021swin} to capture long-range dependencies beyond the narrow receptive fields of convolutions.
% Subsequent studies drew on information from a wider spatial range, by combining channel attention with window-based self-attention~\cite{chen2023activating}, by adding a token dictionary that provides global information~\cite{zhang2024transcending}, or by constructing local and global graphs over image pixels~\cite{tian2024image}.
Subsequent studies further enlarged the receptive field within the input image, by combining channel attention with window-based self-attention~\cite{chen2023activating}, by adding a token dictionary that provides global information~\cite{zhang2024transcending}, or by constructing local and global graphs over image pixels~\cite{tian2024image}.
PFT~\cite{long2025progressive} links the attention maps of successive layers to focus the attention on the most relevant features and filters out the irrelevant ones before computing similarities, which allows larger windows at a comparable computational cost.

% Compared with single-image super-resolution, the key question in guided super-resolution is how to exploit the guidance image, a high-resolution observation of the same scene~\cite{lutio2019guided,zhong2023guided}.
Compared with single-image super-resolution, the key question in guided super-resolution is how to exploit the guidance image, an additional high-resolution image of the same scene~\cite{lutio2019guided,zhong2023guided}.
Early methods filtered the low-resolution image according to the edges of the guidance image~\cite{kopf2007joint,he2012guided,ferstl2013image}.
Deep learning models then fused the guidance features either once~\cite{li2016deep} or at every scale of the upsampling~\cite{hui2016depth}, and later adaptively for each pixel~\cite{kim2021deformable} or through progressive aggregation~\cite{ye2020pmbanet}.
Subsequent models selected which structures of the guidance image to transfer, using frequency components~\cite{he2021towards,zhao2022discrete}, attention~\cite{yuan2023recurrent}, or gradients~\cite{wang2024sgnet}.
In flood map downscaling, the guidance image is the fine-grid topography, a physical control on the flood rather than another observation of it~\cite{hawker2018perspectives}.
We accordingly build TG-PFT with multi-scale topographic guidance, which, like MSG-Net~\cite{hui2016depth}, fuses the guidance features at every scale of the upsampling.

\section{Methodology}
\label{sec:Methodology}

The proposed flood mapping framework produces high-resolution flood maps with two models.
A hydrodynamic model, here BG-Flood, is run on a coarse grid, and a deep learning model, TG-PFT, then refines each coarse-grid flood map onto a fine grid.
Each flood map is a snapshot of the flood at one output time step of the hydrodynamic model, rather than the maximum over the whole simulation.
TG-PFT takes only the simulated flood maps from the hydrodynamic model, so BG-Flood can be replaced by any hydrodynamic model that simulates the water depth and the flow velocities.

\begin{figure}[!t]
    % \begin{fullwidth}
    \centering
    \includegraphics[width=\textwidth]{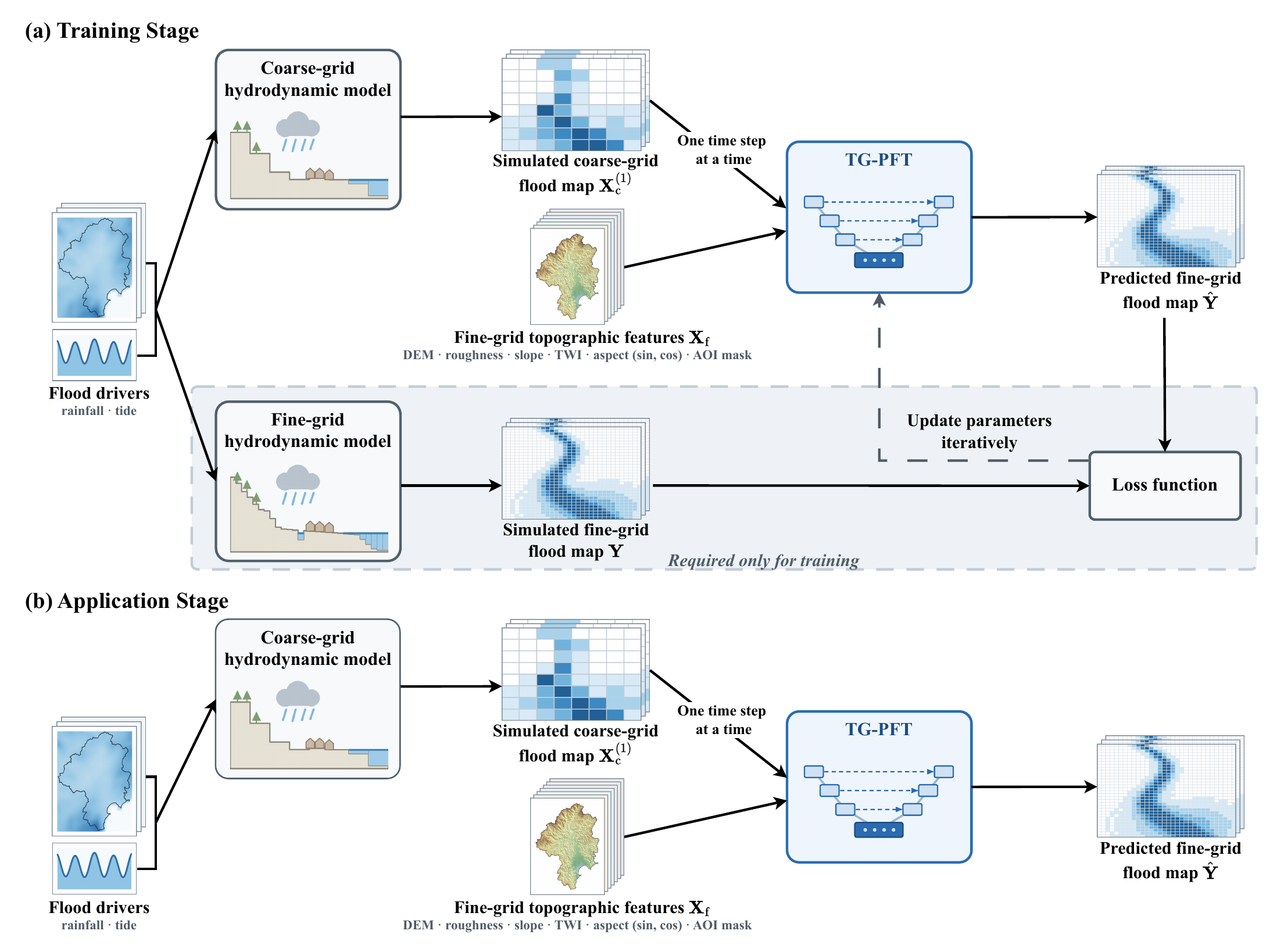}
    \caption{
    Overview of the proposed flood mapping framework.
    (a) Training stage, in which TG-PFT is trained on pairs of coarse- and fine-grid flood maps simulated by the hydrodynamic model under the same flood drivers.
    (b) Application stage, in which only the coarse-grid simulation is run, and the trained TG-PFT predicts the fine-grid flood map.
    Solid arrows denote the flow of data, and the dashed arrow denotes the iterative update of the model parameters during training.
    The symbols are defined in Section~\ref{subsec:FrameworkOverview}.
    }
    \label{fig:1Framework}
    % \end{fullwidth}
\end{figure}

\subsection{Framework Overview}
\label{subsec:FrameworkOverview}

The framework separates the production of a high-resolution flood map into two sub-tasks.
The first, performed by the hydrodynamic model on the coarse grid, is to simulate the flooding process resulting from the flood drivers, which are rainfall and tide in this study (Section~\ref{subsec:FloodScenariosandHydrodynamicSimulation}).
The second, performed by TG-PFT, is flood map downscaling, which recovers the spatial detail unresolved by the coarse grid.
The coarse-grid simulation represents topography with reduced ponding areas and flattened slopes, so its flood map may correspond to many different fine-grid flood maps~\cite{he2023deep}.
The fine-grid topography helps narrow down these possibilities, as it is a key factor in both the flooded extent and the values of the flood variables~\cite{hawker2018perspectives,he2023deep}.
Flood map downscaling is therefore a guided super-resolution problem, in which the coarse-grid flood map is refined under the guidance of the fine-grid topographic features.

The framework operates in two stages, shown in Figure~\ref{fig:1Framework}.
In the training stage, the hydrodynamic model is run under the same flood drivers on both the coarse and the fine grid, producing a pair of flood maps at each output time step.
TG-PFT is trained on these pairs, with the fine-grid flood map of each pair as the target.
In the application stage, only the coarse-grid simulation is run, and the trained TG-PFT predicts a fine-grid flood map from each coarse-grid flood map.
The fine-grid simulation is therefore required only for training.
Flood maps produced by the hydrodynamic model are referred to as simulated, and those produced by TG-PFT as predicted.

TG-PFT takes two inputs, one on the coarse grid and one on the fine grid.
The coarse-grid input, $\mathbf{X}_\mathrm{c} \in \mathbb{R}^{C_\mathrm{c} \times h \times w}$, has $C_\mathrm{c}$ channels (stacked maps, one per variable) on the $h \times w$ cells of the coarse grid.
Its first channel, $\mathbf{X}_\mathrm{c}^{(1)}$, is the simulated coarse-grid flood map of the flood variable to be downscaled, and its other channels are variables that support the downscaling, such as the DEM.
The fine-grid input, $\mathbf{X}_\mathrm{f} \in \mathbb{R}^{C_\mathrm{f} \times H \times W}$, holds $C_\mathrm{f}$ topographic features on the $H \times W$ cells of the fine grid.
The channels of both inputs are given in Section~\ref{subsec:DatasetConstruction}.
The two grids cover the same domain and are related by the downscaling factor $s$, with $H = sh$ and $W = sw$.
The output of TG-PFT, $\hat{\mathbf{Y}} \in \mathbb{R}^{1 \times H \times W}$, is the predicted fine-grid flood map of the same flood variable, and the target, $\mathbf{Y}$, is the simulated fine-grid flood map of that variable.
The flood variables are the water depth, the flow velocity in the $x$ direction, and the flow velocity in the $y$ direction.
Here, $x$ and $y$ are the horizontal coordinates, and the two flow velocities are positive toward the east and the north, respectively.
Three TG-PFTs are trained independently, one for each flood variable, as in~\citeA{he2023deep} and~\citeA{song2025swinflood}.

% Let $\mathbf{X}_\mathrm{c} \in \mathbb{R}^{C_\mathrm{c} \times h \times w}$ denote a simulated coarse-grid flood map at a single time step and $\mathbf{X}_\mathrm{f} \in \mathbb{R}^{C_\mathrm{f} \times H \times W}$ the fine-grid topographic features, where $C_\mathrm{c}$ and $C_\mathrm{f}$ are the numbers of channels, and $h \times w$ and $H \times W$ the numbers of cells on the coarse and fine grids.
% The two grids cover the same domain and are related by the downscaling factor $s$, with $H = sh$ and $W = sw$.
% The first channel of $\mathbf{X}_\mathrm{c}$, $\mathbf{X}_\mathrm{c}^{(1)}$, holds the flood variable that TG-PFT predicts.
% The other channels of $\mathbf{X}_\mathrm{c}$ and the channels of $\mathbf{X}_\mathrm{f}$ are given in Section~\ref{subsec:DatasetConstruction}.
% The output of TG-PFT is the predicted fine-grid flood map of one flood variable, $\hat{\mathbf{Y}} \in \mathbb{R}^{1 \times H \times W}$, and the training target $\mathbf{Y}$ is the simulated fine-grid flood map of the same variable.
% The flood variables are the water depth, the flow velocity in the $x$ direction, and the flow velocity in the $y$ direction.
% Here, $x$ and $y$ are the two horizontal directions of the grid.
% A separate TG-PFT is trained for each.

TG-PFT independently downscales the coarse-grid flood map at each output time step of the hydrodynamic model, as shown in Figure~\ref{fig:1Framework}.
The symbols $\mathbf{X}_\mathrm{c}$, $\hat{\mathbf{Y}}$, and $\mathbf{Y}$ therefore refer to a single time step, and their time index is omitted for brevity.
The temporal evolution of the flood is resolved by the coarse-grid simulation, so TG-PFT carries no temporal state and recovers only the spatial detail.
Without a temporal state, TG-PFT avoids the accumulation of error that occurs when each predicted flood map is used as the input for the next~\cite{pianforini2024real,song2026enhancing}.
This also provides more training data, as every time step of the simulations is used in the training stage.
Moreover, a trained TG-PFT can be applied at any output interval and to storms of any duration~\cite{song2025swinflood}.

% TG-PFT carries no temporal state and is applied independently to each simulated coarse-grid flood map.
% This avoids the accumulation of error that occurs when each predicted flood map is used as the input for the next~\cite{pianforini2024real,song2026enhancing}. 
% It also allows a trained TG-PFT to be applied at any output interval and to storms of any duration~\cite{song2025swinflood}.
% The temporal evolution of the flood is resolved by the coarse-grid simulation, and what remains for TG-PFT is the spatial detail.

\begin{figure}[!t]
    %\begin{fullwidth}
    \centering
    \includegraphics[width=\textwidth]{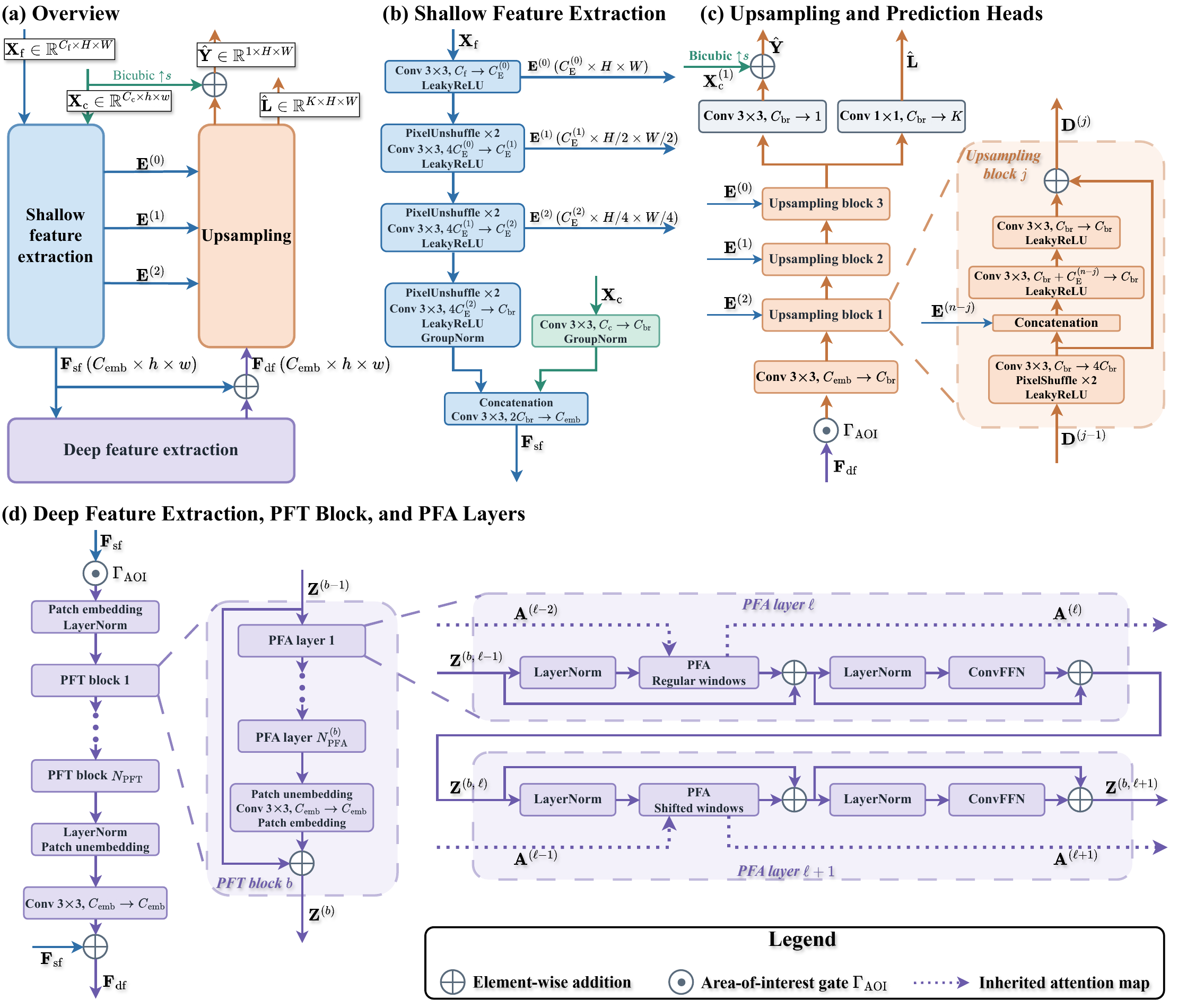}
    \caption{
    Architecture of TG-PFT, drawn for a downscaling factor of $s=8$, for which the topography encoder and the upsampling module each have $n=\log_2 s=3$ blocks, one for each factor of two.
    (a) Overview.
    (b) Shallow feature extraction, including the topography encoder.
    (c) Upsampling and the two prediction heads, with upsampling block $j$ expanded.
    (d) Deep feature extraction, with PFT block $b$ and two consecutive PFA layers, which use regular and shifted windows, expanded.
    The label of a convolution, such as Conv $3 \times 3$, $C_\mathrm{f} \to C_\mathrm{E}^{(0)}$ in (b), gives the kernel size and the input and output channels, and $\times 2$ on a $\mathrm{PixelShuffle}$ or $\mathrm{PixelUnshuffle}$ gives the spatial factor.
    Within a box, the operations are applied in the order listed, from top to bottom, even in (c), where the data flow upward.
    Arrows are labeled by symbol, and where a shape is given, it reads as channels $\times$ height $\times$ width.
    The bicubic interpolation in (a) and (c) acts on $\mathbf{X}_\mathrm{c}^{(1)}$, the first channel of $\mathbf{X}_\mathrm{c}$.
    The symbols are defined in Sections~\ref{subsec:FrameworkOverview} and~\ref{subsec:TGPFTArchitecture}.
    }
    \label{fig:2Architecture}
    %\end{fullwidth}
\end{figure}

\subsection{TG-PFT Architecture}
\label{subsec:TGPFTArchitecture}

TG-PFT consists of three modules, shown in Figure~\ref{fig:2Architecture}: shallow feature extraction, deep feature extraction, and upsampling.
The three-module structure is adopted from SwinIR~\cite{liang2021swinir}, and the deep feature extraction module is built on PFT~\cite{long2025progressive}.
Unlike SwinIR and PFT, TG-PFT takes the fine-grid topographic features as guidance through a topography encoder.
Each block of the topography encoder halves the height and width of its input, and each block of the upsampling module doubles them, so both modules have $n = \log_2 s$ blocks, where the downscaling factor $s$ is a power of two.
The topography encoder therefore produces $n + 1$ feature maps, from $H \times W$ cells on the fine grid to $h \times w$ cells on the coarse grid.
The feature map on the coarse grid is fused with the coarse-grid input in the shallow feature extraction module, and the remaining $n$ provide multi-scale topographic guidance to the upsampling module, one to each upsampling block.

\subsubsection{Shallow Feature Extraction}
\label{subsubsec:ShallowFeatureExtraction}

The topography encoder is a stem convolution followed by $n$ downsampling blocks, and its last feature map, $\mathbf{E}^{(n)}$, is fused with the coarse-grid input,
\begin{equation}
\begin{gathered}
    \mathbf{E}^{(0)} = \varphi\!\left(\mathrm{Conv}_{3\times 3}\!\left(\mathbf{X}_\mathrm{f}\right)\right), \\
    \mathbf{E}^{(i)} = \varphi\!\left(\mathrm{Conv}_{3\times 3}\!\left(\mathrm{PixelUnshuffle}_{2}\!\left(\mathbf{E}^{(i-1)}\right)\right)\right), \quad i = 1, \ldots, n, \\
    \mathbf{F}_\mathrm{sf} = \mathrm{Conv}_{3\times 3}\!\left(\mathrm{Concat}\!\left(\mathrm{GN}\!\left(\mathrm{Conv}_{3\times 3}\!\left(\mathbf{X}_\mathrm{c}\right)\right), \mathrm{GN}\!\left(\mathbf{E}^{(n)}\right)\right)\right),
\end{gathered}
\label{eq:SFE}
\end{equation}
where $\varphi\!\left(\cdot\right)$ is a LeakyReLU activation with a negative slope of 0.2, $\mathbf{E}^{(i)} \in \mathbb{R}^{C_\mathrm{E}^{(i)} \times H/2^{i} \times W/2^{i}}$, and $\mathbf{F}_\mathrm{sf} \in \mathbb{R}^{C_\mathrm{emb} \times h \times w}$ is the output of the shallow feature extraction module.
$\mathrm{PixelUnshuffle}_{2}$ halves the height and width of a feature map by stacking each $2\times 2$ block of cells along the channel dimension.
The subscript of $\mathrm{Conv}$ is its kernel size, and every convolution in TG-PFT has a stride of one and is padded to preserve the height and width of its input.
A convolution maps the coarse-grid input to $C_\mathrm{br}$ channels, matching the number of channels of $\mathbf{E}^{(n)}$.
Both feature maps are then normalized by group normalization $\mathrm{GN}\!\left(\cdot\right)$ with eight groups to bring them to a comparable scale before concatenation along the channel dimension.

\subsubsection{Deep Feature Extraction}
\label{subsubsec:DeepFeatureExtraction}

The deep feature extraction module processes $\mathbf{F}_\mathrm{sf}$ with self-attention, which weights the contribution of one cell to another by feature similarity.
$\mathbf{F}_\mathrm{sf}$ is flattened by patch embedding into $h \times w$ tokens of $C_\mathrm{emb}$ channels, one for each coarse-grid cell, passed through a chain of $N_\mathrm{PFT}$ PFT blocks, and returned to the coarse grid,
\begin{equation}
\begin{gathered}
    \mathbf{Z}^{(0)} = \mathrm{LN}\!\left(\mathrm{PatchEmbed}\!\left(\mathbf{F}_\mathrm{sf} \odot \Gamma_\mathrm{AOI}\right)\right), \\
    \mathbf{Z}^{(b)} = \mathrm{PatchEmbed}\!\left(\mathrm{Conv}_{3\times 3}\!\left(\mathrm{PatchUnEmbed}\!\left(\tilde{\mathbf{Z}}^{(b)}\right)\right)\right) + \mathbf{Z}^{(b-1)}, \quad b = 1, \ldots, N_\mathrm{PFT}, \\
    \mathbf{F}_\mathrm{df} = \mathrm{Conv}_{3\times 3}\!\left(\mathrm{PatchUnEmbed}\!\left(\mathrm{LN}\!\left(\mathbf{Z}^{(N_\mathrm{PFT})}\right)\right)\right) + \mathbf{F}_\mathrm{sf},
\end{gathered}
\label{eq:DFE}
\end{equation}
where $\mathrm{LN}\!\left(\cdot\right)$ denotes layer normalization, $\odot$ element-wise multiplication, and $\Gamma_\mathrm{AOI}$ the area-of-interest gate of Section~\ref{subsubsec:AOIGate}.
PFT block $b$ passes $\mathbf{Z}^{(b-1)}$ through a chain of $N_\mathrm{PFA}^{(b)}$ progressive focused attention (PFA) layers, and $\tilde{\mathbf{Z}}^{(b)}$ is the output of its last PFA layer.
$\mathbf{F}_\mathrm{df} \in \mathbb{R}^{C_\mathrm{emb} \times h \times w}$ is the output of the deep feature extraction module.
The addition of $\mathbf{F}_\mathrm{sf}$ in the last line of Equation~\ref{eq:DFE} is the long skip connection of SwinIR, which carries the shallow features across the module.

Each PFA layer applies progressive focused attention and a convolutional feedforward network (ConvFFN), both preceded by layer normalization and closed by a residual connection,
\begin{equation}
\begin{gathered}
    \tilde{\mathbf{Z}}^{(b,\ell)} = \mathrm{PFA}\!\left(\mathrm{LN}\!\left(\mathbf{Z}^{(b,\ell-1)}\right)\right) + \mathbf{Z}^{(b,\ell-1)}, \\
    \mathbf{Z}^{(b,\ell)} = \mathrm{ConvFFN}\!\left(\mathrm{LN}\!\left(\tilde{\mathbf{Z}}^{(b,\ell)}\right)\right) + \tilde{\mathbf{Z}}^{(b,\ell)},
\end{gathered}
\label{eq:DFEPFALayer}
\end{equation}
where $\ell = 1, \ldots, \sum_{b=1}^{N_\mathrm{PFT}} N_\mathrm{PFA}^{(b)}$ numbers the PFA layers consecutively across all PFT blocks.
The superscript $(b,\ell)$ indicates that layer $\ell$ lies in PFT block $b$.
$\mathrm{PFA}\!\left(\cdot\right)$ computes attention within square windows of cells, and consecutive layers alternate between regular and shifted window partitioning~\cite{liu2021swin}.
ConvFFN expands the number of channels, applies a GELU activation and a depthwise convolution, and projects the result back to $C_\mathrm{emb}$ channels.

Following PFT~\cite{long2025progressive}, the attention map of layer $\ell$ is multiplied element-wise by $\mathbf{A}^{(\ell-2)}$, the focused attention map inherited from the previous layer with the same partitioning, and only the $k^{(\ell)}$ largest attention weights of each cell are kept, which gives the focused attention map $\mathbf{A}^{(\ell)}$.
In the first PFT block, $k^{(\ell)}$ equals the number of cells in a window, and it decreases in each subsequent block.
The attention of each cell is thus progressively focused on the cells that remain relevant to it, and the cost of attention falls with depth.
The complete formulation of $\mathrm{PFA}\!\left(\cdot\right)$, including the locally enhanced positional encoding~\cite{dong2022cswin}, is given in Text~S1 of the Supporting Information.

\subsubsection{Upsampling and Prediction Heads}
\label{subsubsec:UpsamplingandPredictionHeads}

The upsampling module brings $\mathbf{F}_\mathrm{df}$ to the fine grid in $n$ upsampling blocks.
Upsampling block $j$ doubles the height and width with a convolution and a $\mathrm{PixelShuffle}_2$, the inverse of $\mathrm{PixelUnshuffle}_2$, and fuses $\mathbf{E}^{(n-j)}$, the feature map from the topography encoder with the same height and width, by concatenation, two convolutions, and a residual connection,
\begin{equation}
\begin{gathered}
    \mathbf{D}^{(0)} = \mathrm{Conv}_{3\times 3}\!\left(\mathbf{F}_\mathrm{df} \odot \Gamma_\mathrm{AOI}\right), \\
    \tilde{\mathbf{D}}^{(j)} = \varphi\!\left(\mathrm{PixelShuffle}_{2}\!\left(\mathrm{Conv}_{3\times 3}\!\left(\mathbf{D}^{(j-1)}\right)\right)\right), \\
    \mathbf{D}^{(j)} = \varphi\!\left(\mathrm{Conv}_{3\times 3}\!\left(\varphi\!\left(\mathrm{Conv}_{3\times 3}\!\left(\mathrm{Concat}\!\left(\tilde{\mathbf{D}}^{(j)}, \mathbf{E}^{(n-j)}\right)\right)\right)\right)\right) + \tilde{\mathbf{D}}^{(j)}, \quad j = 1, \ldots, n,
\end{gathered}
\label{eq:UP}
\end{equation}
where $\mathbf{D}^{(j)}, \tilde{\mathbf{D}}^{(j)} \in \mathbb{R}^{C_\mathrm{br} \times 2^jh \times 2^jw}$, and $\mathbf{D}^{(n)}$ lies on the fine grid.

Two heads act on $\mathbf{D}^{(n)}$, a regression head that predicts the value of the flood variable at each cell and an ordinal classification head that classifies each cell against $K$ ordered thresholds of that variable,
\begin{equation}
\begin{gathered}
    \hat{\mathbf{Y}} = \mathrm{Conv}_{3\times 3}\!\left(\mathbf{D}^{(n)}\right) + \mathrm{Bicubic}_{s}\!\left(\mathbf{X}_\mathrm{c}^{(1)}\right), \\
    \hat{\mathbf{L}} = \mathrm{Conv}_{1\times 1}\!\left(\mathbf{D}^{(n)}\right),
\end{gathered}
\label{eq:Heads}
\end{equation}
where $\mathrm{Bicubic}_{s}\!\left(\cdot\right)$ denotes bicubic interpolation by a factor of $s$, and $\hat{\mathbf{L}} \in \mathbb{R}^{K \times H \times W}$ holds one channel per threshold.
The interpolated coarse-grid flood map is added through a global residual connection, so the convolution of the regression head predicts the difference between the simulated fine-grid flood map and the interpolated coarse-grid flood map.
The ordinal classification head is used only in the training stage, by the ordinal classification term of Section~\ref{subsec:LossFunctionandTrainingStrategies}.

\subsubsection{Area-of-Interest Gating}
\label{subsubsec:AOIGate}

Both inputs of TG-PFT, $\mathbf{X}_\mathrm{c}$ and $\mathbf{X}_\mathrm{f}$, hold valid data only within an area of interest (AOI), a subregion of the domain, and are filled with zero outside it.
The binary AOI mask, the last channel of $\mathbf{X}_\mathrm{f}$, is averaged onto the coarse grid and turned into a multiplicative gate,
\begin{equation}
    \Gamma_\mathrm{AOI} = (1 - \alpha) + \alpha\,\mathrm{AvgPool}_{s}\!\left(\mathbf{X}_\mathrm{f}^{(C_\mathrm{f})}\right),
    \label{eq:AOIGate}
\end{equation}
where $\mathrm{AvgPool}_{s}\!\left(\cdot \right)$ denotes average pooling by a factor of $s$ and $\alpha \in \left[0,1\right]$ interpolates between no gating and a hard mask.
The AOI gate multiplies $\mathbf{F}_\mathrm{sf}$ in Equation~\ref{eq:DFE} and $\mathbf{F}_\mathrm{df}$ in Equation~\ref{eq:UP}, before the deep feature extraction and the upsampling modules.
It thus scales the features outside the AOI by $1 - \alpha$ and leaves those inside unchanged.
Text~S1 of the Supporting Information explains why the gate is needed.

\subsection{Loss Function and Training Strategies}
\label{subsec:LossFunctionandTrainingStrategies}

The flood maps on which TG-PFT is trained are imbalanced between the dry and the flooded cells~\cite{choi2025flo,silwal2026comprehensive}, and their values at the flooded cells have a long-tailed distribution, as quantified in Section~\ref{subsec:DatasetConstruction}.
Accordingly, all three flood variables are transformed and standardized before training, an ordinal classification term is included in the loss function, and the training samples (Section~\ref{subsec:DatasetConstruction}) are drawn by severity-balanced sampling.
These are fully described in Text~S2 of the Supporting Information.

The flood variable is transformed by the inverse hyperbolic sine~\cite{burbidge1988alternative} and then standardized using z-scores~\cite{lecun2002efficient,feng2020enhancing}.
The inverse hyperbolic sine is defined for both positive and negative values, is approximately linear near zero, and compresses the long tail.

The loss function is a weighted sum of two terms,
\begin{equation}
\begin{gathered}
    \mathcal{L} = \mathcal{L}_\mathrm{reg} + \lambda\,\mathcal{L}_\mathrm{ord}, \\
    \mathcal{L}_\mathrm{reg} = \frac{\sum_\mathrm{f} \mathbf{M} \odot \left|\hat{\mathbf{Y}} - \mathbf{Y}\right|}{\sum_\mathrm{f} \mathbf{M}}, \qquad
    \mathcal{L}_\mathrm{ord} = \sum_{r=1}^{K} \frac{\sum_\mathrm{f} \mathbf{M} \odot \mathrm{BCE}\!\left(\hat{\mathbf{L}}^{(r)}, \mathbf{L}^{(r)}\right)}{\sum_\mathrm{f} \mathbf{M}},
\end{gathered}
\label{eq:Loss}
\end{equation}
where the regression term $\mathcal{L}_\mathrm{reg}$ is the masked mean absolute error of $\hat{\mathbf{Y}}$, the ordinal classification term $\mathcal{L}_\mathrm{ord}$ acts on $\hat{\mathbf{L}}$, and $\lambda$ is the weight of $\mathcal{L}_\mathrm{ord}$.
$\mathbf{M} = \mathbf{X}_\mathrm{f}^{(C_\mathrm{f})}$ is the AOI mask, $\sum_\mathrm{f}$ runs over all cells of the fine grid, $\mathbf{L}$ is the binary target of $\mathcal{L}_\mathrm{ord}$, the superscript indexes its channel, and $\mathrm{BCE}\!\left(\cdot,\cdot\right)$ denotes the binary cross-entropy at each cell.
The $K$ ordered thresholds $\tau_1 < \cdots < \tau_K$, given in Section~\ref{subsec:DatasetConstruction}, divide the range of the flood variable into $K + 1$ levels of increasing flooding severity.
Channel $r$ of $\mathbf{L}$ is one where the water depth, or the magnitude of the flow velocity, is at least $\tau_r$.
To encode the ordinal nature of the levels in the supervision, we perform a binary classification at each threshold instead of a single multiclass classification~\cite{frank2001simple,niu2016ordinal}.
In every channel, the cells set to one are far fewer than those set to zero, so the binary cross-entropy is class-balanced, weighting the cells set to one by the ratio of zeros to ones~\cite{xie2015holistically}.

Uniform random sampling tends to produce training batches dominated by dry cells.
We therefore use severity-balanced sampling to draw training samples with replacement.
Each training sample is drawn with a probability proportional to a sampling weight that increases with the fraction of its cells in each of the $K$ levels above the lowest and is capped, as defined by Equation~S6 and illustrated in Text~S2 of the Supporting Information.

\section{Case Study}
\label{sec:CaseStudy}

\subsection{Study Area}
\label{subsec:StudyArea}

\begin{figure}[!t]
    % \begin{fullwidth}
    \centering
    \includegraphics[width=\textwidth]{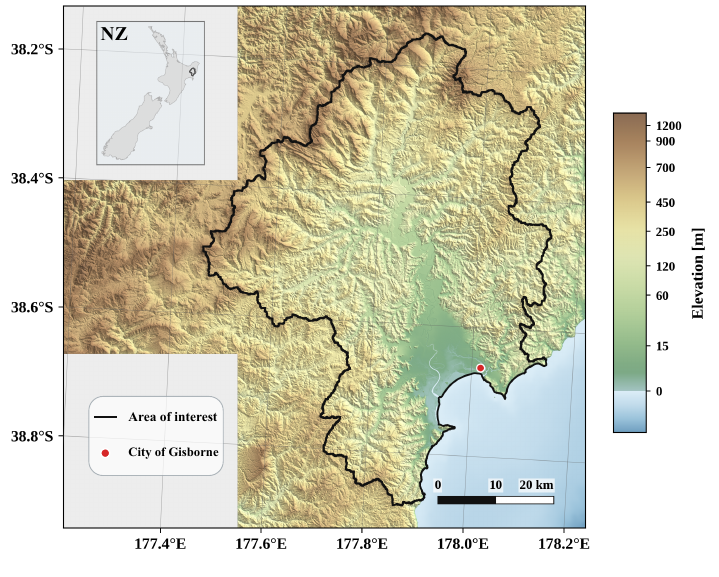}
    \caption{
    The Gisborne catchments and the 90~km by 90~km fine grid. 
    The black outline is the area of interest (AOI). 
    Elevation ranges from $-6.7$ to 1211.7~m within the AOI and from $-122.1$ to 1439.3~m over the whole grid. 
    The inset shows the location of the AOI within Aotearoa New Zealand. 
    The map is projected in the New Zealand Transverse Mercator 2000 coordinate system (EPSG:2193), and elevations are referenced to the New Zealand Vertical Datum 2016 (EPSG:7839).
    }
    \label{fig:3StudyArea}
    % \end{fullwidth}
\end{figure}

% The study area is the catchment of Gisborne city, in the Tair\={a}whiti region on the east coast of the North Island of Aotearoa New Zealand.
The study area comprises the Waipaoa, Waimat\={a}, and Taruheru catchments, in the Tair\={a}whiti region on the east coast of the North Island of Aotearoa New Zealand.
It rises from near sea level at the city of Gisborne to steep hills reaching about 1200~m.
Its main rivers are the Waipaoa and the Waimat\={a}, and flooding in the lower reaches typically occurs within hours of peak rainfall~\cite{pelmard2026regional}.
The region was severely affected by Ex-Tropical Cyclone Gabrielle in February 2023.
The study area covers 2652~km$^{2}$, and the coarse and fine grids cover the same domain of 90~km by 90~km, as shown in Figure~\ref{fig:3StudyArea}.
The study area is the AOI of Section~\ref{subsubsec:AOIGate}, and it is the extent over which the flood maps are evaluated.
The sea lies outside the AOI, so its permanently flooded cells are excluded from both the training and the evaluation of TG-PFT.

\subsection{Flood Scenarios and Hydrodynamic Simulation}
\label{subsec:FloodScenariosandHydrodynamicSimulation}

TG-PFT is trained and evaluated on simulated flood maps from a set of flood scenarios.
A flood scenario in this study consists of the two flood drivers shown in Figure~\ref{fig:1Framework}, a spatially and temporally varying design rainfall and a time-varying mean high water spring tide.
The design rainfall is generated with the High Intensity Rainfall Design System (HIRDS) version 4.2~\cite{carey2018high,harang2026flood}, a national tool that estimates rainfall depth for a specified return period (equivalently, an annual exceedance probability) and duration.
The tide is taken from the New Zealand tide model~\cite{esnz_tides} with no storm surge and is the same in every flood scenario.
Eighteen flood scenarios are used for training and validation, one for each combination of nine return periods, 2, 5, 10, 20, 50, 100, 200, 500, and 1000 years, and two durations, 6~h and 48~h.
Six more are held out for testing, at return periods of 2, 5, 10, 50, 100, and 1000 years, with a duration of 42~h.
Design rainfall provides a wider range of flood magnitude and frequency than the observed record~\cite{song2025swinflood}, but it is an idealization of real storms.
Cyclone Gabrielle, a historical event, is therefore also used for testing, and its rainfall and storm tide follow~\citeA{pelmard2026regional}.

BG-Flood~\cite{bosserelle2022bg,bosserelle2026bgflood} is used for all flood simulations. 
It is an open-source, GPU-enabled solver of the shallow water equations.
The rainfall is applied as rain-on-grid without infiltration, and the tide is imposed along the seaward boundary.
Unlike~\citeA{harang2026flood}, who inject river flows simulated by a hydrological model, we model the Gisborne catchments from the upper reaches to the coast, so the rainfall-runoff response is generated within the simulation.
The flood maps therefore carry both pluvial and fluvial flooding.
The fine-grid simulation is run on an adaptive grid with a finest resolution of 8~m.
Each flood scenario is simulated over 48~h with hourly output of the water depth and the flow velocities in the $x$ and $y$ directions, producing 48 flood maps for each flood variable.
Cyclone Gabrielle is simulated with the same configuration from 11 to 15 February 2023, yielding 95 flood maps for each flood variable.
The forcing and the configuration of these simulations are described in Text~S3 of the Supporting Information.
% Text~S3 also gives the friction formulation~\cite{smart2004measurement} and the sources of the rainfall and the storm tide of Cyclone Gabrielle~\cite{tait2006thin,lane2009verification,revell2019severe,moore2022ecoconnect}.
Text~S3 also gives the friction formulation~\cite{smart2004measurement}, the sources of the rainfall and the storm tide of Cyclone Gabrielle~\cite{tait2006thin,lane2009verification,revell2019severe,moore2022ecoconnect}, and the validation of its simulation~\cite{xu2025compound}.

\subsection{Dataset Construction}
\label{subsec:DatasetConstruction}

The dataset used to train, validate, and test TG-PFT is built from the simulated flood maps of Section~\ref{subsec:FloodScenariosandHydrodynamicSimulation}.
The artifact reported by~\citeA{bosserelle2022bg} and~\citeA{harang2026flood}, randomly distributed flooded cells over steep topography, is removed from every flood map, as described in Text~S4 of the Supporting Information.
The 18 flood scenarios used for training and validation are simulated on the 8~m fine grid and on each of four coarse grids at resolutions of 16, 32, 64, and 128~m.
The coarse-grid flood maps are simulated with BG-Flood rather than aggregated from the fine-grid flood maps.
The four coarse grids correspond to downscaling factors of 2, 4, 8, and 16, and a dataset $\mathcal{D}_s$ is built at each factor $s$.
The remaining six flood scenarios and Cyclone Gabrielle provide the test sets.
Each test set of a flood scenario is identified by the return period of the design rainfall and the downscaling factor, for example, the 100-year test set at $s=8$.
The flood maps and the topographic features are cut into non-overlapping patches of 64 by 64 cells on the coarse grid and $64 \times s$ by $64 \times s$ cells on the fine grid.
Each sample consists of $\mathbf{X}_\mathrm{c}$, $\mathbf{X}_\mathrm{f}$, and $\mathbf{Y}$ within one patch at one output time step of BG-Flood.
For training and validation, only the patches with at least 20\% of their cells inside the AOI are kept, whereas the test sets keep every patch, so that the full flood map can be reassembled for evaluation.
In each dataset, we split the patches of every flood scenario at random, 80\% for training and 20\% for validation.
Table~\ref{tab:1dataset} gives the patch sizes and the number of samples in each dataset.

The fine-grid topographic features are built from the national 8~m hydrologically conditioned DEM and hydraulic roughness map~\cite{pearson2026nationwide}, produced from LiDAR point clouds with the GeoFabrics package~\cite{pearson2023geofabrics}.
$\mathbf{X}_\mathrm{f}$ has seven channels: the DEM, the roughness length, the slope, the sine and the cosine of the aspect, the topographic wetness index (TWI), and the AOI mask of Section~\ref{subsubsec:AOIGate}.
The slope and the aspect are computed from the DEM by the method of~\citeA{horn1981hill}, and the TWI from the slope and the D8 flow accumulation~\cite{o1984extraction} over the depression-filled DEM~\cite{barnes2014priority}.
The aspect is a circular variable, so it is stored as its sine and cosine, which are its components in the $x$ and $y$ directions.
For downscaling the water depth, $\mathbf{X}_\mathrm{c}$ has three channels, the water depth, the water surface elevation, and the DEM, so $C_\mathrm{c} = 3$.
For downscaling each flow velocity, $\mathbf{X}_\mathrm{c}$ has two channels, that velocity and the DEM, so $C_\mathrm{c} = 2$.
The preparation of every channel and the statistics of the transformation and the standardization in each dataset are given in Text~S4 of the Supporting Information.

The three thresholds of Section~\ref{subsec:LossFunctionandTrainingStrategies} are 0.1, 0.5, and 1.0, in meters for the water depth and in meters per second for the magnitude of the two flow velocities. 
These thresholds define four flooding severity levels, $[0, 0.1)$, $[0.1, 0.5)$, $[0.5, 1.0)$, and $[1.0, \infty)$.
For the water depth, the levels are named nonflooding, slight flooding, severe flooding, and extreme flooding, as in~\citeA{he2023deep}.
A cell at the nonflooding level is referred to as dry, and the other cells as flooded.
In the training split of $\mathcal{D}_8$, 97.0\% of the fine-grid cells inside the AOI are dry, and among the flooded cells, the water depth has a median of 0.73~m, a 99th percentile of 8.0~m, and a maximum of 21.7~m.
The distribution of the water depth in $\mathcal{D}_8$ is therefore imbalanced between the dry and the flooded cells and long-tailed at the flooded cells.
For the flow velocities, the levels describe how fast the water moves and are named nonflowing, slow flow, moderate flow, and fast flow.
A cell above the nonflowing level is referred to as flowing.
Text~S4 of the Supporting Information shows that the distributions of the flow velocities in $\mathcal{D}_8$ are also imbalanced and long-tailed.

\begin{table}[!t]
\centering
\renewcommand{\arraystretch}{1.15}
\setlength{\tabcolsep}{2.5pt}
\setlength{\fboxsep}{4pt}
\begin{minipage}{\dimexpr\linewidth-2\fboxsep\relax}
\setlength{\abovecaptionskip}{2pt}
\caption{
The four datasets $\mathcal{D}_{s}$ built at the downscaling factors $s=2,\, 4,\, 8,\, 16$ from the 18 flood scenarios used for training and validation. 
The patches per flood map are those with at least 20\% of their cells inside the AOI.
}
\label{tab:1dataset}
\centering
\fontsize{9}{11}\selectfont
\begin{tabular*}{\linewidth}{@{\extracolsep{\fill}}lccccc@{}}
\toprule
\multirow{2}{*}{\textbf{Dataset}} & \textbf{Grid resolution} & \textbf{Patch side length} & \textbf{Patches per} & \textbf{Training} & \textbf{Validation} \\
 & \textbf{coarse $\to$ fine (m)} & \textbf{coarse $\to$ fine (cells)} & \textbf{flood map} & \textbf{samples} & \textbf{samples} \\
\midrule
$\mathcal{D}_{2}$ & $16\to8$ & $64\to128$ & 2613 & 1,806,102 & 451,530 \\
$\mathcal{D}_{4}$ & $32\to8$ & $64\to256$ & 667 & 461,034 & 115,254 \\
$\mathcal{D}_{8}$ & $64\to8$ & $64\to512$ & 176 & 121,644 & 30,420 \\
$\mathcal{D}_{16}$ & $128\to8$ & $64\to1024$ & 46 & 31,788 & 7,956 \\
\bottomrule
\end{tabular*}
\end{minipage}%
\end{table}

\section{Experiments}
\label{sec:Experiments}

In this section, we first evaluate the performance of TG-PFT in downscaling the three flood variables, the water depth, the flow velocity in the $x$ direction, and the flow velocity in the $y$ direction, at a downscaling factor of $s=8$.
Then, we compare TG-PFT with three existing flood map downscaling models, UNet~\cite{he2023deep}, SwinFlood~\cite{song2025swinflood}, and RSwinUNet~\cite{song2026enhancing}.
Subsequently, we apply TG-PFT to Cyclone Gabrielle and conduct ablation studies on the architecture, the loss function, and the sampling strategy.
We finally evaluate the effect of different downscaling factors and report the computational cost of the proposed framework.
Additional results of Sections~\ref{subsec:PerformanceontheFloodScenarios} to~\ref{subsec:DownscalingFactorandComputationalCost} are given in Texts~S7 to~S11 of the Supporting Information.

\subsection{Experimental Setup}
\label{subsec:ExperimentalSetup}

Three TG-PFTs are trained independently on $\mathcal{D}_8$, one for each flood variable.
The comparison with existing downscaling models, the ablation studies, and the downscaling factor study are conducted for the water depth only.
The comparison and the ablation studies also use $\mathcal{D}_8$, and the downscaling factor study uses all four datasets in Table~\ref{tab:1dataset}.

The three TG-PFTs have the same configuration, except that the coarse-grid input for the water depth also includes the water surface elevation (Section~\ref{subsec:DatasetConstruction}).
Table~S3 of the Supporting Information lists the hyperparameters of TG-PFT and of every other model in this section.
All models in this section are trained with AdamW at a batch size of 16 for 1,000,000 iterations.
The samples of each batch are drawn by severity-balanced sampling, except in the ablation study that removes it.
Each training sample is randomly flipped in the $x$ and $y$ directions and, if the flood variable is the water depth, also randomly rotated by 90$^\circ$.
The exponential moving average of the parameters at the final iteration is used for evaluation.
Text~S5 of the Supporting Information details the data augmentation and gives the complete training settings.

The predicted fine-grid flood maps are evaluated against the simulated fine-grid flood maps with six metrics.
The root mean square error (RMSE), the Nash-Sutcliffe efficiency (NSE)~\cite{nash1970river}, and the Pearson correlation coefficient $\rho$~\cite{pearson1896vii} compare the predicted and simulated values of the water depth and the flow velocities.
The precision, the recall, and the critical success index (CSI)~\cite{schaefer1990critical} assess the classification of each cell as flooded or dry based on the water depth and as flowing or nonflowing based on the magnitude of the flow velocities.
Each metric is computed over the cells within the AOI across a validation split, across a test set, within one flooding severity level, or on the flood map at a single output time step, as in~\citeA{he2023deep}, \citeA{song2025swinflood}, and~\citeA{song2026enhancing}.
Text~S6 of the Supporting Information defines the six metrics and their computation in each case.
The RMSE over the cells that are flooded or flowing, in either the simulated or the predicted fine-grid flood map, is denoted by RMSE$^{*}$.
For comparison, the bicubic interpolation of the coarse-grid flood map onto the fine grid is evaluated with the same metrics.
Lower values of the RMSE and higher values of the other five metrics (up to a maximum of 1) indicate better downscaling performance.

\subsection{Performance on the Flood Scenarios}
\label{subsec:PerformanceontheFloodScenarios}

\begin{table}[!t]
\centering
\renewcommand{\arraystretch}{1.15}
\setlength{\tabcolsep}{1pt}
\setlength{\fboxsep}{4pt}
\begin{minipage}{\dimexpr\linewidth-2\fboxsep\relax}
\setlength{\abovecaptionskip}{2pt}
\caption{
Performance of TG-PFT trained on $\mathcal{D}_8$ for each flood variable, with the bicubic interpolation of the coarse-grid flood map in brackets.
Results are computed over all cells within the AOI in the upper part and within each flooding severity level in the middle and lower parts, and Sign is the sign agreement of the flow velocities, as defined in Text~S6 of the Supporting Information.
Tables~S4 and~S5 give the results on all six test sets.
}
\label{tab:2main}
\centering
\fontsize{8}{9.6}\selectfont
\begin{tabular*}{\linewidth}{@{\extracolsep{\fill}}lcccccc@{}}
\toprule
\textbf{Evaluation set} & \textbf{RMSE} & \textbf{NSE} & \textbf{Correlation $\rho$} & \textbf{Precision} & \textbf{Recall} & \textbf{CSI} \\
\midrule
\multicolumn{7}{@{}l}{\textbf{Water depth} (m)} \\
\quad Validation split & 0.054 (0.411) & 0.977 ($-$0.344) & 0.988 (0.348) & 0.970 (0.396) & 0.933 (0.555) & 0.907 (0.301) \\
\quad 2-year & 0.066 (0.279) & 0.939 ($-$0.104) & 0.970 (0.249) & 0.933 (0.359) & 0.913 (0.455) & 0.856 (0.251) \\
\quad 100-year & 0.062 (0.590) & 0.982 ($-$0.597) & 0.991 (0.335) & 0.970 (0.423) & 0.929 (0.625) & 0.903 (0.337) \\
\quad 1000-year & 0.068 (0.705) & 0.985 ($-$0.616) & 0.993 (0.400) & 0.970 (0.457) & 0.934 (0.719) & 0.908 (0.388) \\
\midrule
\multicolumn{7}{@{}l}{\textbf{Flow velocity in the $x$ direction} (m/s)} \\
\quad Validation split & 0.035 (0.162) & 0.917 ($-$0.821) & 0.958 (0.166) & 0.915 (0.252) & 0.877 (0.307) & 0.811 (0.160) \\
\quad 2-year & 0.033 (0.128) & 0.884 ($-$0.792) & 0.941 (0.056) & 0.872 (0.168) & 0.857 (0.138) & 0.761 (0.082) \\
\quad 100-year & 0.047 (0.220) & 0.912 ($-$0.959) & 0.955 (0.174) & 0.914 (0.262) & 0.864 (0.370) & 0.799 (0.181) \\
\quad 1000-year & 0.056 (0.254) & 0.910 ($-$0.868) & 0.954 (0.248) & 0.919 (0.312) & 0.867 (0.521) & 0.806 (0.243) \\
\midrule
\multicolumn{7}{@{}l}{\textbf{Flow velocity in the $y$ direction} (m/s)} \\
\quad Validation split & 0.038 (0.167) & 0.925 ($-$0.454) & 0.962 (0.221) & 0.916 (0.288) & 0.877 (0.337) & 0.812 (0.184) \\
\quad 2-year & 0.037 (0.132) & 0.882 ($-$0.483) & 0.940 (0.082) & 0.866 (0.198) & 0.856 (0.157) & 0.755 (0.096) \\
\quad 100-year & 0.050 (0.225) & 0.925 ($-$0.517) & 0.962 (0.233) & 0.919 (0.296) & 0.872 (0.402) & 0.810 (0.206) \\
\quad 1000-year & 0.061 (0.259) & 0.922 ($-$0.422) & 0.960 (0.328) & 0.923 (0.359) & 0.875 (0.569) & 0.815 (0.282) \\
\bottomrule
\end{tabular*}
\par\medskip
\begin{tabular*}{\linewidth}{@{\extracolsep{\fill}}lccccccccc@{}}
\toprule
\multirow{2}{*}{\textbf{Evaluation set}} & \multicolumn{3}{c}{\textbf{Slight flooding}} & \multicolumn{3}{c}{\textbf{Severe flooding}} & \multicolumn{3}{c}{\textbf{Extreme flooding}} \\
\cmidrule(lr){2-4} \cmidrule(lr){5-7} \cmidrule(lr){8-10}
 & \textbf{Precision} & \textbf{Recall} & \textbf{RMSE} & \textbf{Precision} & \textbf{Recall} & \textbf{RMSE} & \textbf{Precision} & \textbf{Recall} & \textbf{RMSE} \\
\midrule
\multicolumn{10}{@{}l}{\textbf{Water depth} (m)} \\
\quad Validation split & 0.870 & 0.795 & 0.135 & 0.815 & 0.819 & 0.205 & 0.957 & 0.940 & 0.417 \\
\quad 2-year & 0.810 & 0.744 & 0.212 & 0.723 & 0.737 & 0.314 & 0.882 & 0.905 & 0.599 \\
\quad 100-year & 0.808 & 0.738 & 0.151 & 0.751 & 0.759 & 0.217 & 0.963 & 0.929 & 0.362 \\
\quad 1000-year & 0.794 & 0.725 & 0.159 & 0.750 & 0.751 & 0.225 & 0.964 & 0.942 & 0.346 \\
\bottomrule
\end{tabular*}
\par\medskip
\begin{tabular*}{\linewidth}{@{\extracolsep{\fill}}lcccccccccc@{}}
\toprule
\multirow{2}{*}{\textbf{Evaluation set}} & \multicolumn{3}{c}{\textbf{Slow flow}} & \multicolumn{3}{c}{\textbf{Moderate flow}} & \multicolumn{3}{c}{\textbf{Fast flow}} & \multirow{2}{*}{\textbf{Sign}} \\
\cmidrule(lr){2-4} \cmidrule(lr){5-7} \cmidrule(lr){8-10}
 & \textbf{Precision} & \textbf{Recall} & \textbf{RMSE} & \textbf{Precision} & \textbf{Recall} & \textbf{RMSE} & \textbf{Precision} & \textbf{Recall} & \textbf{RMSE} &  \\
\midrule
\multicolumn{11}{@{}l}{\textbf{Flow velocity in the $x$ direction} (m/s)} \\
\quad Validation split & 0.756 & 0.733 & 0.139 & 0.743 & 0.717 & 0.240 & 0.915 & 0.846 & 0.454 & 0.997 \\
\quad 2-year & 0.675 & 0.666 & 0.169 & 0.672 & 0.661 & 0.269 & 0.852 & 0.825 & 0.461 & 0.997 \\
\quad 100-year & 0.734 & 0.701 & 0.152 & 0.718 & 0.688 & 0.257 & 0.915 & 0.834 & 0.468 & 0.997 \\
\quad 1000-year & 0.748 & 0.714 & 0.151 & 0.713 & 0.686 & 0.262 & 0.916 & 0.831 & 0.494 & 0.996 \\
\midrule
\multicolumn{11}{@{}l}{\textbf{Flow velocity in the $y$ direction} (m/s)} \\
\quad Validation split & 0.736 & 0.720 & 0.150 & 0.721 & 0.686 & 0.262 & 0.918 & 0.855 & 0.440 & 0.997 \\
\quad 2-year & 0.650 & 0.647 & 0.180 & 0.646 & 0.639 & 0.287 & 0.850 & 0.830 & 0.470 & 0.997 \\
\quad 100-year & 0.728 & 0.704 & 0.156 & 0.700 & 0.667 & 0.266 & 0.925 & 0.848 & 0.448 & 0.997 \\
\quad 1000-year & 0.727 & 0.710 & 0.161 & 0.699 & 0.657 & 0.274 & 0.922 & 0.841 & 0.474 & 0.996 \\
\bottomrule
\end{tabular*}
\end{minipage}%
\end{table}

\subsubsection{Overall Performance}
\label{subsubsec:OverallPerformance}

Table~\ref{tab:2main} reports the performance of TG-PFT at $s=8$ on the validation split of $\mathcal{D}_8$ and on the 2-year, 100-year, and 1000-year test sets.
For the water depth, the predicted fine-grid flood maps agree closely with the simulated ones, with an RMSE of 0.054--0.068~m, an NSE of 0.939--0.985, and a CSI of 0.856--0.908.
The test sets have a duration of 42~h that is not used for training, yet the 100-year and 1000-year test sets reach a CSI of 0.903 and 0.908, as high as the 0.907 of the validation split.
Therefore, TG-PFT can generalize across storm durations, as it downscales the coarse-grid flood map at each output time step independently (Section~\ref{subsec:FrameworkOverview}).
The flow velocities are downscaled less accurately than the water depth, with an NSE of 0.882--0.925 and a CSI of 0.755--0.815. 
Their sign agreement exceeds 99\% on every set, indicating that TG-PFT precisely captures the direction of the flow.
The bicubic interpolation has a negative NSE on every set and a CSI of at most 0.388 for the water depth and 0.282 for the flow velocities.

The middle and lower parts of Table~\ref{tab:2main} omit the nonflooding and the nonflowing levels, which cover 95--99\% of the cells within the AOI in the simulated fine-grid flood maps and have precision and recall above 0.99 on every set.
Of the other three levels for the water depth, extreme flooding has the highest precision and recall, close to those over all cells in the upper part of the table.
At slight and severe flooding, they are considerably lower.
The classification by flooding severity level is stricter than the classification as flooded or dry.
For example, a cell simulated at 0.6~m and predicted at 0.4~m is a true positive in the classification as flooded or dry but a false positive at slight flooding and a false negative at severe flooding.
Extreme flooding has no upper bound, so a cell leaves it only if it is underpredicted below 1.0~m.
The RMSE within each level increases from slight to extreme flooding on every set.
The flow velocities show the same pattern from slow to fast flow.

On all six test sets, as shown in Table~S4 of the Supporting Information, the precision, the recall, and the CSI rise with the return period for every flood variable, with small fluctuations in the recall of the flow velocities.
These differences exceed the variation between independent trainings.
As shown in Table~S6, three trainings of TG-PFT for the water depth with different random seeds have a standard deviation of at most 0.003 in every metric over all cells.
For the water depth, the increase comes mainly from extreme flooding.
It is classified most accurately of the three flooded levels, and it accounts for 34\% of the flooded cells in the simulated fine-grid flood maps on the 2-year test set and 53\% on the 1000-year test set.
For the flow velocities, the increase comes from the precision and the recall at every level, which rise with the return period with fluctuations of at most 0.01, as shown in Table~S5.

\subsubsection{Temporal Evolution of the Performance}
\label{subsubsec:TemporalEvolutionofthePerformance}

\begin{figure}[!t]
    % \begin{fullwidth}
    \centering
    \includegraphics[width=\textwidth]{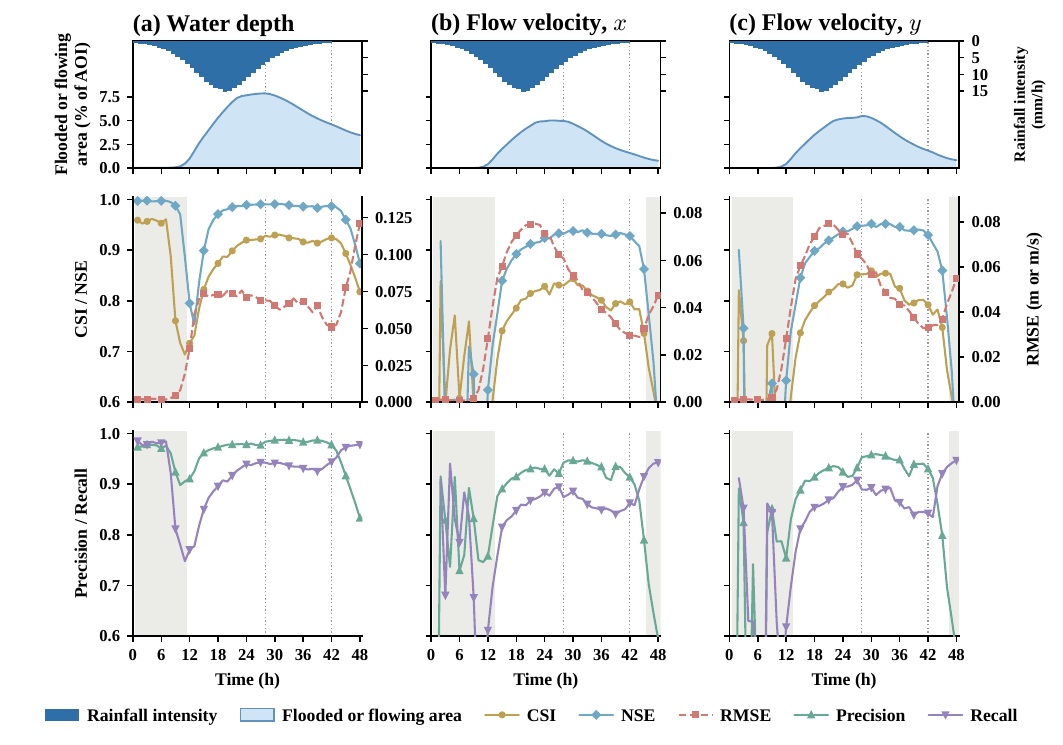}
    \caption{
    Hourly performance of TG-PFT on the 100-year test set for (a) the water depth, (b) the flow velocity in the $x$ direction, and (c) the flow velocity in the $y$ direction, with every metric computed on the flood map at each output time step.
    The top row shows the rainfall intensity averaged over the AOI and the flooded area for the water depth or the flowing area for the flow velocities, as a percentage of the AOI in the simulated fine-grid flood map.
    The middle row shows the CSI and the NSE on the left axis and the RMSE on the right axis, and the bottom row shows the precision and the recall.
    The left axes of the two lower rows start at 0.6, and only values in the shaded hours fall below it.
    The dotted lines mark 28~h, the peak of the flooded area for the water depth, and 42~h, when the rain stops.
    In the shaded hours, the flooded or flowing area is below 1\% of the AOI.
    }
    \label{fig:4TimeEvolution}
    % \end{fullwidth}
\end{figure}

Figure~\ref{fig:4TimeEvolution} shows the hourly performance of TG-PFT on the 100-year test set.
The rainfall peaks at 20~h and stops at 42~h, and the flooded area for the water depth and the flowing area for the flow velocities peak at 26--28~h.
In the shaded hours, when the flooded or flowing area is below 1\% of the AOI, the CSI, the NSE, the precision, and the recall depend on a handful of cells and are not reliable indicators of the downscaling performance~\cite{schaefer1990critical,gupta2009decomposition}.
The RMSE is not affected.

For the water depth, TG-PFT classifies flooded and dry cells best around the flood peak, with a CSI above 0.9 from 22~h to 44~h.
On the rising limb, the CSI keeps rising, and the recall stays below the precision.
The flooded extent is thus underpredicted on the rising limb.
After the rain stops, the CSI and the precision fall, whereas the recall rises above the precision.
The flooded extent is therefore overpredicted during the recession, as the predicted flooded area recedes more slowly than the simulated one.
The flow velocities follow the same pattern at a lower CSI, precision, and recall.

The RMSE of all three flood variables peaks around the rainfall peak at 20~h, declines until the rain stops at 42~h, and rises again during the recession.
Between these two times, the RMSE falls by more than half for the flow velocities but by only about a third for the water depth.
The difference comes from extreme flooding and fast flow, which have the largest RMSE of the three levels in Table~\ref{tab:2main}.
For the water depth, extreme flooding accounts for 52\% of the flooded cells at the peak of the flooded area and still accounts for 53\% when the rain stops.
For the flow velocities, fast flow accounts for about 30\% of the flowing cells at the peak of the flowing area but only 17--21\% when the rain stops.
This indicates that the fast flow subsides as the rainfall weakens, whereas the deep water drains only slowly.
After the rain stops, the overprediction of the flooded and flowing areas during the recession raises the RMSE again.

\subsubsection{Spatial Distribution of the Error}
\label{subsubsec:SpatialDistributionoftheError}

\begin{figure}[!t]
    % \begin{fullwidth}
    \centering
    \includegraphics[width=\textwidth]{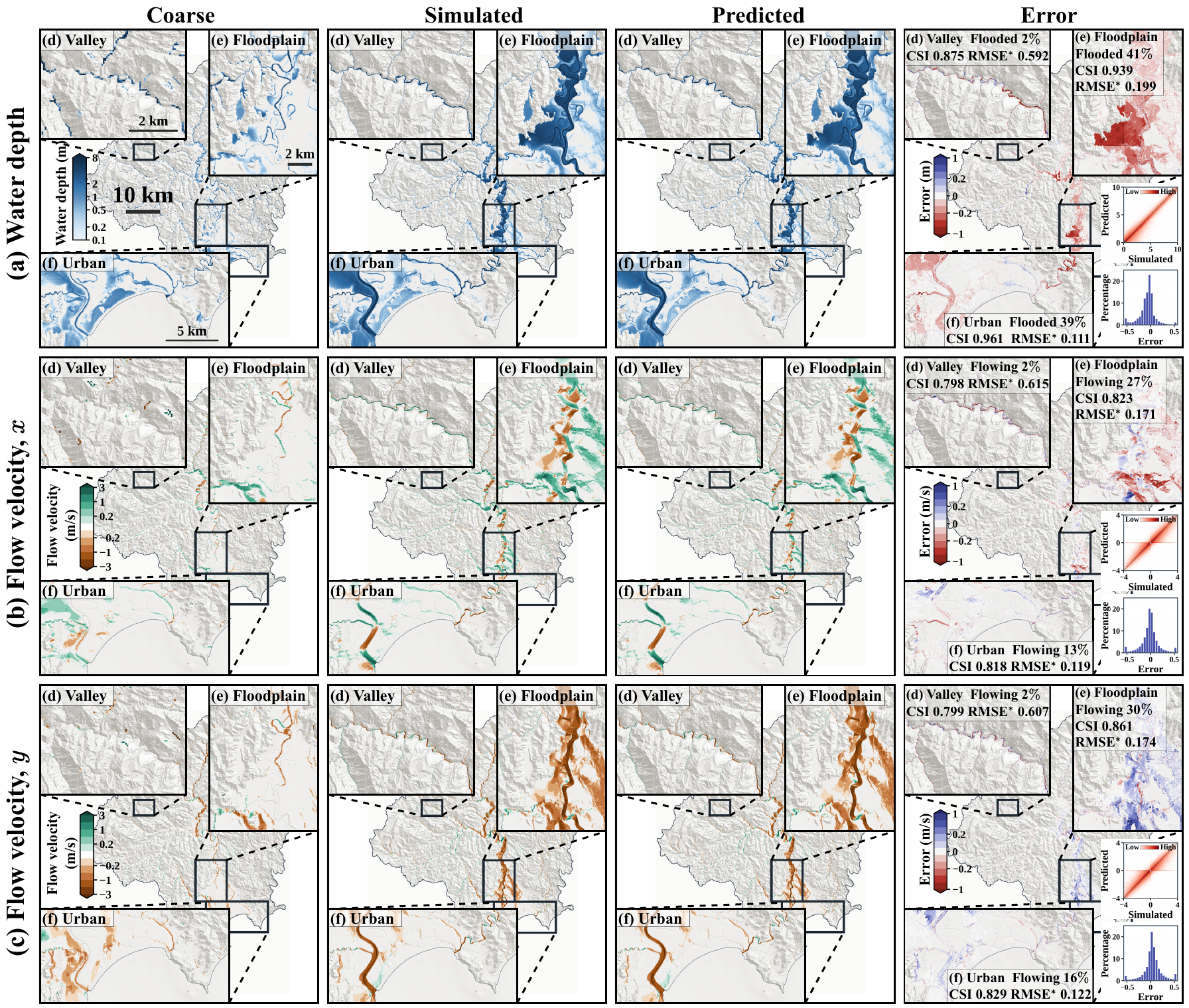}
    \caption{
    Flood maps of the 100-year test set at 28~h, the peak of the flooded area, for (a) the water depth, (b) the flow velocity in the $x$ direction, and (c) the flow velocity in the $y$ direction, with (d) the valley, (e) the floodplain, and (f) the urban windows enlarged.
    The columns show the coarse-grid flood map at 64~m, the simulated and the predicted fine-grid flood maps at 8~m, and the error, computed as the predicted minus the simulated fine-grid flood map.
    The color scales are clipped at 8~m for the water depth and at $\pm$3~m/s for the flow velocities.
    On the error maps, cells with an absolute error below 0.01~m or 0.01~m/s are not drawn.
    On the insets, the CSI is computed over all cells of the window, the RMSE$^{*}$ over the cells of the window that are flooded or flowing in either the simulated or the predicted fine-grid flood map, and the percentage of flooded or flowing cells is that of the simulated fine-grid flood map.
    The scatter plot and the histogram cover the cells of the Gisborne catchments that are flooded or flowing in either fine-grid flood map, and the two end bars of the histogram collect the errors beyond $\pm$0.5.
    Figures~S4 and~S5 of the Supporting Information show the same flood maps at 14~h and 40~h.
    }
    \label{fig:5CSPEFloodMaps}
    % \end{fullwidth}
\end{figure}

Figure~\ref{fig:5CSPEFloodMaps} shows the flood maps and the error over the Gisborne catchments at the flood peak of 28~h on the 100-year test set.
A steep upstream valley, a section of the floodplain, and the urban area are enlarged as the valley, floodplain, and urban windows, and Table~S7 of the Supporting Information gives their diagnostics.
For all three flood variables, about 80\% of the cells that are flooded or flowing in either the simulated or the predicted fine-grid flood map have an error within $\pm$0.2~m or m/s, and about 95\% within $\pm$0.5~m or m/s.
The predicted fine-grid flood maps therefore accurately reproduce the simulated ones over the Gisborne catchments in value.

TG-PFT also corrects the flooded and flowing areas of the coarse-grid flood map, whether they are too large or too small, as given in the upper part of Table~S7.
For the water depth, the coarse-grid flood map shows a larger flooded area in the valley than the simulated fine-grid flood map, as the coarse grid spreads the water of a river channel narrower than one cell over the whole cell.
On the floodplain, it shows less than half of the simulated flooded area.
For the flow velocities, by contrast, the coarse-grid flood map shows a smaller flowing area in the valley than the simulated fine-grid flood map.
In every window, the flooded or flowing area of the predicted fine-grid flood map is closer to that of the simulated one.

The valley is the hardest of the three windows for all three flood variables, with the lowest CSI and the largest RMSE$^{*}$, also at 14~h and 40~h, as shown in Figures~S4 and~S5.
In the valley, about 60\% of the flooded or flowing cells are edge cells, which border at least one dry or nonflowing cell, against less than 18\% in the other two windows, as given in the lower part of Table~S7.
The valley also has the deepest water and the fastest flow of the three windows.
Over all cells of the valley, the RMSE is far smaller than the RMSE$^{*}$, for example 0.092~m against 0.592~m for the water depth.
The cells that are dry or nonflowing in both the simulated and the predicted fine-grid flood maps dilute the RMSE.

The water depth and the flow velocities also differ in where their error occurs, as given in the lower part of Table~S7.
For the water depth, most of the squared error occurs on the cells that are flooded in both the simulated and the predicted fine-grid flood maps, where the predicted water depth is slightly lower than the simulated one.
TG-PFT thus finds most flooded cells but underpredicts their water depth.
For the flow velocities, a quarter to a half of the squared error occurs on the cells that are flowing in the simulated fine-grid flood map but not in the predicted one, and on the cells that are flowing in both, the predicted magnitude is also slightly lower than the simulated one.
In addition to underpredicting the flow velocities, TG-PFT therefore misses part of the flowing cells.

These missed cells also lower the CSI of the flow velocities below that of the water depth in Table~\ref{tab:2main}.
Of the flooded or flowing cells, edge cells and cells near the threshold are the most easily missed.
Over the Gisborne catchments, as given in Table~S7, 26.7--30.7\% of the flowing cells are edge cells and 15.8--18.0\% lie between 0.1 and 0.2~m/s, against 21.4\% and 8.6\% of the flooded cells for the water depth.
An error of the same size therefore moves more cells across the threshold for the flow velocities than for the water depth, lowering their precision, recall, and CSI.

\subsubsection{Variation of the Performance with Topography}
\label{subsubsec:VariationoftheErrorwithTopography}

\begin{figure}[!t]
    % \begin{fullwidth}
    \centering
    \includegraphics[width=\textwidth]{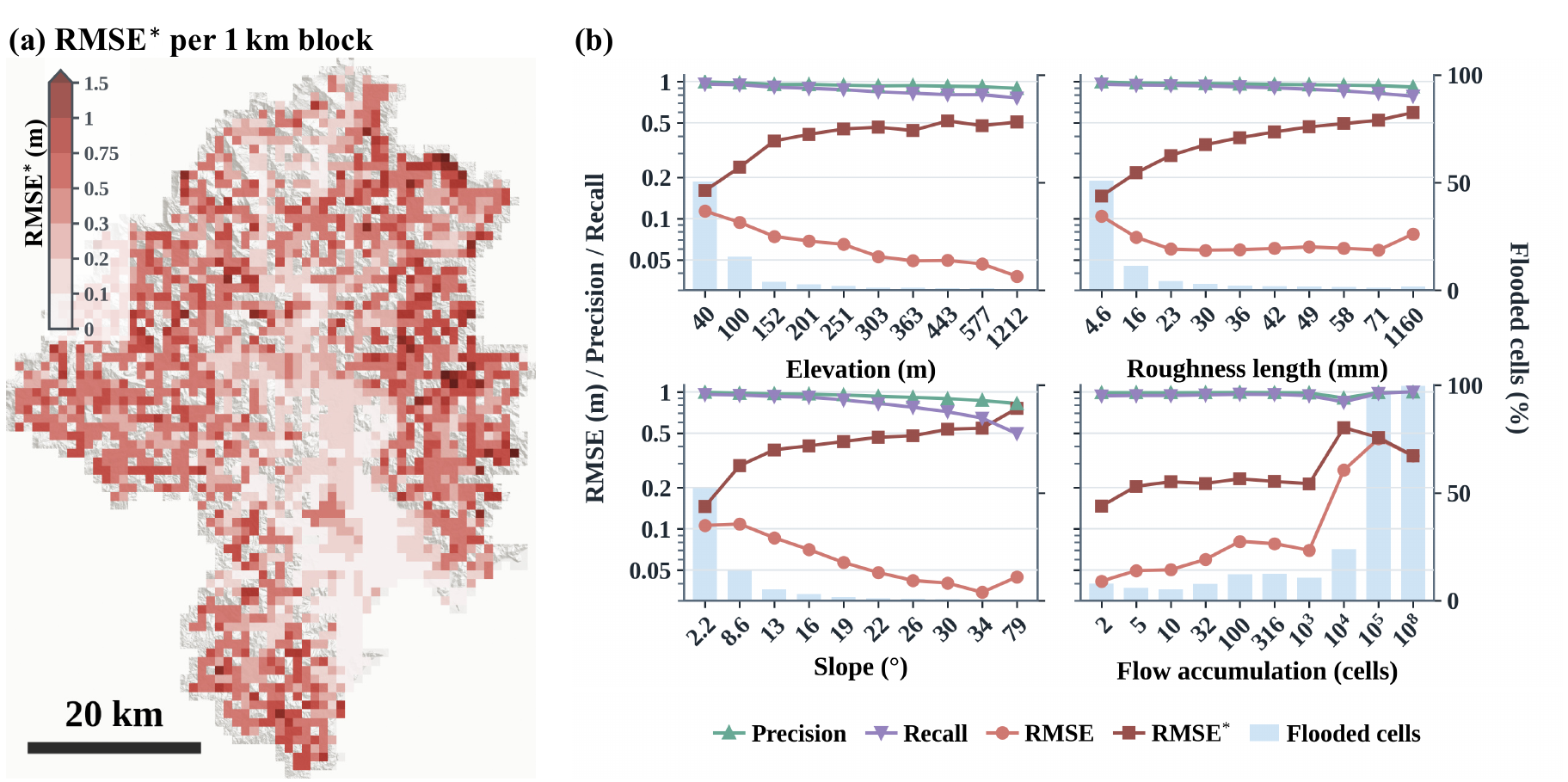}
    \caption{
    Performance of TG-PFT for the water depth on the 100-year test set at 28~h, the peak of the flooded area, mapped over the Gisborne catchments and stratified by topography.
    (a) RMSE$^{*}$ of each 1~km block, computed over the cells of the block that are flooded in either the simulated or the predicted fine-grid flood map, shown only for the blocks with at least 100 such cells.
    (b) Precision, recall, RMSE, and RMSE$^{*}$ in ten classes of elevation, roughness length, slope, and flow accumulation within the AOI.
    In each class, the precision, the recall, and the RMSE are computed over all cells of the class, and the RMSE$^{*}$ over the cells of the class that are flooded in either fine-grid flood map.
    The bars on the right axis give the percentage of cells in each class that are flooded in either fine-grid flood map.
    The tick labels are the upper bounds of the classes, which are the deciles of elevation, roughness length, and slope and fixed intervals of flow accumulation.
    }
    \label{fig:6BinEvolution}
    % \end{fullwidth}
\end{figure}

Figure~\ref{fig:6BinEvolution} extends the analysis from the three windows to the Gisborne catchments as a whole and shows how the performance of TG-PFT for the water depth at the flood peak varies with topography.
As shown in Figure~\ref{fig:6BinEvolution}a, the RMSE$^{*}$ is larger in the steep upstream part of the Gisborne catchments than on the floodplain.
To investigate this further, Figure~\ref{fig:6BinEvolution}b divides the Gisborne catchments into the deciles of elevation, roughness length, and slope.
From the first to the tenth decile, the RMSE$^{*}$ rises, whereas the RMSE falls.
The percentage of flooded cells also falls, so the cells that are dry in both fine-grid flood maps increasingly dilute the RMSE, as in the valley window in Figure~\ref{fig:5CSPEFloodMaps}.
The RMSE$^{*}$ is therefore the more reliable measure of the error on the flooded cells.

The classification of flooded and dry cells also degrades with elevation, roughness length, and slope.
From the first to the tenth decile, the precision and the recall both fall, and the recall falls more than the precision.
The flooded extent is therefore increasingly underpredicted on high, rough, and steep ground.

Figure~\ref{fig:6BinEvolution}b also divides the Gisborne catchments into ten fixed intervals of flow accumulation instead of deciles.
Text~S7 of the Supporting Information explains the choice of the intervals.
The class between $10^{3}$ and $10^{4}$ cells has the lowest precision and recall and the largest RMSE$^{*}$ of the ten classes.
In the two classes above $10^{4}$ cells, almost all cells are flooded, so the RMSE nearly equals the RMSE$^{*}$.

A similar variation with topography is observed at 14~h and 40~h and for the flow velocities, as shown in Figures~S6--S13 of the Supporting Information.
At all three times and for all three flood variables, the RMSE$^{*}$ rises and the recall falls more than the precision from the first to the tenth decile of elevation, roughness length, and slope.

\subsection{Comparison with Existing Downscaling Models}
\label{subsec:ComparisonwithExistingDownscalingModels}

\begin{table}[!t]
\centering
\renewcommand{\arraystretch}{1.15}
\setlength{\tabcolsep}{1.5pt}
\setlength{\fboxsep}{4pt}
\begin{minipage}{\dimexpr\linewidth-2\fboxsep\relax}
\setlength{\abovecaptionskip}{2pt}
\caption{
Performance of TG-PFT and of UNet~\protect\cite{he2023deep}, SwinFlood~\protect\cite{song2025swinflood}, and RSwinUNet~\protect\cite{song2026enhancing} in downscaling the water depth on the 100-year test set, all trained on $\mathcal{D}_8$.
As in Table~\ref{tab:2main}, results are computed over all cells within the AOI in the upper part and within each flooding severity level in the lower part.
$L_2$ and $L_1$ are the loss functions of the three models in their papers, and our loss is the loss function of Section~\ref{subsec:LossFunctionandTrainingStrategies}.
In each column, the best value is shown in bold, the second best is underlined, and the worst, that of the bicubic interpolation of the coarse-grid flood map, is shown in italics.
Text~S5 of the Supporting Information describes the implementation of the three models, and Table~S8 gives the comparison on the validation split.
}
\label{tab:3comparison}
\centering
\fontsize{7}{9}\selectfont
\begin{tabular*}{\linewidth}{@{\extracolsep{\fill}}lcccccc@{}}
\toprule
\textbf{Model} & \textbf{RMSE} & \textbf{NSE} & \textbf{Correlation $\rho$} & \textbf{Precision} & \textbf{Recall} & \textbf{CSI} \\
\midrule
TG-PFT (ours) & \textbf{0.062} & \textbf{0.982} & \textbf{0.991} & \textbf{0.970} & \textbf{0.929} & \textbf{0.903} \\
Bicubic interpolation & \textit{0.590} & \textit{$-$0.597} & \textit{0.335} & \textit{0.423} & \textit{0.625} & \textit{0.337} \\
UNet, $L_{2}$ & \underline{0.087} & \underline{0.965} & \underline{0.983} & 0.899 & 0.915 & 0.830 \\
UNet, our loss & 0.091 & 0.962 & 0.981 & \underline{0.945} & 0.902 & \underline{0.858} \\
SwinFlood, $L_{2}$ & 0.104 & 0.950 & 0.975 & 0.848 & \underline{0.916} & 0.787 \\
SwinFlood, our loss & 0.115 & 0.939 & 0.969 & 0.885 & 0.882 & 0.791 \\
RSwinUNet, $L_{1}$ & 0.163 & 0.878 & 0.938 & 0.903 & 0.803 & 0.740 \\
RSwinUNet, our loss & 0.158 & 0.886 & 0.942 & 0.901 & 0.830 & 0.761 \\
\bottomrule
\end{tabular*}
\par\medskip
\begin{tabular*}{\linewidth}{@{\extracolsep{\fill}}lccccccccc@{}}
\toprule
\multirow{2}{*}{\textbf{Model}} & \multicolumn{3}{c}{\textbf{Slight flooding}} & \multicolumn{3}{c}{\textbf{Severe flooding}} & \multicolumn{3}{c}{\textbf{Extreme flooding}} \\
\cmidrule(lr){2-4} \cmidrule(lr){5-7} \cmidrule(lr){8-10}
 & \textbf{Precision} & \textbf{Recall} & \textbf{RMSE} & \textbf{Precision} & \textbf{Recall} & \textbf{RMSE} & \textbf{Precision} & \textbf{Recall} & \textbf{RMSE} \\
\midrule
TG-PFT (ours) & \textbf{0.808} & \textbf{0.738} & \textbf{0.151} & \textbf{0.751} & \textbf{0.759} & \textbf{0.217} & \textbf{0.963} & \textbf{0.929} & \textbf{0.362} \\
Bicubic interpolation & \textit{0.143} & \textit{0.274} & \textit{1.081} & \textit{0.126} & \textit{0.208} & \textit{1.249} & \textit{0.340} & \textit{0.383} & \textit{2.443} \\
UNet, $L_{2}$ & 0.593 & \underline{0.666} & \underline{0.182} & 0.631 & 0.654 & 0.270 & 0.944 & 0.889 & \underline{0.528} \\
UNet, our loss & \underline{0.721} & 0.653 & 0.205 & \underline{0.676} & 0.684 & 0.297 & 0.939 & \underline{0.904} & 0.542 \\
SwinFlood, $L_{2}$ & 0.514 & 0.649 & 0.194 & 0.567 & \underline{0.685} & \underline{0.258} & 0.954 & 0.867 & 0.644 \\
SwinFlood, our loss & 0.555 & 0.633 & 0.192 & 0.610 & 0.646 & 0.304 & \underline{0.955} & 0.838 & 0.730 \\
RSwinUNet, $L_{1}$ & 0.577 & 0.467 & 0.331 & 0.546 & 0.500 & 0.500 & 0.884 & 0.823 & 0.983 \\
RSwinUNet, our loss & 0.577 & 0.509 & 0.326 & 0.553 & 0.515 & 0.486 & 0.885 & 0.834 & 0.944 \\
\bottomrule
\end{tabular*}
\end{minipage}%
\end{table}

Table~\ref{tab:3comparison} compares TG-PFT with UNet~\cite{he2023deep}, SwinFlood~\cite{song2025swinflood}, and RSwinUNet~\cite{song2026enhancing} in downscaling the water depth on the 100-year test set.
The three models take the same two inputs as TG-PFT and are trained with the same settings, so they differ from TG-PFT only in the architecture and the loss function.
Each of them is trained twice, with its own loss function and with the loss function of Section~\ref{subsec:LossFunctionandTrainingStrategies}, labeled as our loss.
With their own loss functions, UNet ranks first, SwinFlood second, and RSwinUNet third in the RMSE, the NSE, $\rho$, and the CSI in the upper part of Table~\ref{tab:3comparison}.
TG-PFT outperforms all three models in every metric.
The same ranking holds on the validation split, as shown in Table~S8 of the Supporting Information.

In the lower part of Table~\ref{tab:3comparison}, the margin of TG-PFT is largest in the precision and the recall at slight and severe flooding and in the RMSE at extreme flooding.
The three models thus often misclassify the cells at slight and severe flooding and misestimate the water depth at extreme flooding.

Our loss raises the CSI of all three models.
For UNet and SwinFlood, it replaces the $L_2$ loss with the $L_1$ loss and adds the ordinal classification term.
This raises their precision at slight and severe flooding, at the cost of a slightly larger RMSE.
For RSwinUNet, our loss adds the ordinal classification term to its $L_1$ loss and mainly raises its recall.
With our loss, the three models still fall below TG-PFT in every metric, and the closest of them, UNet, has a CSI of 0.858 against 0.903.
The remaining margin therefore comes from the architecture (Section~\ref{subsec:DesignofTGPFT}).

\subsection{Application to Cyclone Gabrielle}
\label{subsec:ApplicationtoCycloneGabrielle}

\begin{table}[!t]
\centering
\renewcommand{\arraystretch}{1.15}
\setlength{\tabcolsep}{1.5pt}
\setlength{\fboxsep}{4pt}
\begin{minipage}{\dimexpr\linewidth-2\fboxsep\relax}
\setlength{\abovecaptionskip}{2pt}
\caption{
Performance of TG-PFT for the three flood variables and of UNet, SwinFlood, and RSwinUNet with their own loss functions for the water depth on Cyclone Gabrielle, all trained on $\mathcal{D}_8$.
As in Table~\ref{tab:2main}, results are computed over all cells within the AOI.
For each flood variable, the best value in each column is shown in bold and the worst, that of the bicubic interpolation of the coarse-grid flood map, in italics, and for the water depth, the second best is underlined.
Table~S9 of the Supporting Information adds the three models trained with our loss and gives the results at the three flooding severity levels.
}
\label{tab:4gabrielle}
\centering
\fontsize{8}{9.6}\selectfont
\begin{tabular*}{\linewidth}{@{\extracolsep{\fill}}lcccccc@{}}
\toprule
\textbf{Model} & \textbf{RMSE} & \textbf{NSE} & \textbf{Correlation $\rho$} & \textbf{Precision} & \textbf{Recall} & \textbf{CSI} \\
\midrule
\multicolumn{7}{@{}l}{\textbf{Water depth} (m)} \\
\quad TG-PFT (ours) & \textbf{0.154} & \textbf{0.804} & \textbf{0.905} & \textbf{0.857} & \textbf{0.878} & \textbf{0.766} \\
\quad Bicubic interpolation & \textit{0.619} & \textit{$-$2.191} & \textit{0.227} & \textit{0.309} & \textit{0.595} & \textit{0.255} \\
\quad UNet, $L_{2}$ & \underline{0.168} & \underline{0.765} & \underline{0.887} & \underline{0.773} & \underline{0.872} & \underline{0.694} \\
\quad SwinFlood, $L_{2}$ & 0.174 & 0.747 & 0.879 & 0.736 & \underline{0.872} & 0.665 \\
\quad RSwinUNet, $L_{1}$ & 0.238 & 0.527 & 0.798 & 0.752 & 0.784 & 0.623 \\
\midrule
\multicolumn{7}{@{}l}{\textbf{Flow velocity in the $x$ direction} (m/s)} \\
\quad TG-PFT (ours) & \textbf{0.059} & \textbf{0.719} & \textbf{0.858} & \textbf{0.742} & \textbf{0.783} & \textbf{0.615} \\
\quad Bicubic interpolation & \textit{0.196} & \textit{$-$2.163} & \textit{0.114} & \textit{0.165} & \textit{0.337} & \textit{0.124} \\
\midrule
\multicolumn{7}{@{}l}{\textbf{Flow velocity in the $y$ direction} (m/s)} \\
\quad TG-PFT (ours) & \textbf{0.070} & \textbf{0.684} & \textbf{0.844} & \textbf{0.721} & \textbf{0.783} & \textbf{0.602} \\
\quad Bicubic interpolation & \textit{0.195} & \textit{$-$1.434} & \textit{0.144} & \textit{0.182} & \textit{0.357} & \textit{0.137} \\
\bottomrule
\end{tabular*}
\end{minipage}%
\end{table}

\begin{figure}[!t]
    % \begin{fullwidth}
    \centering
    \includegraphics[width=\textwidth]{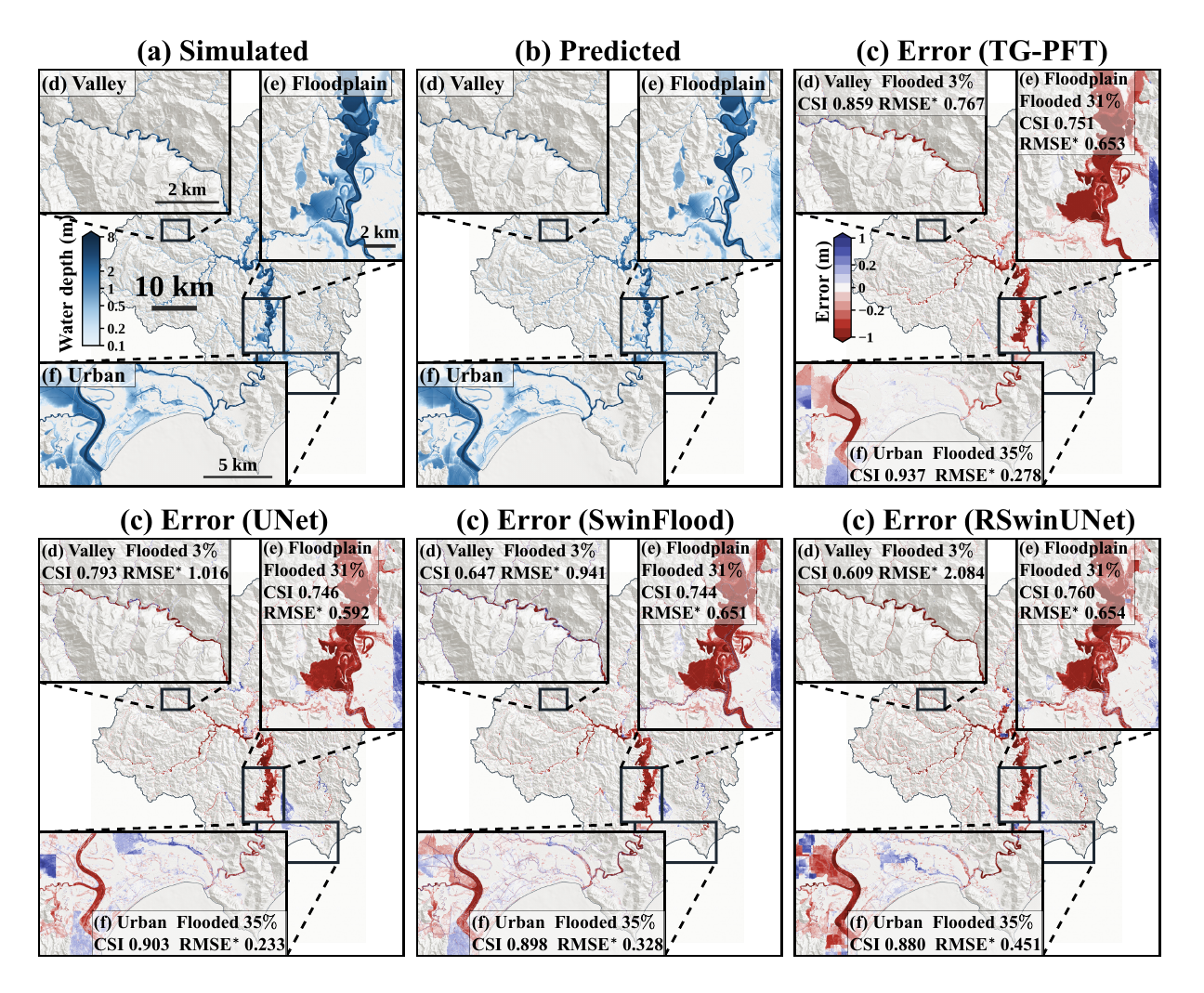}
    \caption{
    Flood maps of the water depth on Cyclone Gabrielle at 39~h, the peak of the flooded area, (a) simulated and (b) predicted by TG-PFT, and (c) the error maps of TG-PFT and of UNet, SwinFlood, and RSwinUNet with their own loss functions, computed as the predicted minus the simulated fine-grid flood map.
    Each map is shown over the Gisborne catchments and enlarged in (d) the valley, (e) the floodplain, and (f) the urban windows, and the insets are computed and the error maps are drawn as in Figure~\ref{fig:5CSPEFloodMaps}.
    }
    \label{fig:7Gabrielle}
    % \end{fullwidth}
\end{figure}

Table~\ref{tab:4gabrielle} reports the performance of TG-PFT and of the three models with their own loss functions on Cyclone Gabrielle.
Cyclone Gabrielle tests the transferability of the models to a historical event.
All four models perform worse than on the 100-year test set in Table~\ref{tab:3comparison}.
TG-PFT still outperforms the three models in every metric.
At the flooding severity levels in Table~S9 of the Supporting Information, TG-PFT also has the best value in every column, including against the three models trained with our loss.

Figure~S14 of the Supporting Information shows the hourly performance of TG-PFT over the 95~h of Cyclone Gabrielle, in which the rain falls in three periods and stops at 60~h.
For the water depth, TG-PFT classifies flooded and dry cells best around the peak of the flooded area at 39~h, with a CSI of 0.85 against 0.93 at the flood peak of the 100-year test set.
The recall stays below the precision on the rising limb and exceeds it from 52~h on.
After the rain stops, the precision falls until the end of the event, whereas the recall stays above 0.9.
The flooded extent is thus underpredicted on the rising limb and overpredicted during the recession, as with the 100-year test set.
The NSE falls below zero from 89~h on, as the receding flood reduces the variance of the simulated fine-grid flood maps, the denominator of the NSE~\cite{gupta2009decomposition}, while the CSI stays above 0.65.
The flow velocities show the same pattern at a lower level.
Compared with the 100-year test set, the decline in performance mainly manifests on the rising limb and during the recession.

Figure~\ref{fig:7Gabrielle} shows the flood maps and the error maps of the water depth at 39~h, the flood peak of Cyclone Gabrielle, over the Gisborne catchments and in the three windows of Figure~\ref{fig:5CSPEFloodMaps}.
In all four error maps, the predicted water depth lies below the simulated one over most of the extreme flooding cells.
As shown in Figure~\ref{fig:7Gabrielle}d, the margin of TG-PFT over the three models is largest in the valley window, in both the CSI and the RMSE$^{*}$.
In the floodplain window, the four models are close in both metrics.
In the urban window, TG-PFT has the highest CSI, and its RMSE$^{*}$ lies between that of UNet and those of SwinFlood and RSwinUNet.
The error map of TG-PFT is nearly blank over the urban area east of the Waipaoa River, where the three models show scattered cells of over- and underprediction.
The error of every model also changes abruptly at the edges of the fine-grid patches (Section~\ref{subsec:DatasetConstruction}).
For example, in the floodplain window, every model overpredicts the water depth near the eastern side of the window, close to a patch edge.
This is further discussed in Section~\ref{subsec:EffectoftheDownscalingFactor}.

\subsection{Ablation Studies}
\label{subsec:AblationStudies}

\begin{table}[!t]
\centering
\renewcommand{\arraystretch}{1.15}
\setlength{\tabcolsep}{1.3pt}
\setlength{\fboxsep}{4pt}
\begin{minipage}{\dimexpr\linewidth-2\fboxsep\relax}
\setlength{\abovecaptionskip}{2pt}
\caption{
Ablation studies of TG-PFT trained on $\mathcal{D}_8$ for the water depth on the 100-year test set, with results computed as in Table~\ref{tab:2main}.
PFT~\protect\cite{long2025progressive} is TG-PFT without the multi-scale topographic guidance and the global residual connection.
The other rows remove the component they specify from TG-PFT, except that the PFT blocks are replaced by residual convolutions.
The residual connection is the global residual connection of Section~\ref{subsubsec:UpsamplingandPredictionHeads}, and the classification term and the balanced sampling are the ordinal classification term and the severity-balanced sampling of Section~\ref{subsec:LossFunctionandTrainingStrategies}.
In each column, the best value is shown in bold, the second best is underlined, and the worst is displayed in italics.
Text~S10 of the Supporting Information describes the implementation of the configurations, and Table~S10 gives the results on the validation split.
}
\label{tab:5ablation}
\centering
\fontsize{7}{9}\selectfont
\begin{tabular*}{\linewidth}{@{\extracolsep{\fill}}lcccccc@{}}
\toprule
\textbf{Configuration} & \textbf{RMSE} & \textbf{NSE} & \textbf{Correlation $\rho$} & \textbf{Precision} & \textbf{Recall} & \textbf{CSI} \\
\midrule
TG-PFT (full) & \textbf{0.062} & \textbf{0.982} & \textbf{0.991} & \textbf{0.970} & \textbf{0.929} & \textbf{0.903} \\
\multicolumn{7}{@{}l}{\textbf{Architecture}} \\
\quad PFT & 0.094 & 0.959 & 0.980 & 0.940 & 0.896 & 0.848 \\
\quad w/o PFT blocks & \textit{0.142} & \textit{0.907} & \textit{0.953} & \textit{0.915} & \textit{0.848} & \textit{0.786} \\
\quad w/o multi-scale guidance & 0.079 & 0.971 & 0.986 & 0.958 & 0.909 & 0.874 \\
\quad w/o residual connection & 0.071 & \underline{0.977} & 0.988 & \underline{0.964} & 0.916 & \underline{0.886} \\
\quad w/o AOI gate & \underline{0.070} & \underline{0.977} & \underline{0.989} & 0.962 & \underline{0.918} & 0.885 \\
\multicolumn{7}{@{}l}{\textbf{Loss function and sampling}} \\
\quad w/o classification term & 0.078 & 0.972 & 0.986 & 0.961 & 0.905 & 0.873 \\
\quad w/o balanced sampling & 0.076 & 0.973 & 0.987 & 0.958 & 0.904 & 0.870 \\
\bottomrule
\end{tabular*}
\par\medskip
\begin{tabular*}{\linewidth}{@{\extracolsep{\fill}}lccccccccc@{}}
\toprule
\multirow{2}{*}{\textbf{Configuration}} & \multicolumn{3}{c}{\textbf{Slight flooding}} & \multicolumn{3}{c}{\textbf{Severe flooding}} & \multicolumn{3}{c}{\textbf{Extreme flooding}} \\
\cmidrule(lr){2-4} \cmidrule(lr){5-7} \cmidrule(lr){8-10}
 & \textbf{Precision} & \textbf{Recall} & \textbf{RMSE} & \textbf{Precision} & \textbf{Recall} & \textbf{RMSE} & \textbf{Precision} & \textbf{Recall} & \textbf{RMSE} \\
\midrule
TG-PFT (full) & \textbf{0.808} & \textbf{0.738} & \textbf{0.151} & \textbf{0.751} & \textbf{0.759} & \textbf{0.217} & \textbf{0.963} & \textbf{0.929} & \textbf{0.362} \\
\multicolumn{10}{@{}l}{\textbf{Architecture}} \\
\quad PFT & 0.681 & 0.634 & 0.199 & 0.630 & 0.667 & 0.290 & 0.948 & 0.876 & 0.582 \\
\quad w/o PFT blocks & \textit{0.617} & \textit{0.535} & \textit{0.288} & \textit{0.567} & \textit{0.548} & \textit{0.427} & \textit{0.894} & \textit{0.849} & \textit{0.869} \\
\quad w/o multi-scale guidance & 0.748 & 0.678 & 0.184 & 0.692 & 0.699 & 0.269 & 0.952 & 0.906 & 0.473 \\
\quad w/o residual connection & \underline{0.784} & \underline{0.704} & \underline{0.164} & \underline{0.725} & 0.732 & 0.242 & 0.956 & \underline{0.919} & 0.424 \\
\quad w/o AOI gate & 0.775 & \underline{0.704} & 0.165 & 0.723 & \underline{0.733} & \underline{0.241} & \underline{0.957} & \underline{0.919} & \underline{0.418} \\
\multicolumn{10}{@{}l}{\textbf{Loss function and sampling}} \\
\quad w/o classification term & 0.773 & 0.679 & 0.177 & 0.719 & 0.721 & 0.263 & 0.954 & 0.914 & 0.466 \\
\quad w/o balanced sampling & 0.745 & 0.657 & 0.177 & 0.686 & 0.692 & 0.263 & 0.950 & 0.910 & 0.454 \\
\bottomrule
\end{tabular*}
\end{minipage}%
\end{table}

Table~\ref{tab:5ablation} presents the ablation studies of TG-PFT for the water depth on the 100-year test set, where each configuration changes one component and keeps everything else the same.
Every configuration is worse than the full model in every column of the table.
Replacing the PFT blocks by residual convolutions, labeled w/o PFT blocks in Table~\ref{tab:5ablation}, causes the largest decline.
The residual convolutions have the same width and nearly the same number of parameters as the PFT blocks, so the decline comes from the long-range dependencies that the attention in the PFT blocks captures.
PFT~\cite{long2025progressive}, that is, TG-PFT without the multi-scale guidance and the global residual connection, falls below UNet with our loss in Table~\ref{tab:3comparison}.
The margin of TG-PFT over UNet therefore comes from the modifications we make to PFT rather than from PFT alone.
Among the other components, the multi-scale guidance, the classification term, and the balanced sampling contribute about equally, and the global residual connection and the AOI gate contribute the least, as shown in the upper part of Table~\ref{tab:5ablation}.

In the lower part of Table~\ref{tab:5ablation}, the decline of every configuration from the full model is largest in the precision and the recall at slight and severe flooding and in the RMSE at extreme flooding.
Each component of TG-PFT thus mainly makes the classification at slight and severe flooding and the predicted water depth at extreme flooding more accurate.
This is the same pattern as the margin of TG-PFT over the three models in Section~\ref{subsec:ComparisonwithExistingDownscalingModels}.
The same findings hold on the validation split, as shown in Table~S10 of the Supporting Information.

\subsection{Downscaling Factor and Computational Cost}
\label{subsec:DownscalingFactorandComputationalCost}

\begin{table}[!t]
\centering
\renewcommand{\arraystretch}{1.15}
\setlength{\tabcolsep}{1.5pt}
\setlength{\fboxsep}{4pt}
\begin{minipage}{\dimexpr\linewidth-2\fboxsep\relax}
\setlength{\abovecaptionskip}{2pt}
\caption{
Performance of TG-PFT trained on $\mathcal{D}_2$, $\mathcal{D}_4$, $\mathcal{D}_8$, and $\mathcal{D}_{16}$ at the downscaling factors of 2, 4, 8, and 16 for the water depth on the 100-year test set, with results computed as in Table~\ref{tab:2main}.
The brackets after each downscaling factor give the resolution of the coarse grid, and those in the other columns give the bicubic interpolation of the coarse-grid flood map for comparison.
Table~S11 of the Supporting Information gives the results at the three flooding severity levels.
}
\label{tab:6factor}
\centering
\fontsize{7}{9}\selectfont
\begin{tabular*}{\linewidth}{@{\extracolsep{\fill}}lcccccc@{}}
\toprule
\textbf{Downscaling factor} & \textbf{RMSE} & \textbf{NSE} & \textbf{Correlation $\rho$} & \textbf{Precision} & \textbf{Recall} & \textbf{CSI} \\
\midrule
$s = 2$ (16 m) & 0.074 (0.157) & 0.975 (0.886) & 0.987 (0.942) & 0.963 (0.787) & 0.930 (0.890) & 0.898 (0.717) \\
$s = 4$ (32 m) & 0.074 (0.346) & 0.975 (0.452) & 0.987 (0.733) & 0.967 (0.642) & 0.919 (0.802) & 0.890 (0.554) \\
$s = 8$ (64 m) & 0.062 (0.590) & 0.982 ($-$0.597) & 0.991 (0.335) & 0.970 (0.423) & 0.929 (0.625) & 0.903 (0.337) \\
$s = 16$ (128 m) & 0.053 (0.671) & 0.987 ($-$1.066) & 0.994 (0.152) & 0.974 (0.179) & 0.941 (0.566) & 0.917 (0.158) \\
\bottomrule
\end{tabular*}
\end{minipage}%
\end{table}

\begin{table}[!t]
\centering
\renewcommand{\arraystretch}{1.15}
\setlength{\tabcolsep}{1.5pt}
\setlength{\fboxsep}{4pt}
\begin{minipage}{\dimexpr\linewidth-2\fboxsep\relax}
\setlength{\abovecaptionskip}{2pt}
\caption{
Computational cost of TG-PFT, UNet, SwinFlood, and RSwinUNet at $s=8$ on the 100-year test set, against the fine-grid simulation.
Parameters is the number of parameters in millions (M), and MACs and inference are the number of multiply-accumulate operations in units of $10^{12}$ (T) and the inference time, both for the whole test set.
Coarse grid and fine-grid simulation are the wall-clock times of the BG-Flood simulations on the 64~m and 8~m grids, total is the coarse grid plus the inference, and speed-up is the fine-grid simulation divided by the total.
Text~S11 of the Supporting Information describes how the computational cost is measured, and Table~S11 gives the computational cost of TG-PFT at the four downscaling factors.
}
\label{tab:7cost}
\centering
\fontsize{7}{9}\selectfont
\begin{tabular*}{\linewidth}{@{\extracolsep{\fill}}lcccccc@{}}
\toprule
\textbf{Model} & \textbf{Parameters (M)} & \textbf{MACs (T)} & \textbf{Inference (s)} & \textbf{Coarse grid (s)} & \textbf{Total (s)} & \textbf{Speed-up} \\
\midrule
TG-PFT (ours) & 3.270 & 611 & 265.1 & \multirow{4}{*}{1330} & 1,595 & 47.79 \\
UNet & 8.053 & 1537 & 235.8 &  & 1,566 & 48.69 \\
SwinFlood & 3.720 & 275 & 128.0 &  & 1,458 & 52.29 \\
RSwinUNet & 36.960 & 423 & 126.5 &  & 1,457 & 52.34 \\
\midrule
Fine-grid simulation & -- & -- & -- & -- & 76,234 & 1.00 \\
\bottomrule
\end{tabular*}
\end{minipage}%
\end{table}

Table~\ref{tab:6factor} presents the performance of TG-PFT at the downscaling factors of 2, 4, 8, and 16 for the water depth on the 100-year test set.
Four TG-PFTs are trained independently on $\mathcal{D}_2$, $\mathcal{D}_4$, $\mathcal{D}_8$, and $\mathcal{D}_{16}$ for the same 1,000,000 iterations, which correspond to about 9, 35, 130, and 500 epochs.
They are evaluated on the 100-year test set only, as the validation splits of the four datasets hold different cells.
TG-PFT performs similarly at the four downscaling factors, and $s=16$ has the best value in every column.
The bicubic interpolation of the coarse-grid flood map, in contrast, becomes worse in every column as $s$ increases, so the coarse-grid flood map is closest to the simulated fine-grid flood map at $s=2$.
Although its input is the closest to the target at $s=2$, TG-PFT does not perform best there, as discussed in Section~\ref{subsec:EffectoftheDownscalingFactor}.
As shown in Table~S11 of the Supporting Information, $s=16$ also has the highest precision and recall and the lowest RMSE at every flooding severity level.
Figure~S15 shows that the CSI and the RMSE at every downscaling factor evolve over time in the same way as in Figure~\ref{fig:4TimeEvolution}.

Table~\ref{tab:7cost} gives the computational cost of TG-PFT and of the three models in Section~\ref{subsec:ComparisonwithExistingDownscalingModels} at $s=8$ on the 100-year test set of 48 hourly flood maps.
TG-PFT has the fewest parameters, an intermediate number of MACs, and the longest inference time of the four models.
The coarse-grid simulation takes most of the total time with every model, so the speed-up over the fine-grid simulation is set by the coarse-grid simulation.
The speed-ups of the four models therefore differ by less than 10\%.
Across the four downscaling factors, given in Table~S11, both the coarse-grid simulation and the inference of TG-PFT become faster as $s$ increases, and the speed-up rises from 2.78 at $s=2$ to 144.79 at $s=16$.
Within this study, a larger downscaling factor thus reduces the computational cost of the framework without a decline in its performance.

\section{Discussion}
\label{sec:Discussion}

\subsection{Design of TG-PFT}
\label{subsec:DesignofTGPFT}

Although our loss improves the performance of the three existing flood map downscaling models, TG-PFT still outperforms all of them in every metric (Section~\ref{subsec:ComparisonwithExistingDownscalingModels}).
The margin comes from the multi-scale topographic guidance, the global residual connection, and the AOI gate that we add to PFT, mainly from the guidance (Section~\ref{subsec:AblationStudies}), and thus lies in how the fine-grid topographic features are fused into the model.
The three existing models fuse them only once.
UNet~\cite{he2023deep} interpolates the coarse-grid flood map to the fine grid and concatenates it with the topographic features.
SwinFlood concatenates the two on the coarse grid instead, as \citeA{song2025swinflood} state that the interpolation amplifies local error, with no experiment for the statement.
On the contrary, UNet ranks above SwinFlood with either loss function in Table~\ref{tab:3comparison}, although the two models differ in more than the interpolation.
RSwinUNet~\cite{song2026enhancing} then returns to the interpolation of UNet.
TG-PFT instead fuses the feature maps of the topography encoder at every scale between the coarse and the fine grid.

This fusion also accounts for most of the MACs of TG-PFT.
At $s=8$, the upsampling module takes 73\% of the MACs of TG-PFT, mostly in the convolutions that fuse the feature maps of the topography encoder, as detailed in Text~S11 of the Supporting Information.
Although TG-PFT has the longest inference time of the four models, their speed-ups differ by less than 10\%, as they depend primarily on the coarse-grid simulation (Section~\ref{subsec:DownscalingFactorandComputationalCost}).

The ordinal classification term and the severity-balanced sampling target the imbalanced and long-tailed distribution described in Section~\ref{subsec:DatasetConstruction}.
They contribute mainly to the hardest parts of flood map downscaling, i.e., the classification of small values (slight and severe flooding, or slow and moderate flow) and the prediction of large values (extreme flooding or fast flow), as shown in Tables~\ref{tab:3comparison} and~\ref{tab:5ablation}.

\subsection{Effect of the Downscaling Factor}
\label{subsec:EffectoftheDownscalingFactor}

In image super-resolution, the low-resolution image is a degraded version of the high-resolution image, and the task becomes harder as the low-resolution image becomes coarser.
In other flood map downscaling studies, the performance of the deep learning models declines as the downscaling factor increases~\cite{he2023deep,yin2024fast,song2025rapid,song2025swinflood,song2026enhancing}.
By analogy, TG-PFT should perform best at $s=2$, but it performs similarly at the four downscaling factors and best at $s=16$ (Section~\ref{subsec:DownscalingFactorandComputationalCost}).
In our framework, three things change with the downscaling factor: the coarse-grid flood map, the fine-grid patch, and the architecture and the training process of TG-PFT.

First, the coarse-grid flood map at each downscaling factor is a different hydrodynamic solution rather than a degraded version of the simulated fine-grid flood map (Section~\ref{subsec:DatasetConstruction}).
The difference between the two solutions increases with the downscaling factor, as shown in Table~S12 of the Supporting Information.
At every downscaling factor, TG-PFT nonetheless recovers spatial detail that the coarse grid cannot resolve.

Second, the fine-grid patch increases in size with the downscaling factor and holds a larger contiguous area of topography, which governs where the water collects and how fast it moves.
At $s=8$, the fine-grid patch is 512 cells wide.
The CSI of TG-PFT is lowest at the edge of the fine-grid patch and rises toward its center in all three phases of the flood, as shown in Figure~S16 of the Supporting Information.
At $s=2$, the fine-grid patch is 128 cells wide, so no cell is farther than 64 cells from an edge, a distance at which the CSI at $s=8$ is still rising.

Third, the downscaling factor changes the architecture and the training process of TG-PFT.
It sets the number of blocks in the topography encoder and in the upsampling module (Section~\ref{subsec:TGPFTArchitecture}).
At $s=2$, only one feature map of the topography encoder is fused in the upsampling module, which takes 18\% of the MACs of TG-PFT against 73\% at $s=8$ (Text~S11 of the Supporting Information), so the multi-scale topographic guidance is at its weakest.
Moreover, TG-PFT at $s=2$ is trained for only about 9 epochs, against 500 at $s=16$ (Section~\ref{subsec:DownscalingFactorandComputationalCost}).

\subsection{Limitations and Future Work}
\label{subsec:LimitationsandFutureWork}

Although TG-PFT has a higher precision and recall at slight and severe flooding than the three existing models, they remain lower than at extreme flooding.
TG-PFT also underpredicts the flooded and flowing areas on the rising limb and overpredicts them during the recession, on both the flood scenarios and Cyclone Gabrielle (Section~\ref{subsubsec:TemporalEvolutionofthePerformance}).
On Cyclone Gabrielle, which tests the transferability of TG-PFT to a historical event, the decline in performance from the 100-year test set manifests mainly in these two phases (Section~\ref{subsec:ApplicationtoCycloneGabrielle}).
The temporal patterns of the rainfall in the training data are a critical determinant of the transferability of flood map downscaling models~\cite{song2026enhancing}.
No training set, however, can cover every temporal pattern of the rainfall.
TG-PFT downscales each coarse-grid flood map independently, and the temporal pattern of the rainfall enters only through the flood simulation (Section~\ref{subsec:FrameworkOverview}).
Whatever its temporal pattern, the rainfall results in a flood with rising limbs and recessions.
Therefore, flood maps of the two phases are essential in training flood map downscaling models.
In future work, TG-PFT could be trained separately for the rising limb and the recession and combined with the present model as an ensemble.
% Therefore, the training data of these models should cover the two phases rather than different temporal patterns of rainfall.

The case study is confined to the Gisborne catchments, and the transferability of TG-PFT to other catchments remains to be studied.
The flood scenarios also vary only in the rainfall, with the same tide in all of them (Section~\ref{subsec:FloodScenariosandHydrodynamicSimulation}), so the transferability of TG-PFT to storm tides with different return periods remains to be explored.
% The flood scenarios also vary only in the rainfall, with the same tide in all of them (Section~\ref{subsec:FloodScenariosandHydrodynamicSimulation}), and future work should include storm tides of several return periods.
Moreover, the flood simulations include no infiltration (Section~\ref{subsec:FloodScenariosandHydrodynamicSimulation}).
Rainfall losses could be estimated from the antecedent conditions, the soil types, and the catchment characteristics and included in the flood simulations.

TG-PFT downscales the water depth and the two flow velocities separately, with one model trained for each (Section~\ref{subsec:FrameworkOverview}).
A cell may therefore be predicted dry but flowing.
To keep the three flood variables consistent, TG-PFT could be trained to downscale them together.

For the input of TG-PFT, future work should evaluate the contribution of each fine-grid topographic feature, the coarse-grid water surface elevation, and the coarse-grid DEM.
Adding the coarse-grid flood maps at the preceding and the following time steps to the input is also worth exploring.
Furthermore, larger and overlapping patches could be used to mitigate the decline in performance toward the patch edges shown in Figure~S16 of the Supporting Information.
Finally, the effect of the downscaling factor needs more comprehensive experiments to be assessed, including the largest downscaling factor at which TG-PFT still performs well.

\section{Conclusion}
\label{sec:Conclusion}

In this study, we propose a flood mapping framework that combines a physically based hydrodynamic model with a deep learning model to produce high-resolution flood maps of the water depth and the flow velocities in large catchments accurately and efficiently.
Specifically, the hydrodynamic model, here BG-Flood, is run on a coarse grid and can be replaced by any other hydrodynamic model.
The deep learning model we propose, TG-PFT, then downscales the coarse-grid flood maps onto the fine grid.
TG-PFT builds on SwinIR and PFT and introduces multi-scale topographic guidance, which brings the fine-grid topographic features into every upsampling block.
To address the imbalance between dry and flooded cells, we add an ordinal classification term to the loss function and draw the training samples with severity-balanced sampling.
TG-PFT is trained on flood scenarios forced by spatially and temporally varying design rainfall and a time-varying mean high water spring tide in the Gisborne catchments and evaluated on held-out flood scenarios and on Cyclone Gabrielle.

On the held-out flood scenarios, in which the design rainfall has return periods from 2 to 1000 years, TG-PFT accurately reproduces the simulated fine-grid flood maps.
It also outperforms UNet, SwinFlood, and RSwinUNet on the 100-year flood scenario and on Cyclone Gabrielle, attributed mainly to the multi-scale topographic guidance.
On the 100-year flood scenario, TG-PFT still outperforms the three models when they are trained with our loss function.
The ordinal classification term and the severity-balanced sampling further improve the classification at slight and severe flooding or slow and moderate flow and reduce the error at extreme flooding or fast flow.
Within this study, the speed-up over the fine-grid simulation rises from 2.78 to 144.79 as the downscaling factor increases from 2 to 16, without compromising the downscaling performance.
This speed-up depends primarily on the computational time of the coarse-grid simulation, which takes 424~s for the 48 hourly flood maps of the 100-year test set at $s=16$, against 102.5~s for TG-PFT.
% This speed-up depends primarily on the computational time of the coarse-grid simulation rather than on TG-PFT, which takes 265.1~s for the 48 hourly flood maps of the 100-year test set at $s=8$.

The performance of TG-PFT varies with the flooding severity level, over time, and across the topography.
At slight and severe flooding, its precision and recall remain lower than at extreme flooding, with the same pattern from slow to fast flow.
Over time, TG-PFT classifies the flooded and flowing cells best around the flood peak, whereas it underpredicts the flooded and flowing areas on the rising limb and overpredicts them during the recession.
Across the topography, TG-PFT performs worse on higher, rougher, and steeper ground, with a larger error and a lower precision and recall on the flooded and flowing cells.
Metrics over all cells can conceal such weaknesses and are not sufficient for evaluating the downscaling performance.
Therefore, flood map downscaling models should also be evaluated by flooding severity level, time step, and topography.

The paired coarse- and fine-grid maps of water depths and flow velocities at four downscaling factors are released as a public benchmark to advance research on catchment-scale flood map downscaling.
Future work should assess the transferability of TG-PFT to other catchments and to storm tides with different return periods, and study the effect of the downscaling factor with more comprehensive experiments.
Furthermore, TG-PFT could be trained to downscale coupled water depths and flow velocities to keep them physically consistent.
It could also be tailored to the rising and the recession limb and subsequently combined with the present model as an ensemble to improve the overall downscaling performance.

% Your Data Availability Statement is an unnumbered section right before the bibliography.
\section*{Open Research Statement}

The codebase for TG-PFT, the pretrained models, and the experimental results presented in this study are available at~\url{https://doi.org/10.17608/k6.auckland.34849068}~\cite{luo2026code}.
The codebase is also maintained on GitHub at~\url{https://github.com/WilliamLUO0/TG-PFT}.
The paired coarse- and fine-grid flood maps, together with the design rainfall and the tide of the flood scenarios and the input files for running BG-Flood, are available at~\url{https://doi.org/10.17608/k6.auckland.34803144}~\cite{luo2026dataset}.
The fine-grid topographic features and the rainfall and storm tide of Cyclone Gabrielle are available at~\url{https://doi.org/10.17608/k6.auckland.34863750}~\cite{luo2026inputs}.

\section*{Conflict of Interest disclosure}
The authors declare there are no conflicts of interest for this manuscript.

\section*{LLM Usage Statement}
We used Claude Opus 5.5 to check the code for bugs and to polish the writing at the paragraph level.
The authors reviewed the literature, designed and conducted all experiments, double-checked all code, analyzed the results, and take full responsibility for the content of this paper. 

\acknowledgments
This research was funded by the Endeavour Fund of the New Zealand Ministry of Business, Innovation and Employment through a Smart Ideas grant (contract NIW2473).
We thank Cyprien Bosserelle for his support with BG-Flood and Jo\"{e} Pelmard for his help and advice.
We also acknowledge the late Asaad Y. Shamseldin, who supervised the early stages of this research.

% Bibliography
%\cite{*} % If you have uncited bibliography items.
%
\bibliography{references_new} % Replace ``wiley'' with your bibliography's file name.  Do not specify its extension, e.g., .bib.

% Appendix sections are numbered differently than article ones.
% \appendix  % Put this first.

% Can repeat for each appendix.
% \section{Appendix 1}
% Appendix text.

% You can use subsection, etc.
% \subsection{Appendix 1 Subsection}
% Appendix text.

\clearpage
% Supporting Information
\hoffset=0pt
\voffset=0pt


\section*{Supplementary material}

## Text S1. Architecture Details of TG-PFT

This text gives the complete formulation of the progressive focused attention (PFA) of Section 3.2.2 in the main text and explains why the area-of-interest (AOI) gate of Section 3.2.4 is needed.

In the attention of a PFA layer, the features of every cell in a window are linearly projected to a query, a key, and a value, and an attention map is computed in each attention head independently,

$$\tilde{\mathbf{A}}^{(\ell)} = \mathrm{Softmax}\left(\frac{\mathbf{Q}^{(\ell)}\left(\mathbf{K}^{(\ell)}\right)^{\top}}{\sqrt{d}} + \mathbf{B}\right), \tag{S1}$$

where $\mathbf{Q}^{(\ell)}$ and $\mathbf{K}^{(\ell)}$ collect the queries and the keys of the window, $d$ is the number of channels per head, and $\mathbf{B}$ gives each pair of cells a learned bias determined by their relative position in the window (Liu et al., 2021). The attention head and window indices are omitted for clarity. Following PFT (Long et al., 2025), $\tilde{\mathbf{A}}^{(\ell)}$ is multiplied element-wise by $\mathbf{A}^{(\ell-2)}$, the focused attention map inherited from the previous layer with the same window partitioning, and the product is renormalized and sparsified,

$$\mathbf{A}^{(\ell)} = \mathcal{S}_{k^{(\ell)}}\left(\mathrm{Norm}\left(\tilde{\mathbf{A}}^{(\ell)} \odot \mathbf{A}^{(\ell-2)}\right)\right), \tag{S2}$$

where $\mathrm{Norm}(\cdot)$ rescales each row to sum to one, $\mathcal{S}_{k^{(\ell)}}(\cdot)$ keeps the $k^{(\ell)}$ largest attention weights in each row, and $\mathbf{A}^{(\ell-2)}$ is omitted in the first two layers. The focused attention map then weights the values, and a depthwise convolution of the values is added to the result as a locally enhanced positional encoding (Dong et al., 2022),

$$\mathbf{O}^{(\ell)} = \mathbf{A}^{(\ell)}\mathbf{V}^{(\ell)} + \mathrm{DWConv}\left(\mathbf{V}^{(\ell)}\right), \tag{S3}$$

where $\mathbf{V}^{(\ell)}$ collects the values, and $\mathrm{DWConv}(\cdot)$ denotes a depthwise convolution followed by a GELU activation, applied to the values on the coarse grid before the window parti-

tioning. The results of all attention heads are concatenated and linearly projected to give the output of PFA(·) in Equation 3 of the main text.

The attention map is inherited separately along the regular and the shifted PFA layers. A regular layer inherits from the previous regular layer, and a shifted layer from the previous shifted layer. The two partitionings group the cells differently, so their attention maps do not refer to the same pairs of cells. This is why the element-wise multiplication in Equation S2 takes $\mathbf{A}^{(\ell-2)}$, two layers back. Each PFT block contains an even number of PFA layers, so that the two partitionings continue to alternate from one layer to the next. From the third layer on, attention weights are computed only at the nonzero positions of $\mathbf{A}^{(\ell-2)}$, so the cost of attention falls with depth. In this way, the attention of each cell is progressively focused on the cells that remain relevant to it (Long et al., 2025).

In the convolutional feedforward network (ConvFFN) of each PFA layer, the depthwise convolution takes the same form as DWConv(·) and has its own residual connection. The two inputs of TG-PFT are padded by reflection when the height or width of the coarse-grid input is not a multiple of the window size, and the padding is removed from the prediction.

The AOI gate distinguishes the cells outside the area of interest (AOI) from the valid zeros inside it. Outside the AOI, both inputs of TG-PFT are filled with zero, but zeros also occur within the AOI, including zero water depth in dry cells and zero slope over flat ground. The zeros are filled before the transformation and the standardization, so the standardized channels, and the features computed from them, are not zero outside the AOI. Convolution kernels and attention windows that span the edge of the AOI mix the features of the cells inside and outside the AOI. The gate therefore scales the features

outside the AOI by $1 - \alpha$ before the deep feature extraction and the upsampling modules. In Equation 6 of the main text, the AOI mask is averaged over the $s \times s$ fine-grid cells covered by each coarse-grid cell, so the gate equals one where all of them lie inside the AOI, $1 - \alpha$ where none of them do, and an intermediate value where the cell straddles the edge of the AOI.

## Text S2. Details of the Loss Function and Training Strategies

This text gives the complete formulation of the transformation and the standardization, the ordinal classification term, and the severity-balanced sampling of Section 3.3 in the main text.

The flood variable at one cell, $a$ in physical units, is transformed by the inverse hyperbolic sine (Burbidge et al., 1988) and standardized using z-scores (LeCun et al., 2002; Feng et al., 2020),

$$\mathcal{T}(a) = \frac{\operatorname{asinh}(a/c) - \mu}{\sigma}, \tag{S4}$$

where $c$ is a scale of 1 m for the water depth and 1 m/s for the flow velocities, and $\mu$ and $\sigma$ are the mean and the standard deviation of $\operatorname{asinh}(a/c)$ over the fine-grid cells inside the AOI in the training split of each dataset. The same $\mathcal{T}(\cdot)$, with the same $\mu$ and $\sigma$, is applied to $\mathbf{X}_{\mathrm{c}}^{(1)}$ and to the training target, so the two quantities added in Equation 5 of the main text lie in the same standardized space.

The binary target $\mathbf{L}$ of the ordinal classification term is derived from the standardized training target $\mathbf{Y}$ at each cell. For the water depth, channel $r$ of $\mathbf{L}$ is one where $\mathbf{Y} \geq \mathcal{T}(\tau_r)$. For the two flow velocities, the comparison uses the magnitude, so the standardization is first undone, and channel $r$ is one where $|\sigma \mathbf{Y} + \mu| \geq \operatorname{asinh}(\tau_r/c)$. The inverse hyperbolic sine is odd, so taking the absolute value before or after it gives the same result, whereas the

standardization subtracts a nonzero mean and does not. Both comparisons are therefore equivalent to comparing the flood variable, or its magnitude, with $\tau_r$ in physical units.

For channel $r$, the binary cross-entropy at each cell is class-balanced (Xie & Tu, 2015),

$$\mathrm{BCE}\left(\hat{\mathbf{L}}^{(r)}, \mathbf{L}^{(r)}\right) = -\omega_r \, \mathbf{L}^{(r)} \log \mathrm{Sigmoid}\left(\hat{\mathbf{L}}^{(r)}\right) - \left(1 - \mathbf{L}^{(r)}\right) \log\left(1 - \mathrm{Sigmoid}\left(\hat{\mathbf{L}}^{(r)}\right)\right), \tag{S5}$$

where $\omega_r = \min(\max(N_r^0/N_r^1, 1), 10)$, and $N_r^1$ and $N_r^0$ are the numbers of cells set to one and to zero in channel $r$ over the cells inside the AOI of the current training batch. The cells set to one are thus weighted in inverse proportion to their frequency. The lower bound keeps them from being weighted below the cells set to zero, and the upper bound limits the weight in batches with very few cells set to one.

The flooded or flowing cells are unevenly spread over the training samples, so the fraction of cells at each flooding severity level varies from one sample to another. For training sample $q$, let $f_q^{(m)}$ be the fraction of its cells inside the AOI that belong to level $m$ in the simulated fine-grid flood map, where level $m$ is the interval $[\tau_m, \tau_{m+1})$ of the flood variable, or of its magnitude, with $m = 0, \ldots, K$, $\tau_0 = 0$, and $\tau_{K+1} = \infty$. The sampling weight of the sample is

$$\psi_q = \min\left(\psi_0 + \sum_{m=1}^{K} \gamma_m \, \mathrm{clip}\left(\frac{f_q^{(m)} - p_{75}^{(m)}}{p_{99}^{(m)} - p_{75}^{(m)}}, 0, 1\right), \psi_{\max}\right), \tag{S6}$$

where $p_{75}^{(m)}$ and $p_{99}^{(m)}$ are the 75th and 99th percentiles of $f^{(m)}$ over the training samples that contain cells of level $m$, $\mathrm{clip}(\cdot, 0, 1)$ limits its argument to the interval from 0 to 1, $\psi_0$ is the base weight, $\gamma_m$ is the largest contribution of level $m$, and $\psi_{\max}$ is an upper bound. The samples are drawn with replacement, and sample $q$ is drawn with a probability of $\psi_q$ divided by the sum of the sampling weights of all training samples. With $\psi_0 = 1$, $\gamma_1 = 4$, $\gamma_2 = \gamma_3 = 2$, and $\psi_{\max} = 10$, $\psi_q$ ranges from 1 to 9, so the upper bound is not reached.

For example, a sample with $f_q^{(m)}$ at or below $p_{75}^{(m)}$ for every $m \geq 1$ has a weight of 1, whereas a sample with $f_q^{(m)}$ at or above $p_{99}^{(m)}$ for every $m \geq 1$ has a weight of 9 and is drawn nine times as often as the first.

## Text S3. Flood Scenarios and Hydrodynamic Simulation

This text presents the forcing and the configuration of the hydrodynamic simulations of Section 4.2 in the main text.

The design rainfall is generated with the High Intensity Rainfall Design System (HIRDS) version 4.2 (Carey-Smith et al., 2018; Harang et al., 2026). HIRDS estimates the rainfall depth at a point for a specified return period and duration by a regionalized index-frequency method, in which the median annual maximum rainfall is scaled by a regional growth curve, both derived from historical rainfall records (Carey-Smith et al., 2018). The rainfall depth is given on a grid of 1 km cells and reduced by the areal reduction factor of HIRDS, which converts point rainfall into rainfall averaged over the Gisborne catchments and is applied uniformly over the grid (Carey-Smith et al., 2018). The rainfall depth is then distributed in time by the asymmetric hyperbolic tangent cumulative hyetograph of HIRDS, with the parameters averaged over the whole of New Zealand (Carey-Smith et al., 2018), and is given as hourly accumulations. Rain falls during the first 6, 42, or 48 h, depending on the duration of the flood scenario, and every flood scenario is simulated over the same 48 h, so the flood scenarios of shorter duration also cover the recession of the flood. Figure S1 maps the total rainfall depth of the 100-year, 48 h flood scenario and shows the hyetographs of the three durations. The time-varying tide is taken from the New Zealand tide model (Earth Sciences New Zealand, n.d.) around the time of Mean

High Water Springs with no storm surge, given at intervals of 30 min on a grid of 500 m cells along the seaward boundary.

We use the ManyRivers branch of BG-Flood (Bosserelle et al., 2022), version 0.9, which solves the shallow water equations with a finite volume method on a Block Uniform Quadtree mesh. Every simulation is cold-started, and this initial state is the first of its hourly flood maps. BG-Flood computes the flow within a polygon of 3037.6 $km^2$ that contains the Gisborne catchments, from their upper reaches to the coast, and extends offshore beyond them. The rainfall is applied as rain-on-grid without infiltration, so the runoff and the river flow are generated within the simulation, and no river discharge is imposed as forcing. The flood maps are used only within the Gisborne catchments, so the permanently flooded cells of the sea are excluded from both the training and the evaluation of TG-PFT. On the 100-year test set, the cells within the Gisborne catchments that are flooded in every flood map, including the first, lie at elevations from $-6.7$ to 0.1 m and cover 1.2 $km^2$. They account for 2.0% of the cells at extreme flooding in the simulated fine-grid flood maps, and excluding them changes the precision, the recall, and the RMSE at extreme flooding by at most 0.003. The surface friction is computed from the roughness length given by the hydraulic roughness map of Section 4.3 in the main text, with the Smart formulation (Smart et al., 2004), which is recommended for shallow flow (Bosserelle et al., 2022). The flow velocities are limited to 10 m/s in every simulation. The coarse-grid simulations are run on uniform grids at resolutions of 16, 32, 64, and 128 m. The fine-grid simulation is run on an adaptive grid with a finest resolution of 8 m (Harang et al., 2026). Within the Gisborne catchments, 67.7% of the area is resolved at 8 m, 32.0% at 16 m, and 0.3% at 32 m. After the simulation, the flood maps on this adaptive grid are

projected onto the 8 m fine grid by nearest-neighbor interpolation, giving the simulated fine-grid flood maps.

The simulation of Cyclone Gabrielle is forced by the rainfall and the storm tide used by Pelmard et al. (2026). The rainfall is estimated hourly on the Virtual Climate Station Network at a resolution of about 500 m (Tait et al., 2006), where gauge observations are interpolated by a thin-plate smoothing spline with the rainfall forecast of the New Zealand Convective Scale Model (Revell et al., 2019) as a spatial covariate (Pelmard et al., 2026). The storm tide, the tide together with the storm surge, is taken from the EcoConnect environmental forecasting suite (Moore et al., 2022), which forecasts the storm surge with the RiCOM model (Lane & Walters, 2009). As in the flood scenarios, the rainfall is applied to the Gisborne catchments in BG-Flood as rain-on-grid, and the river flow is generated within the simulation rather than imposed as river discharge. The catchment-scale simulation of flood due to Cyclone Gabrielle was validated in Xu (2025) comparing 12 water level gauges with modeled flow depths.

## Text S4. Dataset Construction

This text presents the removal of the artifact, the topographic features, the preparation of the inputs of TG-PFT, and the distribution of the flood variables in the datasets of Section 4.3 in the main text.

The artifact reported by Bosserelle et al. (2022) and Harang et al. (2026), randomly distributed flooded cells over steep topography, is removed from every simulated flood map on the fine and coarse grids in two steps. First, the cells at the nonflooding level of Section 4.3 in the main text, where the water depth is below $\tau_1 = 0.1$ m, are removed. Second, the remaining flooded cells are grouped into connected regions, with each cell

connected to its eight neighbors, and the regions with fewer cells than a minimum are removed. The minimum is 100 cells at 8 m and 25 cells at 16 m, an area of 6400 $m^2$ in both cases, and 10, 5, and 2 cells at 32, 64, and 128 m. At every removed cell, the water depth and the two flow velocities are set to zero, and the water surface elevation is lowered by the removed water depth. The water depth in the datasets is therefore either zero or at least $\tau_1$.

The DEM is hydrologically conditioned, with riverbed elevations measured where surveys exist and estimated elsewhere, and the hydraulic roughness is given as a roughness length in meters (Pearson et al., 2026). The slope and the aspect are computed from the DEM by the method of Horn (1981). The aspect is the direction in which the ground slopes downward, measured clockwise from north, so its sine and cosine are its components in the $x$ and $y$ directions. The topographic wetness index (TWI) is calculated by dividing the upslope contributing area per unit contour length by the tangent of the slope and taking the natural logarithm. The contributing area is obtained by D8 flow accumulation (O'Callaghan & Mark, 1984) over the depression-filled DEM (Barnes et al., 2014). Figure S2 maps these six channels of $\mathbf{X}_\mathrm{f}$ over the Gisborne catchments.

The coarse-grid DEM is the 8 m DEM averaged over each coarse-grid cell. The water surface elevation is excluded from $\mathbf{X}_\mathrm{c}$ for the flow velocities, because it is the DEM plus the water depth. Each TG-PFT thus takes its own flood variable and no other. The first channel of $\mathbf{X}_\mathrm{c}$ and the training target are transformed and standardized by Equation S4 of Text S2. The inverse hyperbolic sine changes from approximately linear to approximately logarithmic around $c$. The DEM, the roughness length, the TWI, and the water surface elevation are standardized by their mean and standard deviation over the cells inside the

AOI in the training split of each dataset. The DEM on both grids is standardized with the statistics of the 8 m DEM, and the coarse-grid water surface elevation with those of the simulated fine-grid water surface elevation, so each quantity takes the same scale on the two grids. The slope, in degrees, is divided by 90, and the sine and the cosine of the aspect and the AOI mask are left unchanged. Table S1 lists $c$ and the statistics for every dataset.

Table S2 gives the distribution of the three flood variables over the fine-grid cells inside the AOI in the training split of $\mathcal{D}_8$. The four datasets are built from the same fine-grid simulations, so the distribution of the water depth is nearly the same in all of them. Like the distribution of the water depth, those of the two flow velocities are imbalanced between the nonflowing and the flowing cells and long-tailed at the flowing cells.

## Text S5. Experimental Setup

This text describes the experimental environment, the configuration and the implementation of the models, the training settings, and the data augmentation of Section 5.1 in the main text.

All experiments are run with Python 3.9 and PyTorch 2.5.0, built for CUDA 12.1, on NVIDIA A100 and H200 GPUs.

Table S3 lists the hyperparameters of TG-PFT and of the three existing flood map downscaling models of Section 5.3 in the main text. UNet and SwinFlood have no public codebase and are implemented from their papers. UNet (He et al., 2023) interpolates $\mathbf{X}_{\mathrm{c}}$ bicubically onto the fine grid and concatenates it with $\mathbf{X}_{\mathrm{f}}$. The result then passes through seven residual units, three in the encoder, one at the bottleneck, and three in the decoder. The encoder halves the height and width by max pooling, and the decoder

doubles them by transposed convolutions and concatenates the encoder features with the same height and width. Each residual unit applies normalization, a ReLU activation, and a $3 \times 3$ convolution twice, and adds a $1 \times 1$ convolution of its input. We make two changes to the original design. The convolutions are padded to preserve the height and width, so that the output covers the whole fine-grid patch. Group normalization replaces batch normalization, with which the training diverged at four samples per GPU under severity-balanced sampling.

SwinFlood (Song et al., 2025) does not interpolate $\mathbf{X}_{\mathrm{c}}$. Instead, $\mathbf{X}_{\mathrm{c}}$ passes through a $3 \times 3$ convolution and a residual block on the coarse grid, and $\mathbf{X}_{\mathrm{f}}$ is brought to the coarse grid by $\log_2 s$ convolutions with a stride of two. The two are concatenated and passed through three residual Swin Transformer blocks (Liang et al., 2021). Then $\log_2 s$ blocks, each a convolution followed by a $\mathrm{PixelShuffle}_2$, bring the result to the fine grid.

RSwinUNet (Song & Guan, 2026) is implemented from its released code in its Large variant. It interpolates $\mathbf{X}_{\mathrm{c}}$ bilinearly onto the fine grid and concatenates it with $\mathbf{X}_{\mathrm{f}}$. The result is divided into tokens of 4 by 4 fine-grid cells and passed through the encoder and the decoder of Swin-Unet (Cao et al., 2022), which halve and double the height and width by patch merging and patch expanding. A final patch expanding returns it to the fine grid. In its paper, the input consists of six static channels and the coarse-grid flood maps at three consecutive time steps, and we replace it with the two inputs of TG-PFT. All three aforementioned models end with the ordinal classification head of TG-PFT, a $1 \times 1$ convolution with $K$ output channels. It is used only when they are trained with the loss function of Section 3.3 in the main text.

All models in Section 5 of the main text are trained with the same settings for 1,000,000 iterations. The optimizer is AdamW with decay rates of 0.9 and 0.99 for the moment estimates and no weight decay. The learning rate rises linearly from zero to $5 \times 10^{-4}$ over the first 40,000 iterations and is halved at 150,000, 300,000, 500,000, 700,000, and 900,000 iterations. Each batch of 16 samples is split over four GPUs, four samples on each. An exponential moving average of the parameters with a decay of 0.999 is updated at every iteration, and the averaged parameters at the final iteration are used for evaluation. Figure S3 shows the two terms of the loss function during the training of TG-PFT for the water depth. Both fall steeply over the first 200,000 iterations and then slowly. Their smoothed curves fall by less than 0.001 over the last 100,000 iterations.

The training samples are augmented by three operations: a flip in the $x$ direction, a flip in the $y$ direction, and a clockwise rotation by $90^\circ$. Each operation is applied with a probability of 0.5, independently of the others. Only the training samples are augmented, and each operation acts on all channels of $\mathbf{X}_{\mathrm{c}}$, $\mathbf{X}_{\mathrm{f}}$, and $\mathbf{Y}$ together. A flip in the $x$ direction reverses the order of the cells along $x$, so the sine of the aspect and the flow velocity in the $x$ direction change sign. A flip in the $y$ direction does the same along $y$ for the cosine of the aspect and the flow velocity in the $y$ direction. The rotation turns the aspect by $90^\circ$ as well, so the sine of the aspect takes the value of the cosine, and the cosine takes the negative value of the sine. The rotation is applied only to the training samples of the water depth. For the flow velocities, it would turn the flow velocity in the $x$ direction into that in the $y$ direction, which is downscaled by a separate TG-PFT.

## Text S6. Evaluation Metrics

This text defines the six metrics of Section 5.1 in the main text and their computation in each case.

Every predicted fine-grid flood map is first converted back to physical units by inverting Equation S4 of Text S2, and negative predicted water depths are set to zero. Each metric is then computed once over a set $\Omega$ of fine-grid cells inside the AOI, as given for each case at the end of this text. Let $a$ and $\hat{a}$ denote the simulated and the predicted values of the flood variable at a cell in its physical units. The RMSE, the NSE, and $\rho$ are

$$
\begin{gathered}
\mathrm{RMSE} = \sqrt{\frac{1}{|\Omega|} \sum_{\Omega} \left(\hat{a} - a\right)^2}, \qquad \mathrm{NSE} = 1 - \frac{\sum_{\Omega} \left(\hat{a} - a\right)^2}{\sum_{\Omega} \left(a - \bar{a}\right)^2}, \\
\rho = \frac{\sum_{\Omega} \left(\hat{a} - \bar{\hat{a}}\right) \left(a - \bar{a}\right)}{\sqrt{\sum_{\Omega} \left(\hat{a} - \bar{\hat{a}}\right)^2 \sum_{\Omega} \left(a - \bar{a}\right)^2}},
\end{gathered}
\tag{S7}
$$

where $|\Omega|$ is the number of cells in $\Omega$, each sum runs over the cells in $\Omega$, and the overbar denotes the mean over $\Omega$. For the flow velocities, Equation S7 is computed on the signed values of $a$ and $\hat{a}$.

A cell is flooded where the water depth is at least $\tau_1$ and flowing where the magnitude of the flow velocity is at least $\tau_1$, with $\tau_1$ of 0.1 m and 0.1 m/s. The precision, the recall, and the CSI are

$$
\mathrm{Precision} = \frac{\mathrm{TP}}{\mathrm{TP} + \mathrm{FP}}, \qquad \mathrm{Recall} = \frac{\mathrm{TP}}{\mathrm{TP} + \mathrm{FN}}, \qquad \mathrm{CSI} = \frac{\mathrm{TP}}{\mathrm{TP} + \mathrm{FP} + \mathrm{FN}}, \tag{S8}
$$

where TP, FP, and FN are the numbers of cells in $\Omega$ that are flooded or flowing in both the simulated and the predicted fine-grid flood maps, only in the predicted one, and only in the simulated one, respectively. The cells that are dry or nonflowing in both fine-grid flood maps thus do not enter the precision, the recall, or the CSI, whereas they enter the RMSE, the NSE, and $\rho$.

At each flooding severity level, the precision and the recall assess the classification of each cell as in that level or not, by the water depth or by the magnitude of the flow velocity. A cell is a true positive if both its simulated and its predicted values lie in that level, a false positive if only its predicted value does, and a false negative if only its simulated value does. The precision and the recall of the level then follow Equation S8. The RMSE at a level is computed over the cells of $\Omega$ that lie in that level in the simulated fine-grid flood map. The classification by flooding severity level is stricter than the classification as flooded or dry. For example, a cell simulated at 0.6 m and predicted at 0.4 m is a true positive in the classification as flooded or dry but a false positive at slight flooding and a false negative at severe flooding.

The $\text{RMSE}^*$ is the RMSE of Equation S7 over the cells of $\Omega$ that are flooded or flowing in either the simulated or the predicted fine-grid flood map. The sign agreement of a flow velocity is computed over the cells of $\Omega$ that are flowing in both fine-grid flood maps. It is the fraction of these cells at which the two flood maps have the same sign.

In Tables 3 to 7 of the main text and Tables S4 to S6 and S8 to S11, $\Omega$ pools the cells inside the AOI of all samples of a validation split or a test set at every output time step. Each metric is thus computed once over the whole set rather than averaged over the samples or over time. In Figure 4 of the main text and Figures S14 and S15, $\Omega$ contains the cells inside the AOI in the flood map at one output time step. On the insets of Figures 5 and 7 of the main text and Figures S4 and S5, $\Omega$ contains all cells of one window. The CSI is thus computed over the whole window, and the $\text{RMSE}^*$ over the cells of the window that are flooded or flowing in either fine-grid flood map. In Figure 6 of the main text and Figures S6 to S13, the $\text{RMSE}^*$ in (a) is computed for each 1 km block

over the cells of the block that are flooded or flowing in either fine-grid flood map. In (b), the precision, the recall, and the RMSE are computed over all cells of each class, and the $RMSE^*$ over the cells of the class that are flooded or flowing in either fine-grid flood map.

## Text S7. Additional Results on the Flood Scenarios

This text gives additional results of Section 5.2 in the main text for TG-PFT trained on $\mathcal{D}_8$ and defines the columns of Table S7.

Tables S4 and S5 extend Table 3 of the main text to all six test sets, and Table S6 gives the variation between three trainings with different random seeds. Over all cells, the RMSE of the water depth fluctuates with the return period, whereas that of the flow velocities increases with it, as shown in Table S4. At the flooding severity levels, the RMSE increases from slight to extreme flooding and from slow to fast flow on every set, as shown in Table S5. The sign agreement of the flow velocities exceeds 99% on every set, so TG-PFT accurately predicts the direction of the flow.

Figures S4 and S5 show the flood maps of Figure 5 in the main text at 14 h and 40 h. On the error maps of the flow velocities in Figures 5 and S5, the error mostly has the opposite sign to the simulated flow velocity. This is because the predicted flow velocity mostly has the same sign as the simulated one but a smaller magnitude. At 28 h, Table S7 shows this by the sign agreement and the bias on the cells that are flowing in both fine-grid flood maps.

Table S7 gives the diagnostics of each region, the Gisborne catchments or one of the three windows, at 28 h for the three flood variables. In the upper part, the three flooded or flowing areas are those of the coarse-grid and of the simulated and the predicted fine-grid flood maps, as percentages of the area of the region. A coarse-grid cell is counted

only if all its fine-grid cells lie within the AOI. The mean simulated value is the mean water depth, or the mean magnitude of the flow velocity, over the cells that are flooded or flowing in the simulated fine-grid flood map. The CSI and the RMSE are computed over all cells of the region, and the $RMSE^*$ over the cells of the region that are flooded or flowing in either fine-grid flood map. In the lower part, the squared error of the region is divided among the cells that are flooded or flowing in both fine-grid flood maps, only in the simulated one, and only in the predicted one. These three parts do not add up to 100%, because the cells that are dry or nonflowing in both fine-grid flood maps also carry a small error. The two columns of Within give the percentages of the cells that are flooded or flowing in either fine-grid flood map with an absolute error of at most 0.2 and 0.5 m or m/s. The bias and the sign agreement are computed over the cells that are flooded or flowing in both fine-grid flood maps. The bias is the mean difference between the predicted and the simulated water depth, or magnitude of the flow velocity, divided by the mean simulated value over the same cells. The sign agreement is defined in Text S6 and does not apply to the water depth. The last two columns give the percentages of edge cells and of cells below $2 \times \tau_1$ among the cells that are flooded or flowing in the simulated fine-grid flood map. An edge cell has at least one dry or nonflowing cell among its four neighbors.

Figures S6–S13 repeat Figure 6 of the main text for the water depth at 14 h and 40 h and for the two flow velocities at 14 h, 28 h, and 40 h. In these figures and in Figure 6, the classes of flow accumulation are fixed intervals rather than deciles, because flow accumulation is highly skewed. Its first and second deciles are both one cell, and its third and fourth deciles are both two cells, so several deciles would have the same

bounds. Its highest decile would start at 36 cells and would put every watercourse, from the smallest stream to the main rivers, in one class.

On the rising limb at 14 h, the RMSE in the first decile of elevation, roughness length, and slope is much smaller than in the second for all three flood variables. The bars show that the lowest ground is then still mostly dry, so its dry cells also dilute the RMSE. At 14 h and 28 h, the class of flow accumulation between $10^3$ and $10^4$ cells has the lowest precision and recall for all three flood variables, as for the water depth at 28 h in Figure 6. At 40 h, the lowest precision and the largest $\mathrm{RMSE}^*$ move to the class between $10^4$ and $10^5$ cells for all three flood variables. The bars show that this class is mostly flooded or flowing at 14 h and 28 h but only partly at 40 h. The hardest class of flow accumulation therefore moves with the flood.

## Text S8. Additional Results of the Comparison with Existing Downscaling Models

This text gives additional results of Section 5.3 in the main text.

Table S8 repeats the comparison in Table 4 of the main text on the validation split. TG-PFT again outperforms the three models in every metric, including when they are trained with our loss. Its margin is again largest in the precision and the recall at slight and severe flooding and in the RMSE at extreme flooding. Our loss raises the CSI of all three models. For UNet and SwinFlood, it mainly raises the precision at slight and severe flooding, at the cost of a slightly larger RMSE, and for RSwinUNet, it mainly raises the recall.

## Text S9. Additional Results of the Application to Cyclone Gabrielle

This text gives additional results of Section 5.4 in the main text.

Table S9 adds the three models trained with our loss to Table 5 of the main text and gives the results at the three flooding severity levels. As on the 100-year test set, our loss raises the CSI of all three models. For all three flood variables, TG-PFT has a much lower precision and recall at slight and severe flooding, or at slow and moderate flow, than at extreme flooding or fast flow. At every level, its precision, recall, and RMSE are worse than on the 100-year test set in Table S5.

Figure S14 shows the hourly performance of TG-PFT on Cyclone Gabrielle, which Section 5.4 in the main text describes. As with the 100-year test set, the RMSE of all three flood variables rises again after the rain stops, and that of the water depth is largest at the end of the event.

## Text S10. Configurations and Additional Results of the Ablation Studies

This text describes the configurations of the ablation studies of Section 5.5 in the main text and gives additional results.

Each configuration is trained and evaluated on $\mathcal{D}_8$ with the settings of Text S5. PFT fuses the two inputs on the coarse grid and passes them through the same PFT blocks and AOI gate as TG-PFT. Its fine-grid topographic features are brought to the coarse grid by $n$ steps of $\text{PixelUnshuffle}_2$, each followed by a convolution. Its upsampling module consists of $n$ convolutions, each followed by $\text{PixelShuffle}_2$, and fuses no topographic features. PFT also has no global residual connection and has 2.747 M parameters, against 3.270 M for TG-PFT. Without the PFT blocks, the PFA layers and ConvFFNs are replaced by 12 residual blocks with $C_{\text{emb}} = 96$ channels, the width of the PFT blocks. Each residual block consists of a $3 \times 3$ convolution, a LeakyReLU activation, and a second $3 \times 3$ convolution, with a residual connection and a LeakyReLU activation after the addition. The 12 residual

blocks hold 1.993 M parameters, and the model has 3.225 M parameters, nearly as many as TG-PFT. Without the multi-scale guidance, $\mathbf{E}^{(n-j)}$ is removed from Equation 4 of the main text. The two convolutions of upsampling block $j$ then act on $\tilde{\mathbf{D}}^{(j)}$ alone, and the topographic features enter the model only through $\mathbf{E}^{(n)}$ in the shallow feature extraction module. This model has 3.187 M parameters. Without the residual connection, the interpolated coarse-grid flood map is not added in Equation 5 of the main text. Without the AOI gate, $\mathbf{F}_{\mathrm{sf}}$ and $\mathbf{F}_{\mathrm{df}}$ are not multiplied by $\Gamma_{\mathrm{AOI}}$, and the AOI mask remains a channel of $\mathbf{X}_{\mathrm{f}}$. Without the classification term, the model is trained with $\mathcal{L}_{\mathrm{reg}}$ only. Without the balanced sampling, the training samples are drawn in random order, each once per epoch.

Table S10 gives the ablation studies in Table 6 of the main text on the validation split. As on the 100-year test set, every configuration is worse than the full model in every column, and the decline is largest in the precision and the recall at slight and severe flooding and in the RMSE at extreme flooding. Of the multi-scale guidance, the classification term, and the balanced sampling, removing the balanced sampling lowers the precision and the recall at slight and severe flooding the most, on both the validation split and the 100-year test set. On the validation split, PFT again has a lower CSI than UNet with our loss in Table S8, but nearly the same RMSE, NSE, and $\rho$.

## Text S11. Computational Cost and Additional Results of the Downscaling Factor Study

This text describes how the computational cost of Section 5.6 in the main text is measured and gives additional results for Sections 5.6 and 6.2.

The MACs are counted with the fvcore library for one forward pass on one patch. The fvcore library does not count the sparse matrix multiplications in the attention of the

PFA layers, so their MACs are computed from the number of attention weights kept in each layer and added to the count. Element-wise operations, such as activations, normalizations, and the softmax, are not counted. The inference time is the median time of a forward pass on one patch over 100 passes after 20 warm-up passes, at a batch size of one in 32-bit floating point on an NVIDIA A100 GPU. It is measured with randomly initialized parameters, as it does not depend on their values. The MACs and the inference time per patch are multiplied by the number of patches of the test set. At $s = 2$, 4, 8, and 16, a flood map of the test set is covered by 2726, 725, 204, and 62 patches with at least one cell inside the AOI, and the test set holds 48 flood maps. The wall-clock times of BG-Flood are measured for the 100-year, 42 h flood scenario on NVIDIA A100 GPUs.

Table S11 gives the performance at each flooding severity level and the computational cost of TG-PFT at the four downscaling factors, which Section 5.6 in the main text describes. Each doubling of the downscaling factor adds one block to the topography encoder and one to the upsampling module, so the number of parameters increases with $s$. The fine-grid patch spans 1.0, 2.0, 4.1, and 8.2 km in each direction at $s = 2$, 4, 8, and 16. The MACs and the inference time per patch therefore increase with $s$, from 12.8 to 201.8 G and from 23.8 to 34.4 ms. The number of patches falls faster, so both fall over the test set. The PFT blocks work on the coarse grid and take 9.3 G MACs per patch at every downscaling factor. The upsampling module works on the fine-grid patch and takes 18.2%, 48.4%, 72.9%, and 87.2% of the MACs per patch at $s = 2$, 4, 8, and 16. At $s = 8$, it takes 45.5 of the 62.4 G MACs per patch, 32.6 G of them in the convolutions that fuse the feature maps of the topography encoder.

Figure S15 shows the hourly CSI and RMSE at the four downscaling factors. The CSI at the four downscaling factors differs most on the rising limb and little from the peak of the flooded area to the end of the event. At every downscaling factor, the RMSE rises steeply on the rising limb, fluctuates until the rain stops, and rises again during the recession. Before the rain stops, $s = 16$ has the lowest RMSE in most hours.

Table S12 compares the coarse-grid flood maps with the simulated fine-grid flood map. As $s$ increases, the coarse-grid flood map departs further from the aggregated flood map, with a lower CSI, a larger RMSE, and a larger mean water depth. It has fewer flooded cells than the aggregated flood map up to $s = 8$ but more at $s = 16$. Even the resolution-only flood map has a larger RMSE and a lower CSI than TG-PFT at every downscaling factor. TG-PFT thus recovers spatial detail that the coarse grid cannot resolve, as stated in Section 6.2 in the main text.

Figure S16 shows the $\mathrm{RMSE}^*$ and the CSI of TG-PFT at $s = 8$ against the distance to the nearest edge of the fine-grid patch. At all three hours, the CSI is lowest at the edge and rises toward the center of the patch, although not strictly monotonically. The $\mathrm{RMSE}^*$ falls toward the center at 14 h and 28 h but changes little with the distance at 46 h.

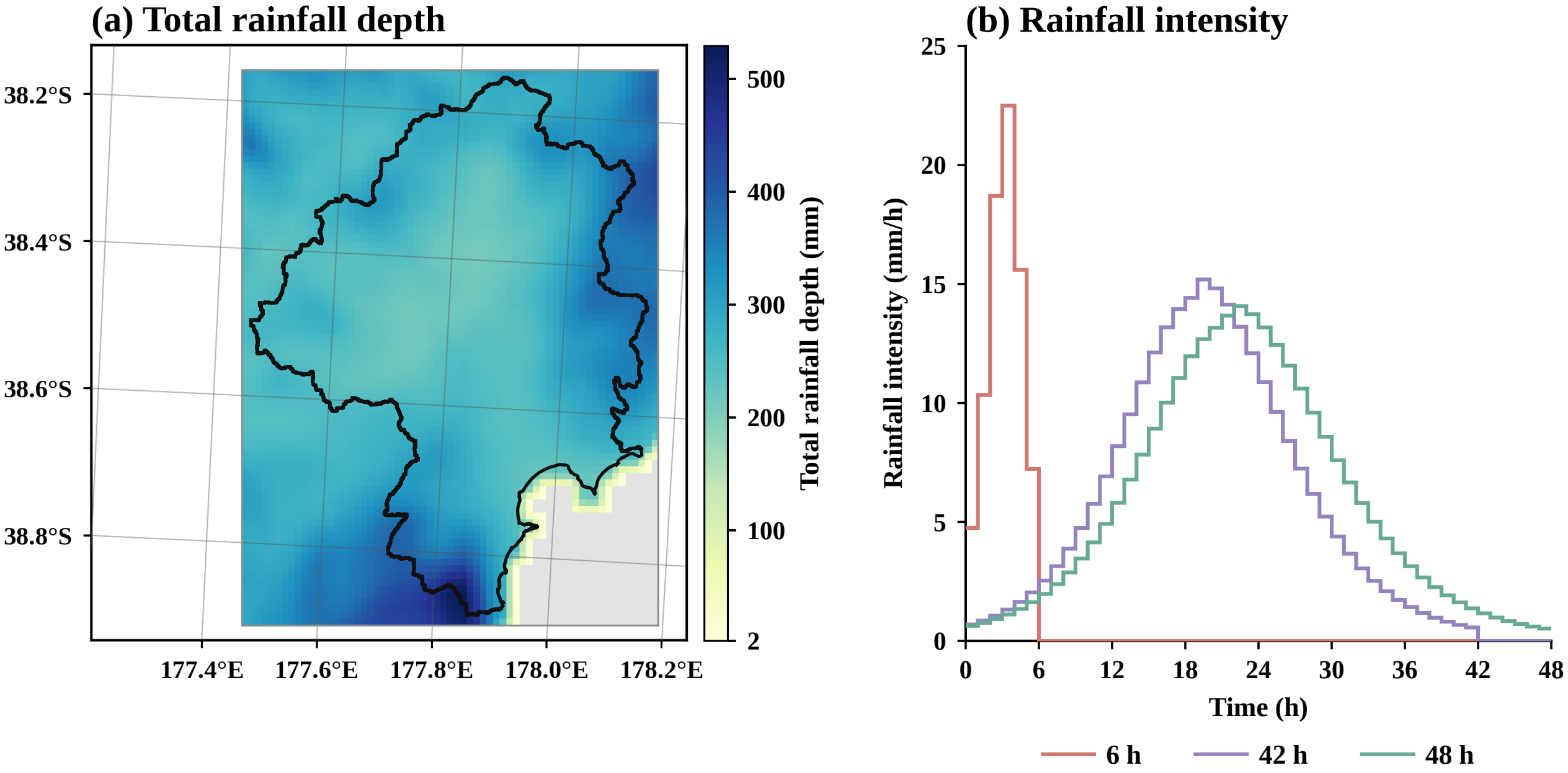


**Figure S1.** Design rainfall of the flood scenarios. (a) Total rainfall depth of the 100-year, 48 h flood scenario on its grid of 1 km cells, with the Gisborne catchments outlined in black. The depth ranges from 2.0 to 529.1 mm over the cells that receive rain and from 171.4 to 529.1 mm within the Gisborne catchments, and the offshore cells without rain are shown in gray. The map is projected in the New Zealand Transverse Mercator 2000 coordinate system (EPSG:2193). (b) Rainfall intensity of the 100-year flood scenarios with durations of 6, 42, and 48 h, averaged over the rainfall cells with their centers inside the Gisborne catchments. Each step gives the rainfall depth over one hour. The intensity peaks at 22.5, 15.2, and 14.1 mm/h in the hours ending at 4, 20, and 23 h, and the total rainfall depth averaged over the Gisborne catchments is 79.1, 256.9, and 272.7 mm.

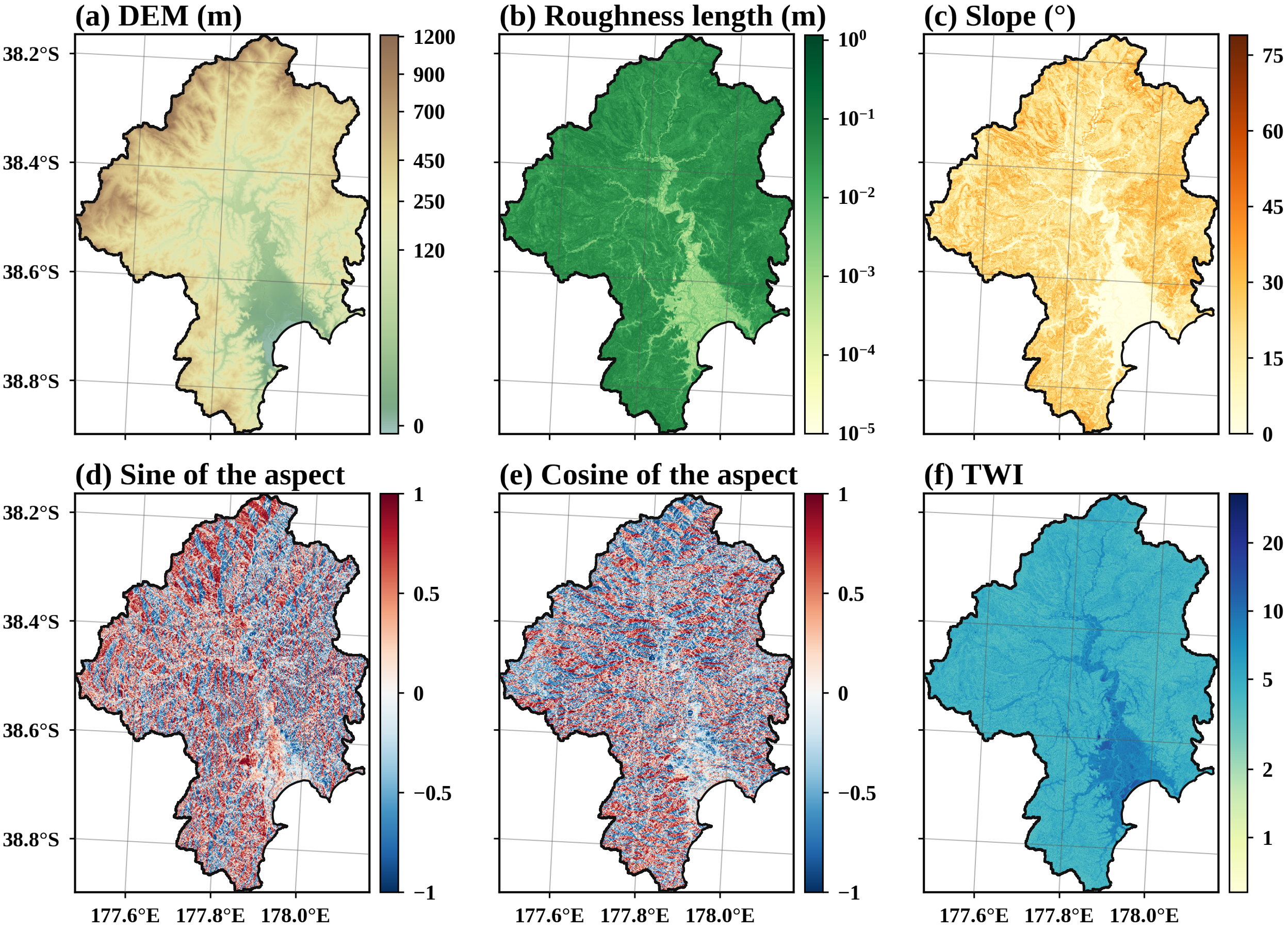


**Figure S2.** Topographic features of $\mathbf{X}_{\mathrm{f}}$ over the Gisborne catchments: (a) DEM, (b) roughness length, (c) slope, (d) sine and (e) cosine of the aspect, and (f) TWI. The seventh channel, the AOI mask, corresponds to the Gisborne catchments, outlined in black. The color bars span the ranges over the 8 m cells inside the Gisborne catchments: $-6.7$ to 1211.7 m for the DEM, $1 \times 10^{-5}$ to 1.16 m for the roughness length, 0 to $79.0^{\circ}$ for the slope, $-1$ to 1 for the sine and the cosine of the aspect, and 0.57 to 32.97 for the TWI. The color scales of the roughness length and the TWI are logarithmic, and that of the DEM follows Figure 3 of the main text. The maps are projected in the New Zealand Transverse Mercator 2000 coordinate system (EPSG:2193), and elevations are referenced to the New Zealand Vertical Datum 2016 (EPSG:7839).

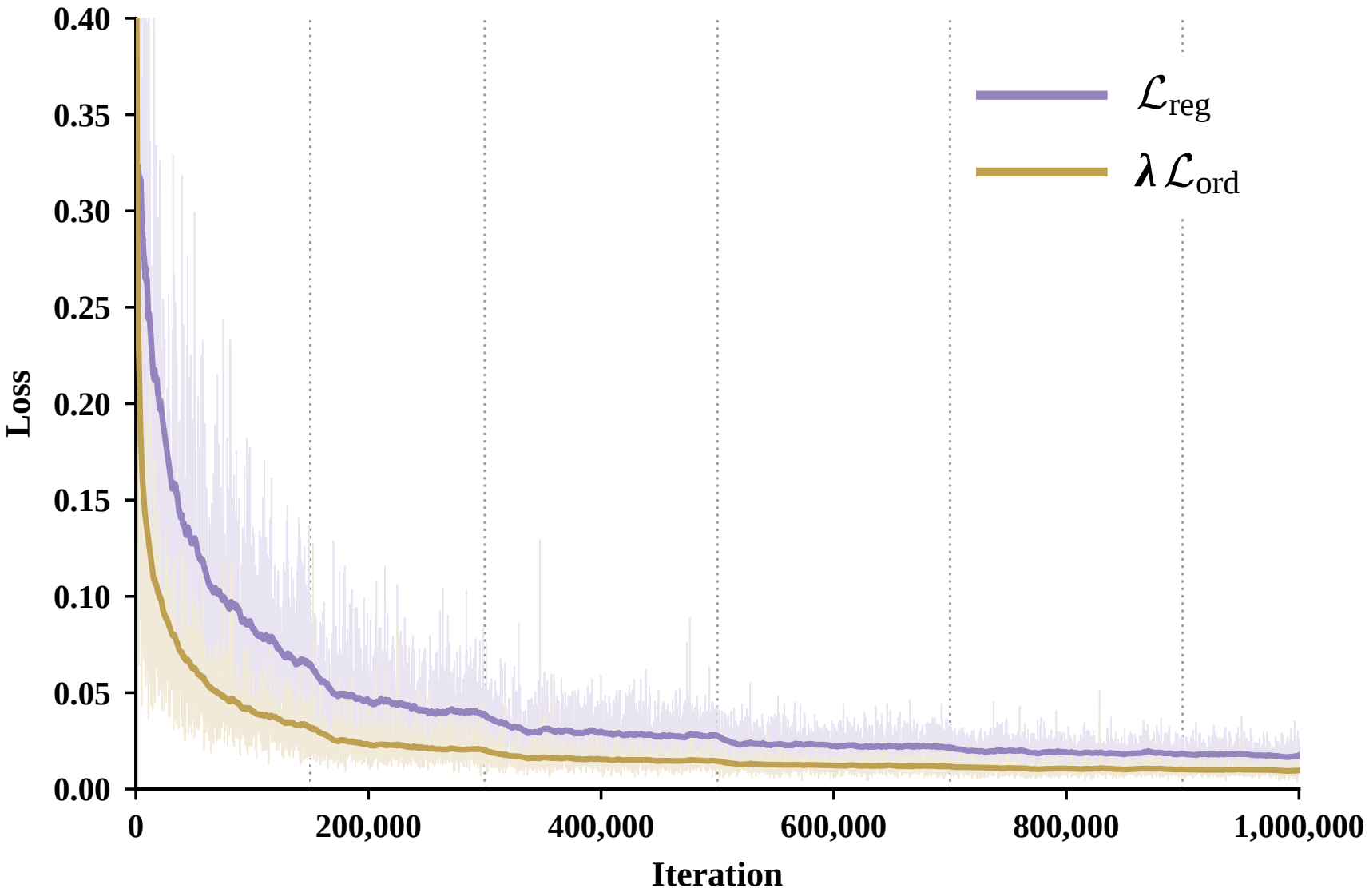


**Figure S3.** Training loss of TG-PFT for the water depth on $\mathcal{D}_8$. The two curves are the regression term $\mathcal{L}_{\text{reg}}$ and the weighted ordinal classification term $\lambda \mathcal{L}_{\text{ord}}$. Their sum is the loss function of Equation 7 of the main text. Faint lines show the values logged every 100 iterations, and solid lines their bias-corrected exponential moving average with a smoothing weight of 0.99. Losses above 0.40 in the first iterations are cut off. Dotted lines mark the iterations at which the learning rate is halved.

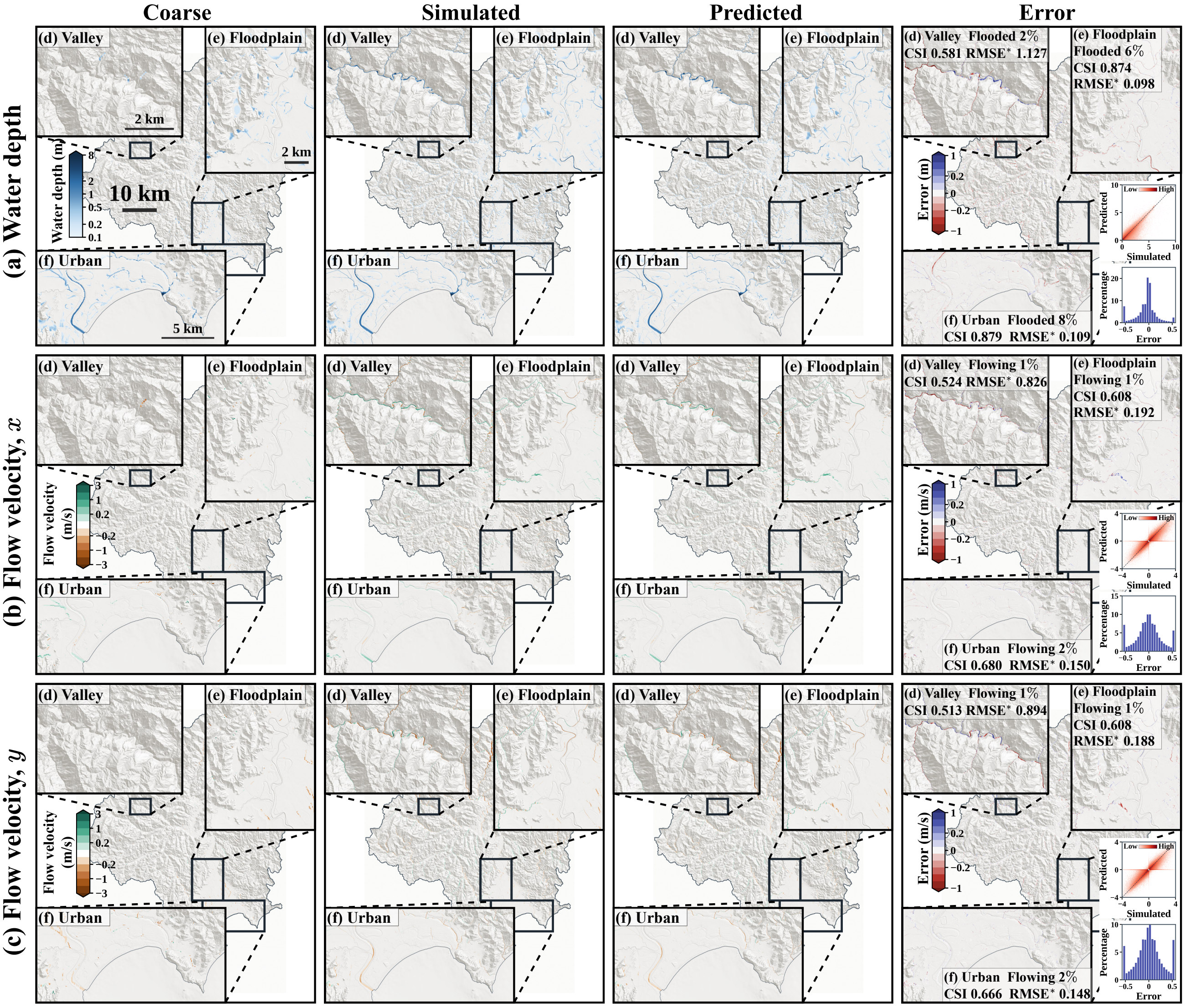


**Figure S4.** As Figure 5 of the main text, but at 14 h, before the peak of the flooded area.

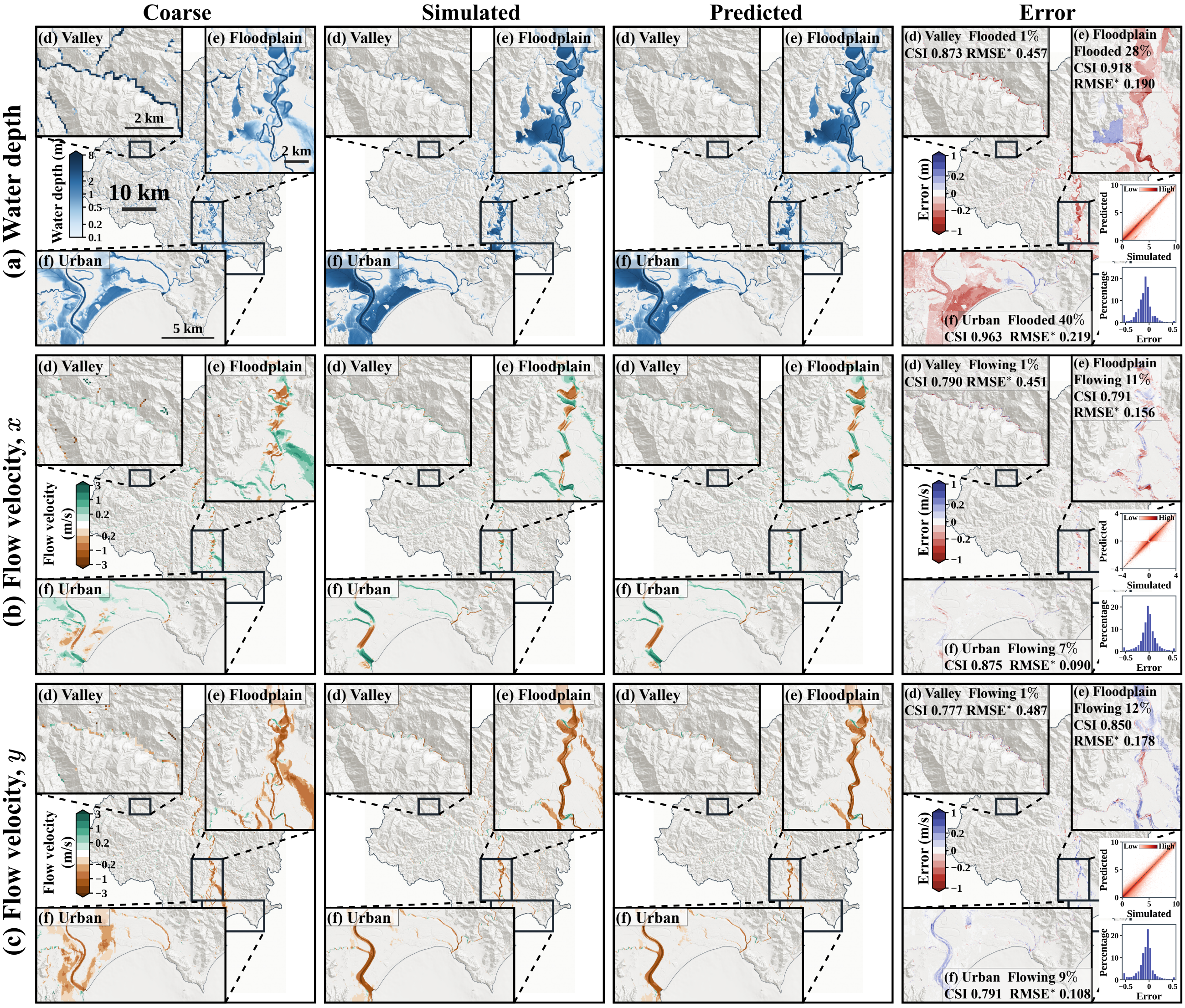


**Figure S5.** As Figure 5 of the main text, but at 40 h, after the peak of the flooded area.

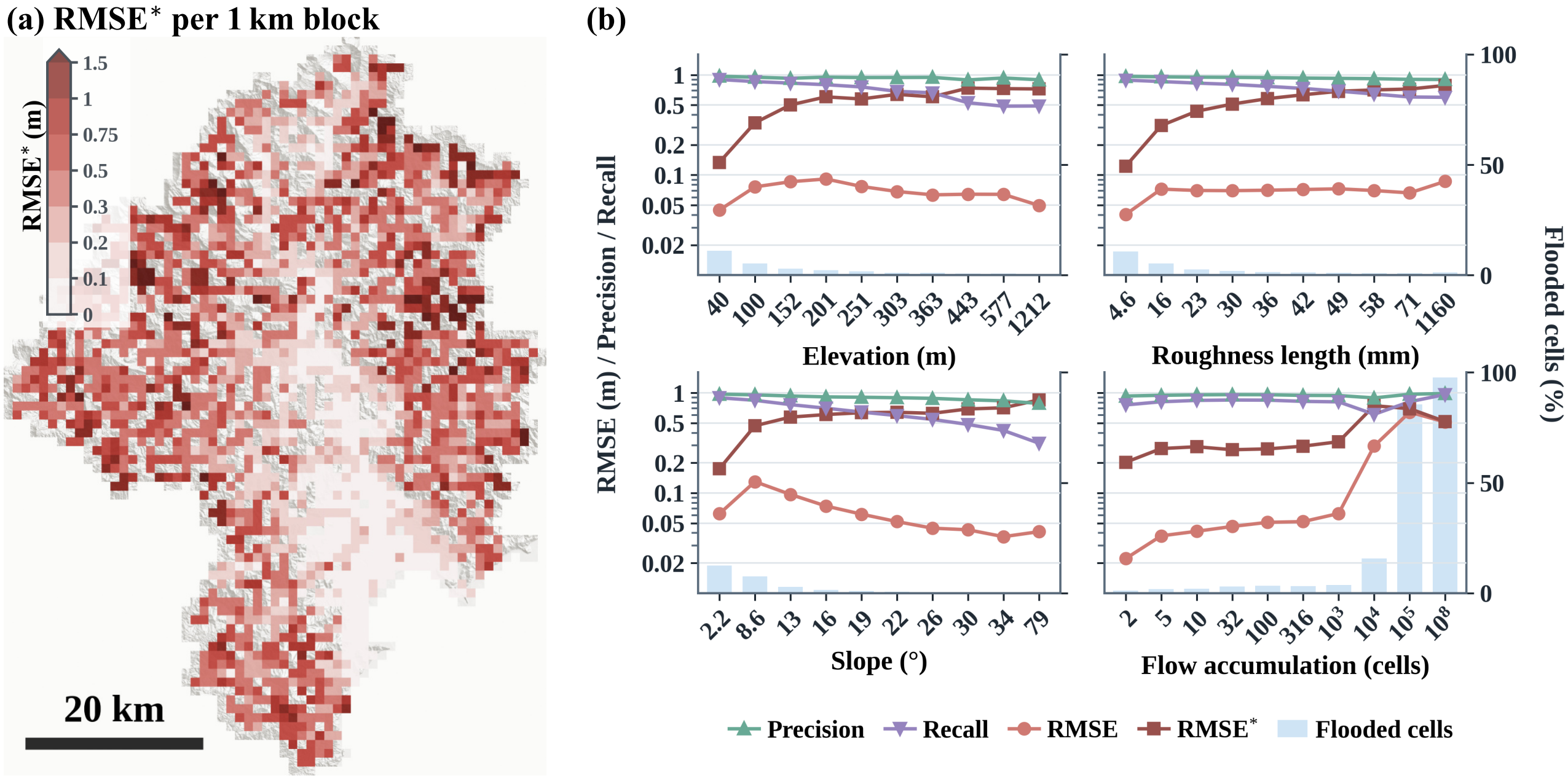


**Figure S6.** As Figure 6 of the main text, but at 14 h.

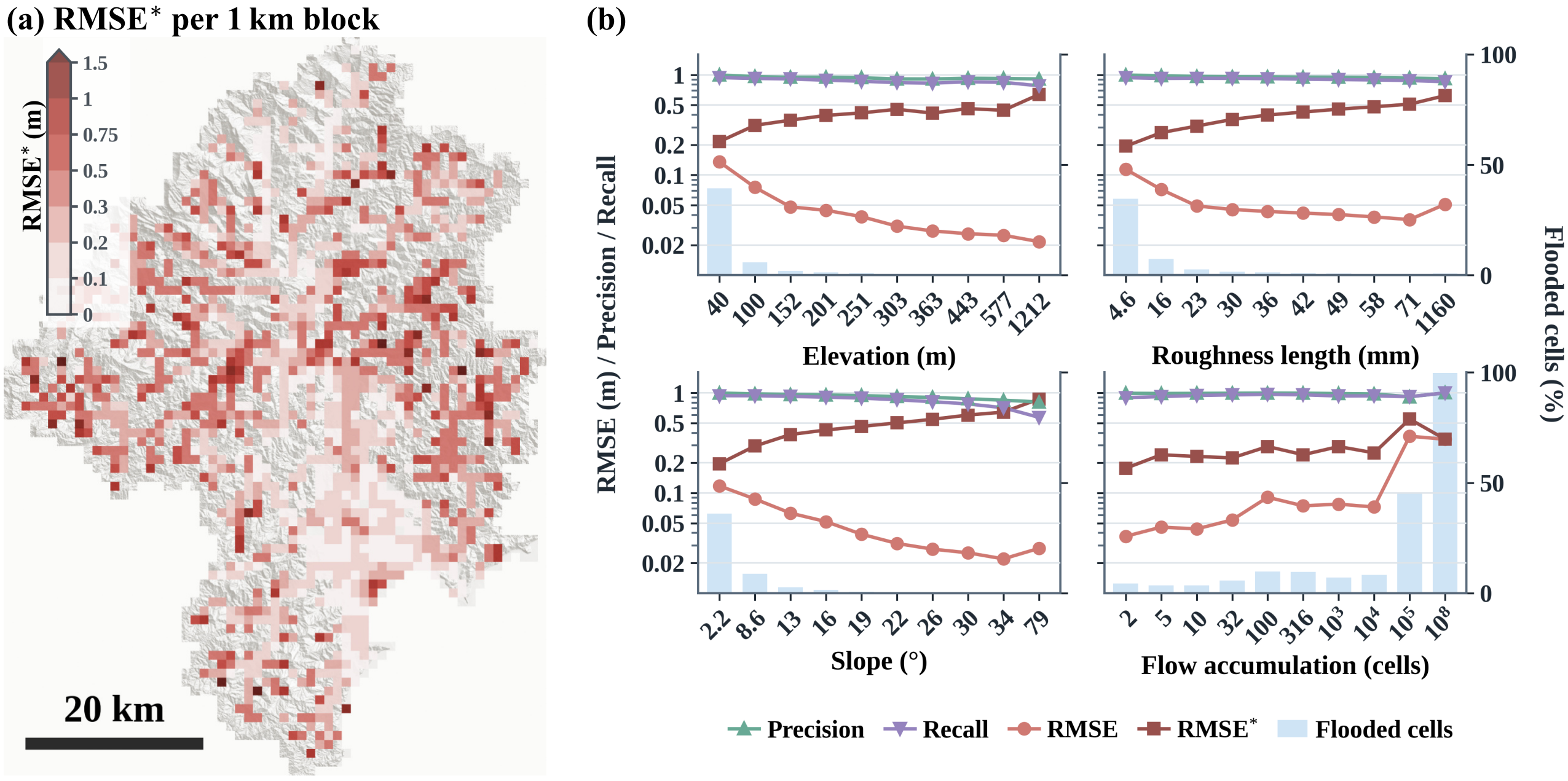


**Figure S7.** As Figure 6 of the main text, but at 40 h.

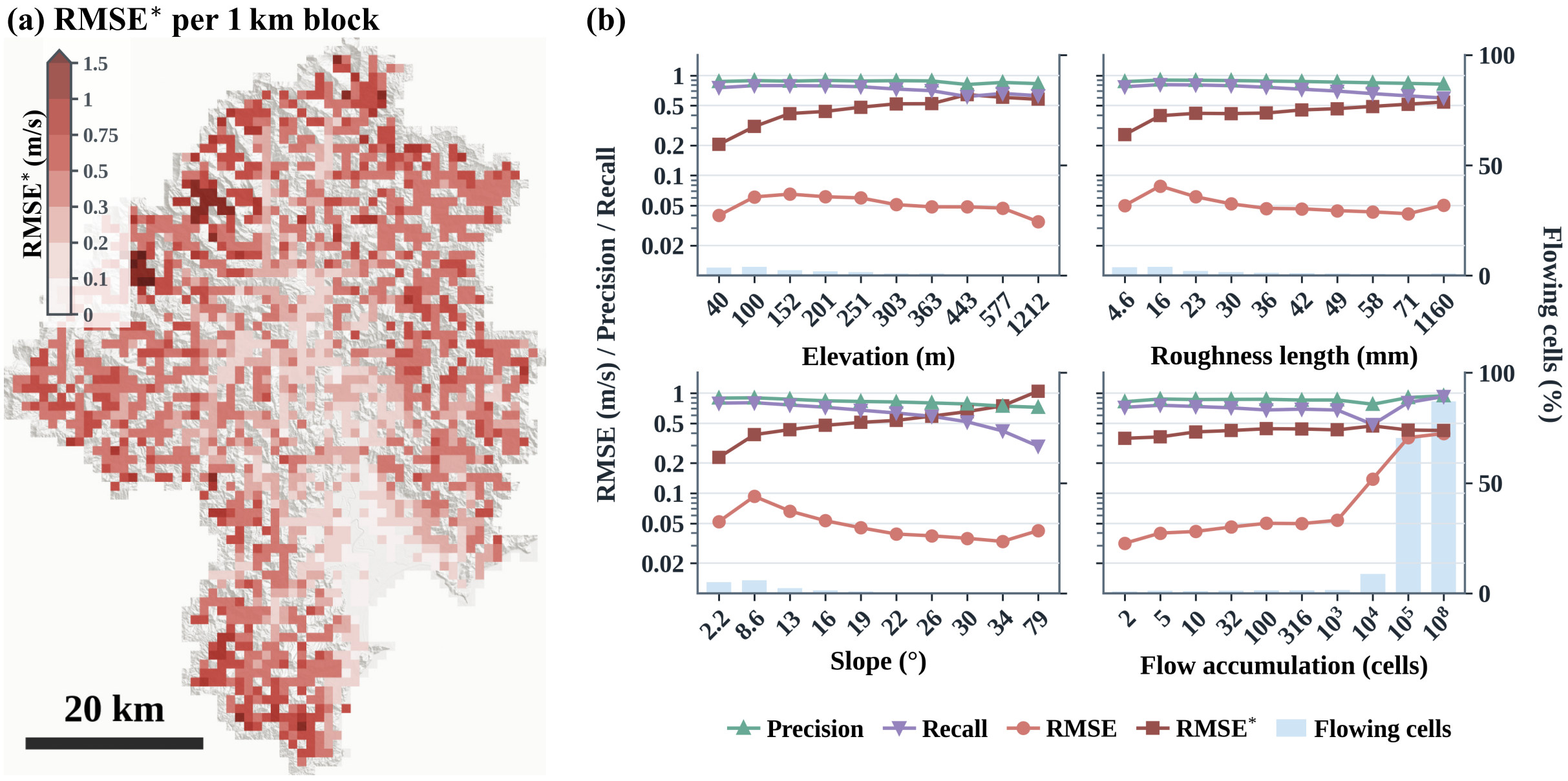


**Figure S8.** As Figure 6 of the main text, but for the flow velocity in the $x$ direction at 14 h, with flowing cells in place of flooded cells.

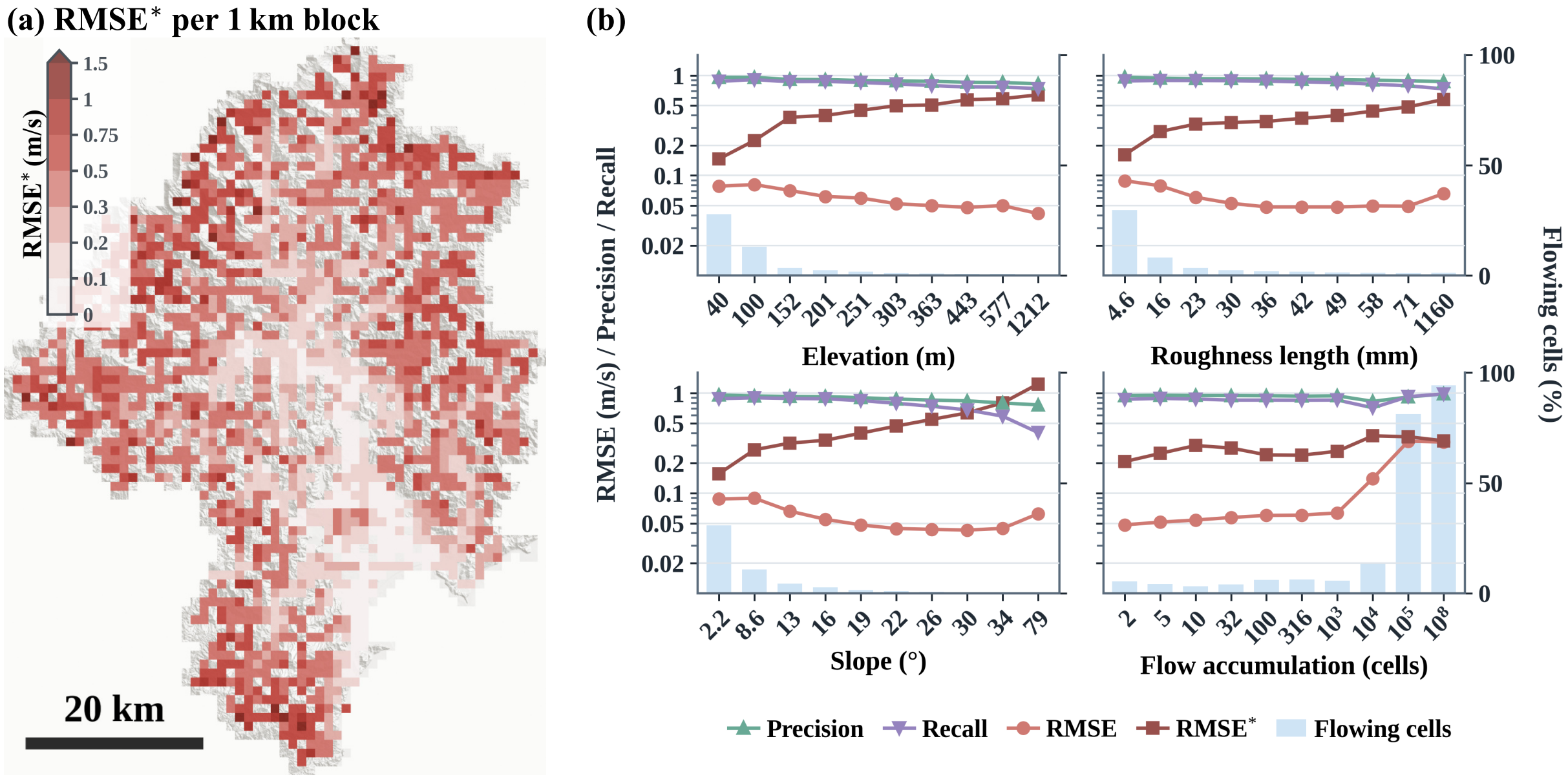


**Figure S9.** As Figure 6 of the main text, but for the flow velocity in the $x$ direction at 28 h, with flowing cells in place of flooded cells.

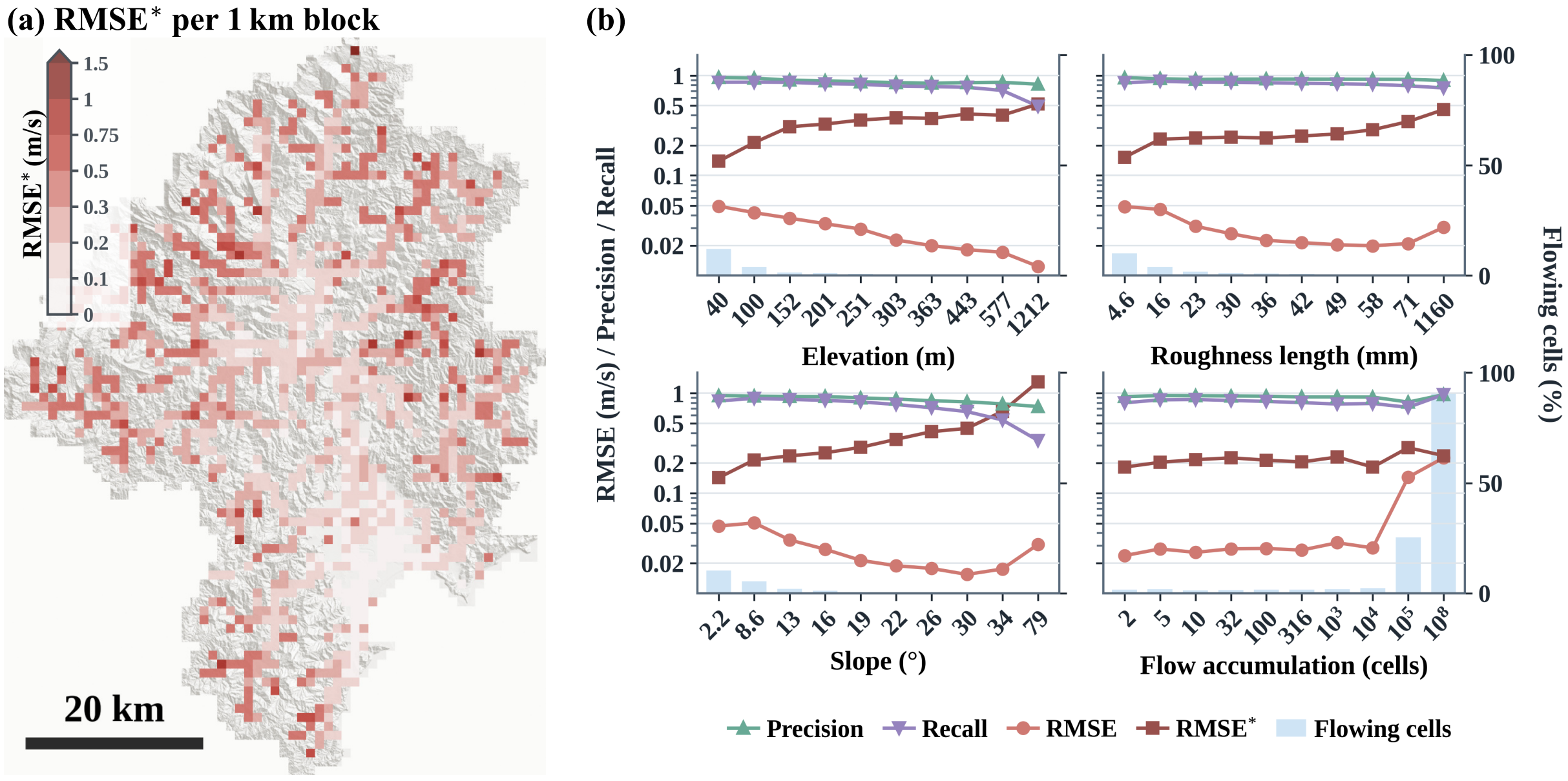


**Figure S10.** As Figure 6 of the main text, but for the flow velocity in the $x$ direction at 40 h, with flowing cells in place of flooded cells.

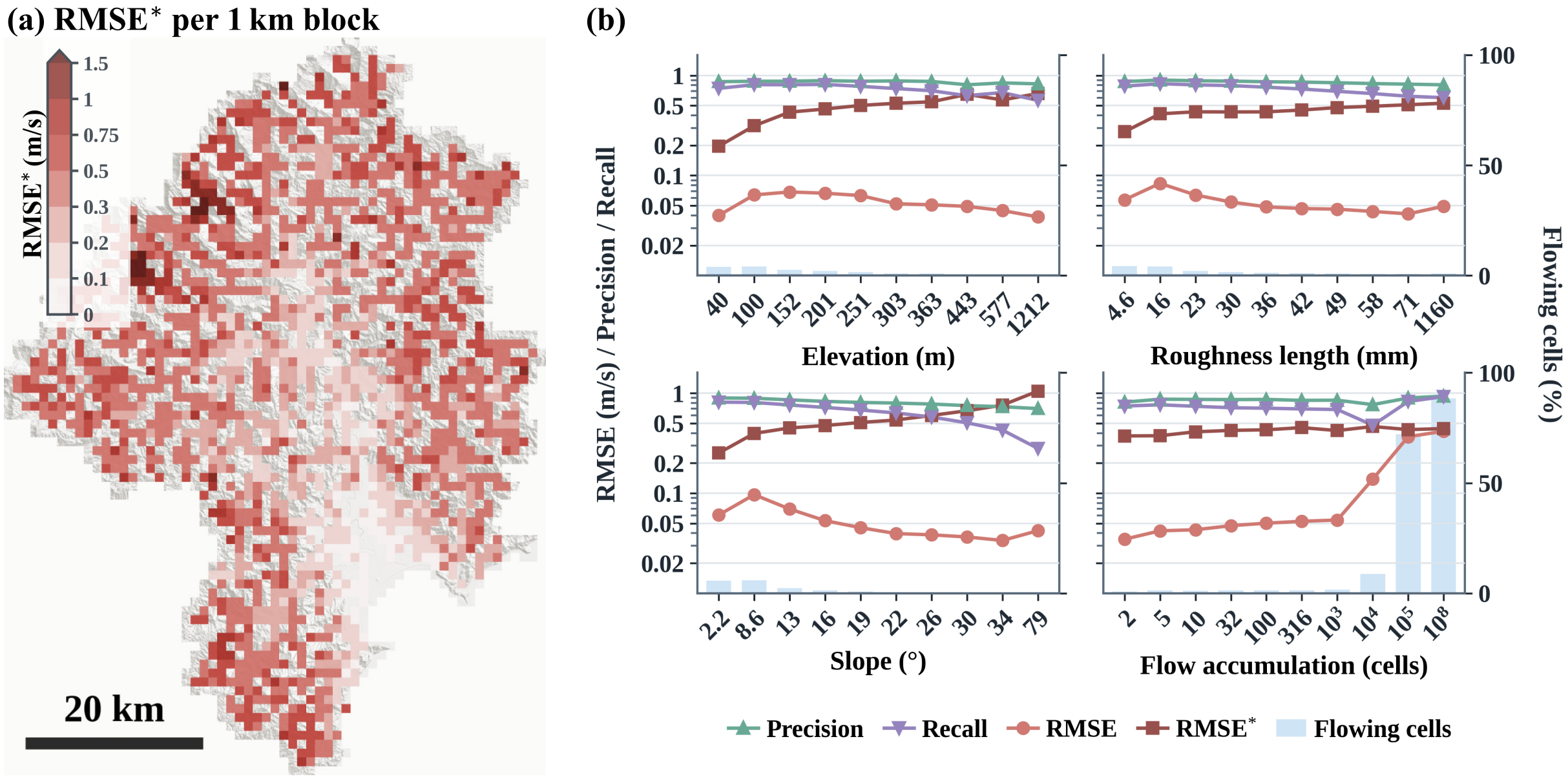


**Figure S11.** As Figure 6 of the main text, but for the flow velocity in the $y$ direction at 14 h, with flowing cells in place of flooded cells.

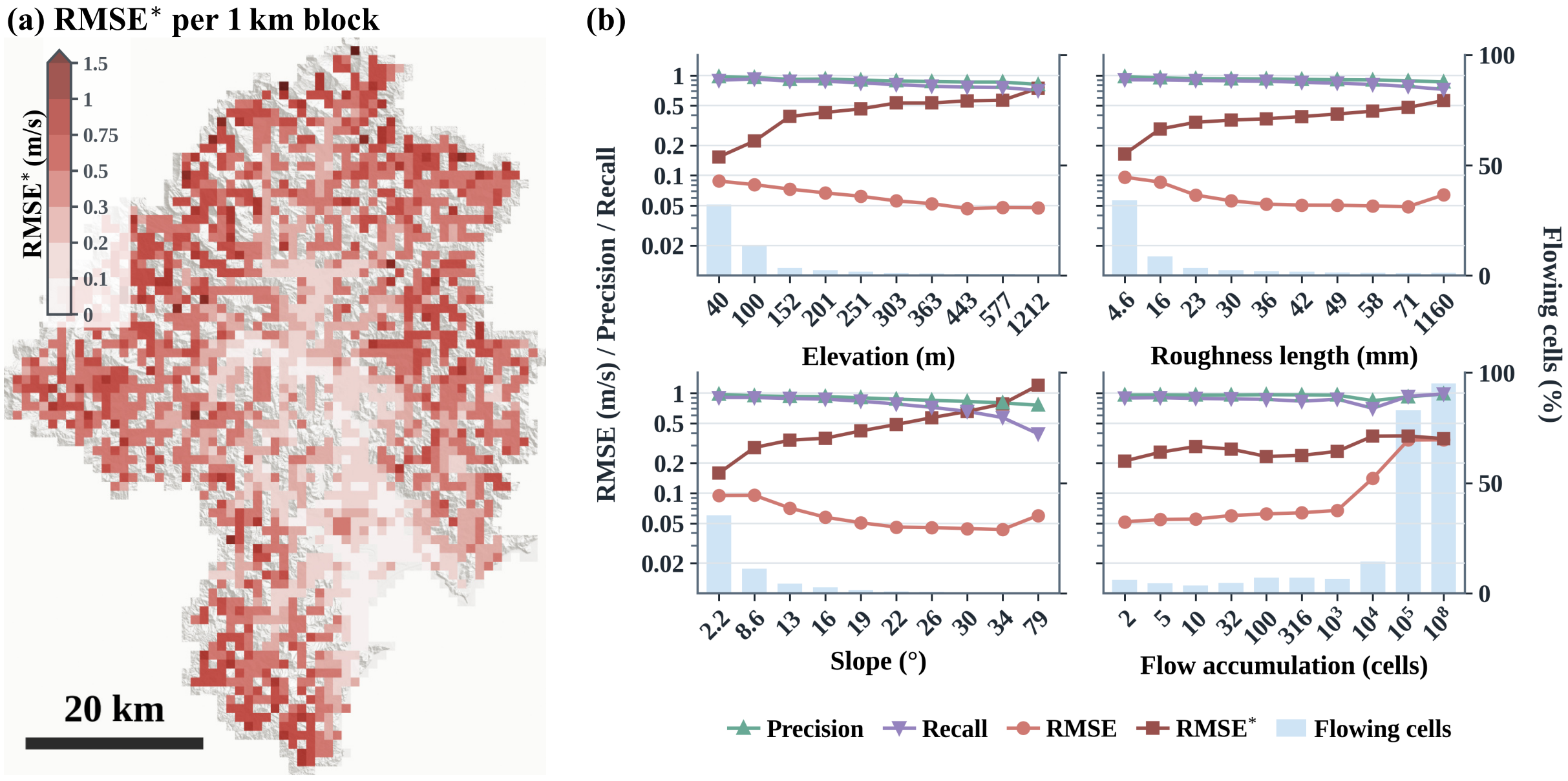


**Figure S12.** As Figure 6 of the main text, but for the flow velocity in the $y$ direction at 28 h, with flowing cells in place of flooded cells.

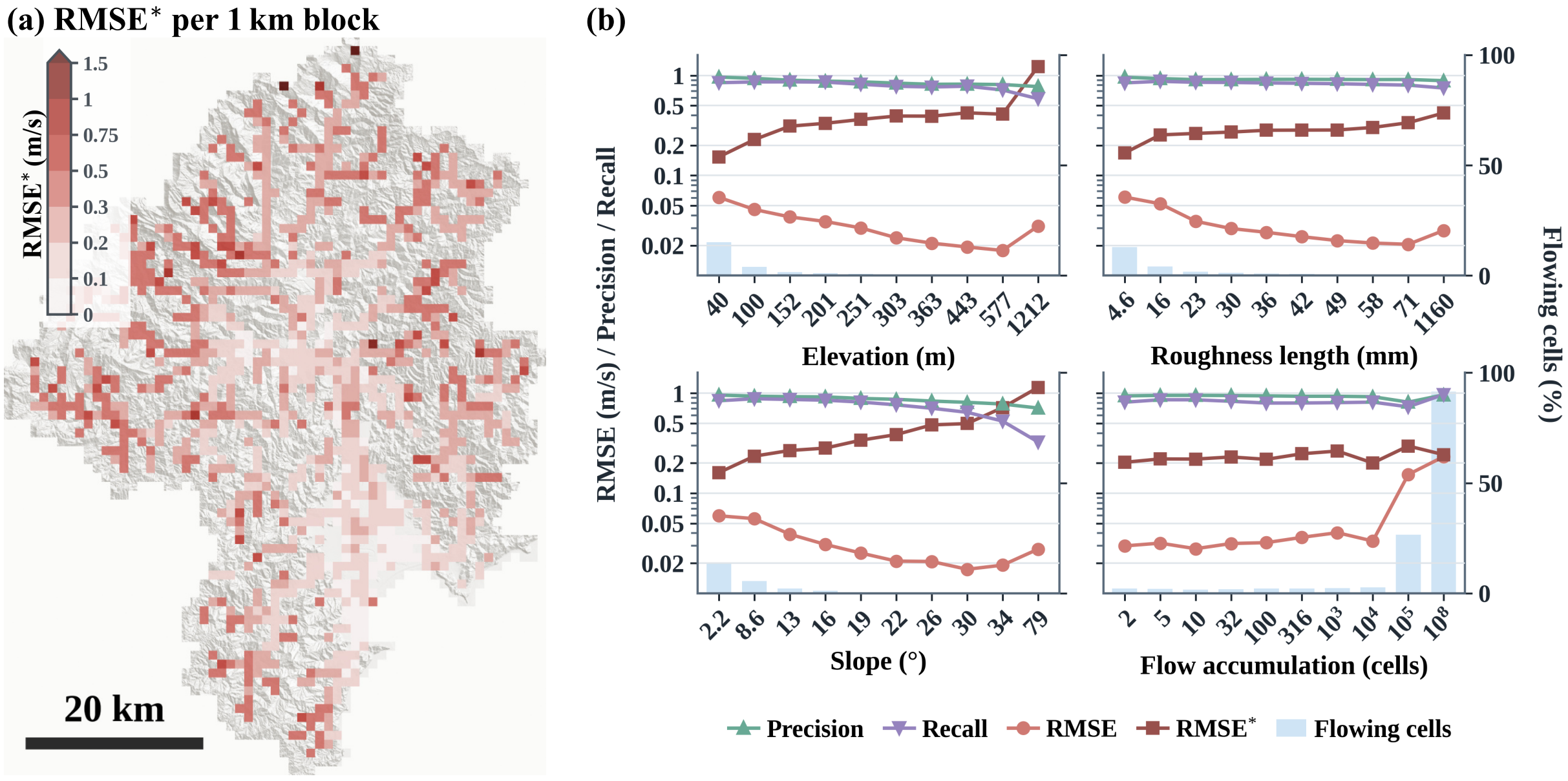


**Figure S13.** As Figure 6 of the main text, but for the flow velocity in the $y$ direction at 40 h, with flowing cells in place of flooded cells.

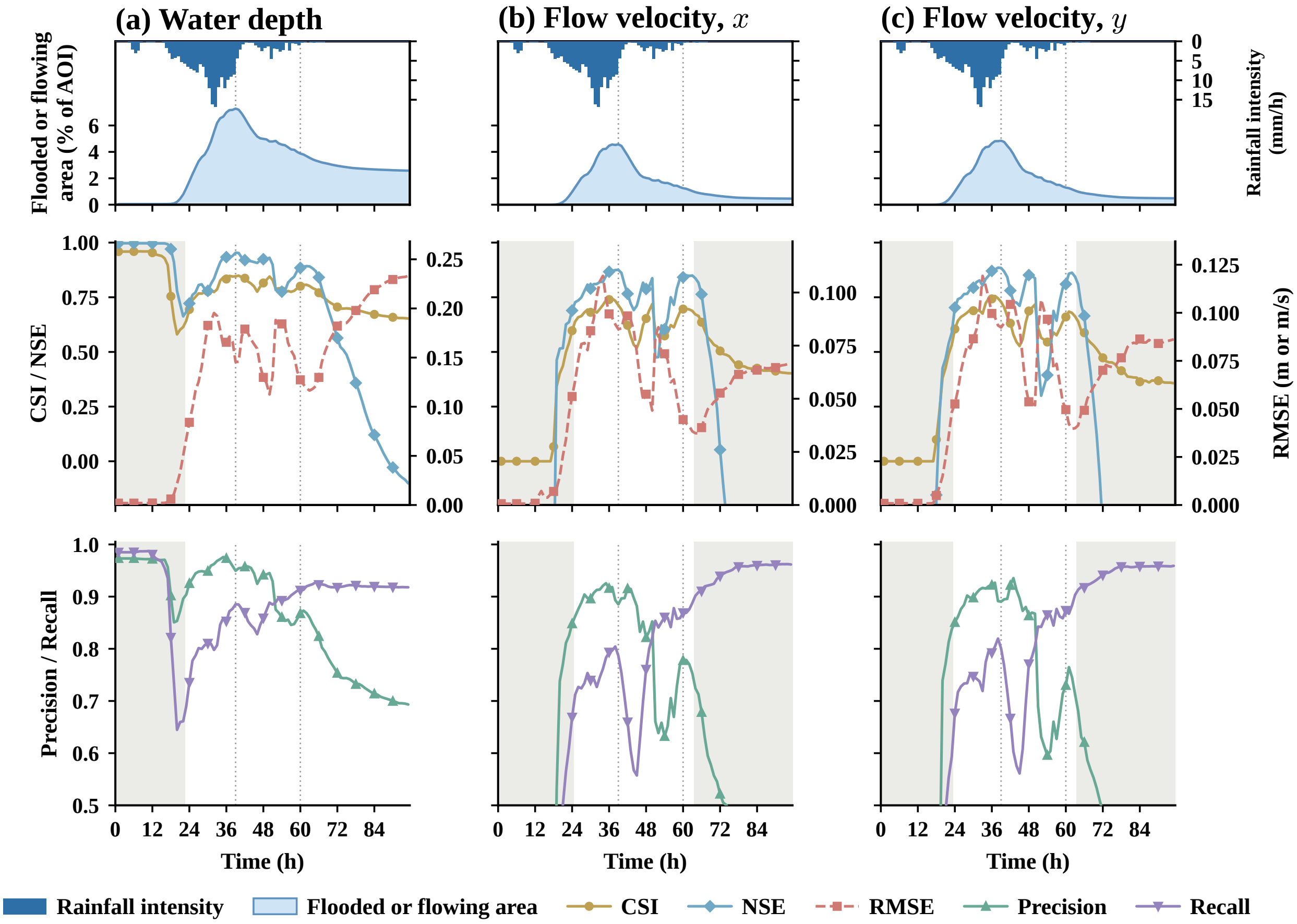


**Figure S14.** As Figure 4 of the main text, but over the 95 h of Cyclone Gabrielle. The dotted lines mark 39 h, the peak of the flooded area for the water depth, and 60 h, when the rain stops. The left axes of the middle and the bottom rows start at $-0.2$ and 0.5, and only values in the shaded hours fall below them.

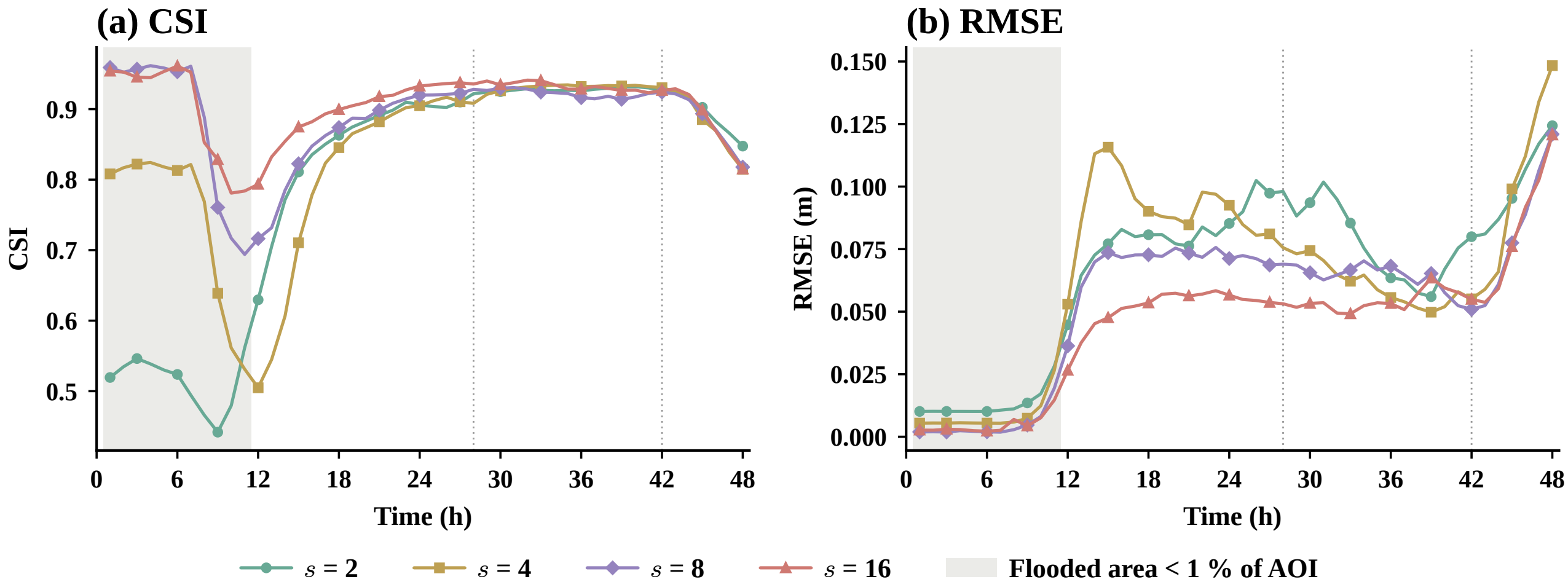


**Figure S15.** Hourly (a) CSI and (b) RMSE of TG-PFT for the water depth on the 100-year test set at the downscaling factors of 2, 4, 8, and 16, computed as in Figure 4 of the main text. The dotted lines mark 28 h, the peak of the flooded area, and 42 h, when the rain stops. In the shaded hours, the flooded area is below 1% of the AOI.

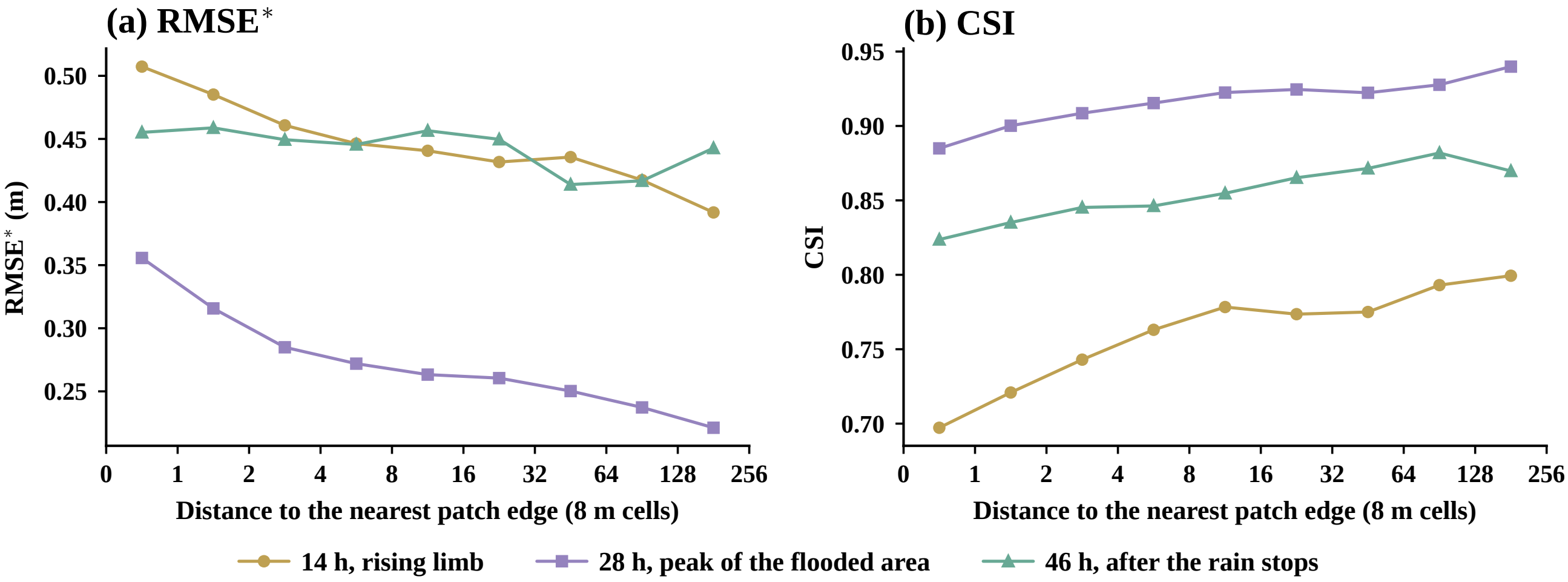


**Figure S16.** (a) RMSE$^*$ and (b) CSI of TG-PFT at $s = 8$ for the water depth on the 100-year test set against the distance to the nearest edge of the fine-grid patch, at 14 h on the rising limb, 28 h at the peak of the flooded area, and 46 h after the rain stops. The distance of each cell is defined as its minimum distance to the four edges of its fine-grid patch. The RMSE$^*$ is computed over the cells that are flooded in either the simulated or the predicted fine-grid flood map.

**Table S1.** Statistics of the transformation and the standardization in each dataset, computed over the fine-grid cells inside the area of interest (AOI) in the training split. The upper part gives the scale $c$ of the flood variable and the mean $\mu$ and the standard deviation $\sigma$ of $\operatorname{asinh}(a/c)$ in Equation S4, which are applied to the first channel of $\mathbf{X}_{\mathrm{c}}$ and to the training target. The lower part gives $\mu$ and $\sigma$ of the other standardized channels, which are the same for the three flood variables in $\mathcal{D}_8$. The DEM on both grids is standardized with the statistics of the 8 m DEM, and the coarse-grid water surface elevation, used only for the water depth, with those of the simulated fine-grid water surface elevation.

| **Dataset** | **Flood variable** | $\boldsymbol{c}$ | $\boldsymbol{\mu}$ | $\boldsymbol{\sigma}$ |
|---|---|---|---|---|
| $\mathcal{D}_2$ | Water depth | 1 m | 0.0255 | 0.1855 |
| $\mathcal{D}_4$ | Water depth | 1 m | 0.0256 | 0.1859 |
| $\mathcal{D}_8$ | Water depth | 1 m | 0.0255 | 0.1853 |
| $\mathcal{D}_{16}$ | Water depth | 1 m | 0.0261 | 0.1878 |
| $\mathcal{D}_8$ | Flow velocity in the $x$ direction | 1 m/s | 0.0020 | 0.0885 |
| $\mathcal{D}_8$ | Flow velocity in the $y$ direction | 1 m/s | −0.0051 | 0.0989 |

| **Dataset** | **DEM (m)** | | **Roughness length (m)** | | **TWI** | | **Water surface elevation (m)** | |
|---|---|---|---|---|---|---|---|---|
| | $\boldsymbol{\mu}$ | $\boldsymbol{\sigma}$ | $\boldsymbol{\mu}$ | $\boldsymbol{\sigma}$ | $\boldsymbol{\mu}$ | $\boldsymbol{\sigma}$ | $\boldsymbol{\mu}$ | $\boldsymbol{\sigma}$ |
| $\mathcal{D}_2$ | 284.2 | 206.7 | 0.0380 | 0.0253 | 5.08 | 2.31 | 284.2 | 206.7 |
| $\mathcal{D}_4$ | 283.4 | 205.9 | 0.0380 | 0.0253 | 5.08 | 2.31 | 283.4 | 205.8 |
| $\mathcal{D}_8$ | 284.0 | 207.0 | 0.0379 | 0.0253 | 5.08 | 2.32 | 284.0 | 207.0 |
| $\mathcal{D}_{16}$ | 280.6 | 204.3 | 0.0379 | 0.0253 | 5.09 | 2.32 | 280.6 | 204.2 |

**Table S2.** Distribution of the flood variables over the fine-grid cells inside the AOI in the training split of $\mathcal{D}_8$. The dry and the nonflowing cells are given as a percentage of all cells, and the cells at each of the other three flooding severity levels as a percentage of the flooded or flowing cells. The median, the 99th percentile, and the maximum are also taken over the flooded or flowing cells. For the flow velocities, the levels and these three statistics use the magnitude, and the maximum of 10 m/s is the limit set in BG-Flood, as described in Text S3. $\mathcal{D}_2$, $\mathcal{D}_4$, $\mathcal{D}_8$, and $\mathcal{D}_{16}$ are built from the same 8 m fine-grid simulations, so the distribution of the water depth is nearly the same in all four, as described in Text S4.

| **Dataset** | **Dry (%)** | **Flooded cells (%)** | | | **Flooded cells** | | |
|---|---|---|---|---|---|---|---|
| | | **Slight** | **Severe** | **Extreme** | **Median** | **99th percentile** | **Maximum** |
| **Water depth** (m) | | | | | | | |
| $\mathcal{D}_8$ | 97.0 | 38.4 | 21.3 | 40.2 | 0.73 | 8.0 | 21.7 |

| **Dataset** | **Nonflowing (%)** | **Flowing cells (%)** | | | **Flowing cells** | | |
|---|---|---|---|---|---|---|---|
| | | **Slow** | **Moderate** | **Fast** | **Median** | **99th percentile** | **Maximum** |
| **Flow velocity in the $x$ direction** (m/s) | | | | | | | |
| $\mathcal{D}_8$ | 98.6 | 51.5 | 25.2 | 23.3 | 0.48 | 3.2 | 10.0 |
| **Flow velocity in the $y$ direction** (m/s) | | | | | | | |
| $\mathcal{D}_8$ | 98.4 | 47.9 | 25.2 | 26.9 | 0.53 | 3.5 | 10.0 |

**Table S3.** Hyperparameters of TG-PFT in the upper part, UNet in the middle part, and SwinFlood and RSwinUNet in the lower part. The symbols are defined in Section 3 of the main text.

| **Hyperparameter of TG-PFT** | **Value** |
| --- | --- |
| Channels of $\mathbf{X}_{\mathrm{c}}$, $C_{\mathrm{c}}$ | 3 (water depth), 2 (flow velocities) |
| Channels of $\mathbf{X}_{\mathrm{f}}$, $C_{\mathrm{f}}$ | 7 |
| Topography encoder channels $C_{\mathrm{E}}^{(0)}, \ldots, C_{\mathrm{E}}^{(n)}$ | |
| $s = 2$ | 32, 64 |
| $s = 4$ | 32, 48, 64 |
| $s = 8$ | 32, 48, 64, 64 |
| $s = 16$ | 24, 32, 48, 64, 64 |
| Output channels of the upsampling blocks, $C_{\mathrm{br}}$ | 64 |
| Token | 1 coarse-grid cell |
| Embedding channels, $C_{\mathrm{emb}}$ | 96 |
| PFT blocks, $N_{\mathrm{PFT}}$ | 4 |
| PFA layers per block, $N_{\mathrm{PFA}}^{(b)}$ | 2, 4, 6, 6 (18 in total) |
| Attention heads | 6 |
| Attention window (tokens) | $16 \times 16$ |
| Attention weights kept per cell, $k^{(\ell)}$ | 256, 128, 64, 32 (one per block) |
| ConvFFN expansion ratio | 2 |
| ConvFFN depthwise convolution kernel | $7 \times 7$ |
| AOI gate, $\alpha$ | 0.5 |
| Weight of $\mathcal{L}_{\mathrm{ord}}$, $\lambda$ | 0.2 |

| **Hyperparameter of UNet** | **Value** |
| --- | --- |
| Output channels of the encoder residual units | 64, 128, 256 |
| Output channels of the bottleneck residual unit | 512 |
| Output channels of the decoder residual units | 256, 128, 64 |

| **Hyperparameter** | **SwinFlood** | **RSwinUNet** |
| --- | --- | --- |
| Token | 1 coarse-grid cell | $4 \times 4$ fine-grid cells |
| Embedding channels | 128 | 96 |
| Swin Transformer layers per block | 6, 6, 6 | 2, 2, 2, 2 (encoder) |
| | | 2, 2, 2 (decoder) |
| Attention heads | 8 | 3, 6, 12, 24 (encoder) |
| | | 12, 6, 3 (decoder) |
| Attention window (tokens) | $8 \times 8$ | $8 \times 8$ |
| MLP ratio | 2 | 4 |

**Table S4.** Performance of TG-PFT trained on $\mathcal{D}_8$ for each flood variable on the validation split and the six test sets, with the bicubic interpolation of the coarse-grid flood map in brackets. As in the upper part of Table 3 of the main text, results are computed over all cells within the AOI.

| Evaluation set | RMSE | NSE | Correlation $\rho$ | Precision | Recall | CSI |
|---|---|---|---|---|---|---|
| **Water depth** (m) | | | | | | |
| Validation split | 0.054 (0.411) | 0.977 (−0.344) | 0.988 (0.348) | 0.970 (0.396) | 0.933 (0.555) | 0.907 (0.301) |
| 2-year | 0.066 (0.279) | 0.939 (−0.104) | 0.970 (0.249) | 0.933 (0.359) | 0.913 (0.455) | 0.856 (0.251) |
| 5-year | 0.058 (0.351) | 0.967 (−0.223) | 0.983 (0.276) | 0.945 (0.368) | 0.926 (0.496) | 0.879 (0.268) |
| 10-year | 0.056 (0.405) | 0.975 (−0.316) | 0.987 (0.294) | 0.957 (0.380) | 0.926 (0.528) | 0.889 (0.283) |
| 50-year | 0.063 (0.537) | 0.979 (−0.532) | 0.989 (0.322) | 0.963 (0.411) | 0.926 (0.595) | 0.894 (0.321) |
| 100-year | 0.062 (0.590) | 0.982 (−0.597) | 0.991 (0.335) | 0.970 (0.423) | 0.929 (0.625) | 0.903 (0.337) |
| 1000-year | 0.068 (0.705) | 0.985 (−0.616) | 0.993 (0.400) | 0.970 (0.457) | 0.934 (0.719) | 0.908 (0.388) |
| **Flow velocity in the $x$ direction** (m/s) | | | | | | |
| Validation split | 0.035 (0.162) | 0.917 (−0.821) | 0.958 (0.166) | 0.915 (0.252) | 0.877 (0.307) | 0.811 (0.160) |
| 2-year | 0.033 (0.128) | 0.884 (−0.792) | 0.941 (0.056) | 0.872 (0.168) | 0.857 (0.138) | 0.761 (0.082) |
| 5-year | 0.035 (0.154) | 0.905 (−0.879) | 0.951 (0.088) | 0.900 (0.199) | 0.861 (0.193) | 0.786 (0.108) |
| 10-year | 0.038 (0.172) | 0.907 (−0.925) | 0.952 (0.108) | 0.907 (0.215) | 0.860 (0.231) | 0.790 (0.125) |
| 50-year | 0.044 (0.207) | 0.911 (−0.972) | 0.955 (0.153) | 0.908 (0.247) | 0.861 (0.324) | 0.792 (0.163) |
| 100-year | 0.047 (0.220) | 0.912 (−0.959) | 0.955 (0.174) | 0.914 (0.262) | 0.864 (0.370) | 0.799 (0.181) |
| 1000-year | 0.056 (0.254) | 0.910 (−0.868) | 0.954 (0.248) | 0.919 (0.312) | 0.867 (0.521) | 0.806 (0.243) |
| **Flow velocity in the $y$ direction** (m/s) | | | | | | |
| Validation split | 0.038 (0.167) | 0.925 (−0.454) | 0.962 (0.221) | 0.916 (0.288) | 0.877 (0.337) | 0.812 (0.184) |
| 2-year | 0.037 (0.132) | 0.882 (−0.483) | 0.940 (0.082) | 0.866 (0.198) | 0.856 (0.157) | 0.755 (0.096) |
| 5-year | 0.038 (0.159) | 0.912 (−0.536) | 0.955 (0.120) | 0.897 (0.224) | 0.867 (0.209) | 0.788 (0.121) |
| 10-year | 0.041 (0.175) | 0.916 (−0.534) | 0.957 (0.149) | 0.906 (0.239) | 0.864 (0.247) | 0.793 (0.138) |
| 50-year | 0.048 (0.212) | 0.921 (−0.541) | 0.960 (0.206) | 0.909 (0.277) | 0.862 (0.350) | 0.793 (0.183) |
| 100-year | 0.050 (0.225) | 0.925 (−0.517) | 0.962 (0.233) | 0.919 (0.296) | 0.872 (0.402) | 0.810 (0.206) |
| 1000-year | 0.061 (0.259) | 0.922 (−0.422) | 0.960 (0.328) | 0.923 (0.359) | 0.875 (0.569) | 0.815 (0.282) |

**Table S5.** Performance of TG-PFT at each flooding severity level on the validation split and the six test sets for each flood variable, with the bicubic interpolation of the coarse-grid flood map in brackets. Results are computed as in the middle and lower parts of Table 3 of the main text, and Sign is the sign agreement of the flow velocities, as defined in Text S6.

| **Evaluation set** | **Slight flooding** | | | **Severe flooding** | | | **Extreme flooding** | | |
|---|---|---|---|---|---|---|---|---|---|
| | **Precision** | **Recall** | **RMSE** | **Precision** | **Recall** | **RMSE** | **Precision** | **Recall** | **RMSE** |
| **Water depth** (m) | | | | | | | | | |
| Validation split | 0.870 (0.149) | 0.795 (0.275) | 0.135 (0.803) | 0.815 (0.123) | 0.819 (0.177) | 0.205 (1.021) | 0.957 (0.354) | 0.940 (0.346) | 0.417 (2.480) |
| 2-year | 0.810 (0.158) | 0.744 (0.278) | 0.212 (0.445) | 0.723 (0.126) | 0.737 (0.151) | 0.314 (0.674) | 0.882 (0.278) | 0.905 (0.189) | 0.599 (2.664) |
| 5-year | 0.814 (0.140) | 0.757 (0.255) | 0.163 (0.618) | 0.754 (0.111) | 0.770 (0.148) | 0.241 (0.787) | 0.920 (0.274) | 0.926 (0.240) | 0.456 (2.565) |
| 10-year | 0.822 (0.140) | 0.754 (0.255) | 0.152 (0.738) | 0.752 (0.112) | 0.767 (0.164) | 0.228 (0.897) | 0.937 (0.277) | 0.926 (0.267) | 0.408 (2.500) |
| 50-year | 0.801 (0.145) | 0.735 (0.269) | 0.160 (0.985) | 0.740 (0.123) | 0.754 (0.195) | 0.233 (1.150) | 0.954 (0.315) | 0.924 (0.342) | 0.386 (2.446) |
| 100-year | 0.808 (0.143) | 0.738 (0.274) | 0.151 (1.081) | 0.751 (0.126) | 0.759 (0.208) | 0.217 (1.249) | 0.963 (0.340) | 0.929 (0.383) | 0.362 (2.443) |
| 1000-year | 0.794 (0.143) | 0.725 (0.284) | 0.159 (1.295) | 0.750 (0.129) | 0.751 (0.231) | 0.225 (1.459) | 0.964 (0.418) | 0.942 (0.532) | 0.346 (2.426) |

| **Evaluation set** | **Slow flow** | | | **Moderate flow** | | | **Fast flow** | | | **Sign** |
|---|---|---|---|---|---|---|---|---|---|---|
| | **Precision** | **Recall** | **RMSE** | **Precision** | **Recall** | **RMSE** | **Precision** | **Recall** | **RMSE** | |
| **Flow velocity in the $x$ direction** (m/s) | | | | | | | | | | |
| Validation split | 0.756 (0.125) | 0.733 (0.203) | 0.139 (0.310) | 0.743 (0.101) | 0.717 (0.089) | 0.240 (0.668) | 0.915 (0.157) | 0.846 (0.114) | 0.454 (1.616) | 0.997 |
| 2-year | 0.675 (0.089) | 0.666 (0.104) | 0.169 (0.283) | 0.672 (0.046) | 0.661 (0.021) | 0.269 (0.703) | 0.852 (0.017) | 0.825 (0.008) | 0.461 (1.665) | 0.997 |
| 5-year | 0.705 (0.099) | 0.681 (0.136) | 0.157 (0.287) | 0.711 (0.075) | 0.685 (0.045) | 0.254 (0.690) | 0.893 (0.052) | 0.826 (0.029) | 0.454 (1.651) | 0.997 |
| 10-year | 0.713 (0.105) | 0.681 (0.160) | 0.157 (0.292) | 0.718 (0.089) | 0.689 (0.061) | 0.256 (0.682) | 0.902 (0.085) | 0.829 (0.052) | 0.460 (1.643) | 0.997 |
| 50-year | 0.725 (0.118) | 0.693 (0.215) | 0.153 (0.302) | 0.719 (0.109) | 0.694 (0.098) | 0.253 (0.661) | 0.912 (0.154) | 0.835 (0.110) | 0.461 (1.614) | 0.997 |
| 100-year | 0.734 (0.128) | 0.701 (0.251) | 0.152 (0.310) | 0.718 (0.116) | 0.688 (0.117) | 0.257 (0.651) | 0.915 (0.176) | 0.834 (0.133) | 0.468 (1.598) | 0.997 |
| 1000-year | 0.748 (0.159) | 0.714 (0.349) | 0.151 (0.350) | 0.713 (0.129) | 0.686 (0.177) | 0.262 (0.628) | 0.916 (0.231) | 0.831 (0.220) | 0.494 (1.534) | 0.996 |
| **Flow velocity in the $y$ direction** (m/s) | | | | | | | | | | |
| Validation split | 0.736 (0.135) | 0.720 (0.221) | 0.150 (0.313) | 0.721 (0.104) | 0.686 (0.093) | 0.262 (0.667) | 0.918 (0.238) | 0.855 (0.148) | 0.440 (1.668) | 0.997 |
| 2-year | 0.650 (0.087) | 0.647 (0.106) | 0.180 (0.281) | 0.646 (0.060) | 0.639 (0.028) | 0.287 (0.703) | 0.850 (0.034) | 0.830 (0.012) | 0.470 (1.730) | 0.997 |
| 5-year | 0.686 (0.097) | 0.674 (0.139) | 0.165 (0.283) | 0.687 (0.080) | 0.660 (0.049) | 0.271 (0.692) | 0.891 (0.100) | 0.841 (0.044) | 0.449 (1.712) | 0.997 |
| 10-year | 0.695 (0.105) | 0.674 (0.165) | 0.165 (0.288) | 0.693 (0.090) | 0.665 (0.064) | 0.271 (0.685) | 0.909 (0.148) | 0.841 (0.072) | 0.448 (1.697) | 0.997 |
| 50-year | 0.710 (0.133) | 0.680 (0.247) | 0.161 (0.296) | 0.689 (0.109) | 0.664 (0.102) | 0.270 (0.663) | 0.920 (0.240) | 0.846 (0.145) | 0.447 (1.659) | 0.997 |
| 100-year | 0.728 (0.146) | 0.704 (0.286) | 0.156 (0.305) | 0.700 (0.114) | 0.667 (0.120) | 0.266 (0.651) | 0.925 (0.268) | 0.848 (0.177) | 0.448 (1.639) | 0.997 |
| 1000-year | 0.727 (0.166) | 0.710 (0.358) | 0.161 (0.364) | 0.699 (0.138) | 0.657 (0.195) | 0.274 (0.614) | 0.922 (0.321) | 0.841 (0.285) | 0.474 (1.552) | 0.996 |

**Table S6.** Mean and sample standard deviation of the performance of TG-PFT for the water depth on the validation split and the 100-year test set over three trainings with random seeds of 61, 1202, and 2027. Results are computed as in Table 3 of the main text. Table 3 reports the results of the training with random seed 61.

| **Evaluation set** | **RMSE** | **NSE** | **Correlation $\rho$** | **Precision** | **Recall** | **CSI** |
|---|---|---|---|---|---|---|
| Validation split | 0.055 ± 0.001 | 0.976 ± 0.001 | 0.988 ± 0.000 | 0.969 ± 0.001 | 0.931 ± 0.002 | 0.904 ± 0.003 |
| 100-year | 0.063 ± 0.002 | 0.982 ± 0.001 | 0.991 ± 0.000 | 0.969 ± 0.001 | 0.929 ± 0.000 | 0.902 ± 0.001 |

| **Evaluation set** | **Nonflooding** | | | **Slight flooding** | | |
|---|---|---|---|---|---|---|
| | **Precision** | **Recall** | **RMSE** | **Precision** | **Recall** | **RMSE** |
| Validation split | 0.998 ± 0.000 | 0.999 ± 0.000 | 0.017 ± 0.000 | 0.861 ± 0.008 | 0.786 ± 0.008 | 0.141 ± 0.005 |
| 100-year | 0.997 ± 0.000 | 0.999 ± 0.000 | 0.021 ± 0.002 | 0.807 ± 0.001 | 0.737 ± 0.001 | 0.153 ± 0.003 |

| **Evaluation set** | **Severe flooding** | | | **Extreme flooding** | | |
|---|---|---|---|---|---|---|
| | **Precision** | **Recall** | **RMSE** | **Precision** | **Recall** | **RMSE** |
| Validation split | 0.804 ± 0.010 | 0.805 ± 0.012 | 0.213 ± 0.008 | 0.953 ± 0.003 | 0.937 ± 0.004 | 0.424 ± 0.008 |
| 100-year | 0.750 ± 0.001 | 0.760 ± 0.001 | 0.219 ± 0.004 | 0.961 ± 0.001 | 0.930 ± 0.001 | 0.365 ± 0.006 |

**Table S7.** Diagnostics of the flood maps of the 100-year test set at 28 h over the Gisborne catchments and in the valley, floodplain, and urban windows of Figure 5 of the main text. The columns are defined in Text S7.

| **Region** | **Flooded or flowing area (%)** | | | **Mean simulated** | **CSI** | **RMSE** | **RMSE**$^*$ |
|---|---|---|---|---|---|---|---|
| | **Coarse** | **Simulated** | **Predicted** | | | | |
| **Water depth** (m) | | | | | | | |
| Gisborne catchments | 7.7 | 7.9 | 7.6 | 1.72 | 0.928 | 0.069 | 0.244 |
| Valley | 3.7 | 2.3 | 2.2 | 2.47 | 0.875 | 0.092 | 0.592 |
| Floodplain | 16.7 | 41.2 | 38.9 | 1.98 | 0.939 | 0.128 | 0.199 |
| Urban | 33.2 | 39.0 | 37.8 | 1.45 | 0.961 | 0.069 | 0.111 |
| **Flow velocity in the $x$ direction** (m/s) | | | | | | | |
| Gisborne catchments | 3.8 | 5.0 | 4.6 | 0.76 | 0.830 | 0.061 | 0.264 |
| Valley | 1.1 | 2.0 | 1.9 | 1.34 | 0.798 | 0.091 | 0.615 |
| Floodplain | 6.3 | 26.6 | 23.5 | 0.58 | 0.823 | 0.090 | 0.171 |
| Urban | 14.0 | 12.8 | 11.9 | 0.63 | 0.818 | 0.045 | 0.119 |
| **Flow velocity in the $y$ direction** (m/s) | | | | | | | |
| Gisborne catchments | 4.1 | 5.5 | 5.1 | 0.88 | 0.852 | 0.064 | 0.265 |
| Valley | 0.9 | 2.0 | 1.9 | 1.31 | 0.799 | 0.090 | 0.607 |
| Floodplain | 6.4 | 29.8 | 26.8 | 0.85 | 0.861 | 0.096 | 0.174 |
| Urban | 18.4 | 15.6 | 13.7 | 0.69 | 0.829 | 0.050 | 0.122 |

| **Region** | **Squared error (%)** | | | **Within (%)** | | **Bias (%)** | **Sign (%)** | **Flooded or flowing cells (%)** | |
|---|---|---|---|---|---|---|---|---|---|
| | **Both** | **Simulated** | **Predicted** | **0.2** | **0.5** | | | **Edge** | **Near threshold** |
| **Water depth** (m) | | | | | | | | | |
| Gisborne catchments | 81 | 14 | 5 | 79.6 | 95.8 | −4.0 | – | 21.4 | 8.6 |
| Valley | 86 | 11 | 3 | 36.9 | 69.2 | −6.3 | – | 59.4 | 5.5 |
| Floodplain | 96 | 4 | 0 | 75.2 | 97.3 | −6.5 | – | 6.3 | 8.5 |
| Urban | 89 | 9 | 2 | 95.3 | 99.1 | −2.8 | – | 9.4 | 7.0 |
| **Flow velocity in the $x$ direction** (m/s) | | | | | | | | | |
| Gisborne catchments | 54 | 39 | 6 | 79.5 | 94.9 | −5.9 | 99.7 | 30.7 | 18.0 |
| Valley | 70 | 26 | 4 | 42.5 | 76.0 | −8.0 | 97.9 | 63.7 | 8.9 |
| Floodplain | 44 | 51 | 4 | 85.8 | 97.6 | −7.7 | 99.8 | 12.1 | 19.5 |
| Urban | 60 | 27 | 6 | 92.7 | 99.2 | −4.6 | 99.9 | 17.6 | 31.9 |
| **Flow velocity in the $y$ direction** (m/s) | | | | | | | | | |
| Gisborne catchments | 58 | 36 | 6 | 79.0 | 94.9 | −6.5 | 99.8 | 26.7 | 15.8 |
| Valley | 69 | 27 | 4 | 43.6 | 75.1 | −9.5 | 97.6 | 64.8 | 9.2 |
| Floodplain | 63 | 33 | 3 | 84.7 | 98.0 | −8.4 | 99.9 | 9.2 | 15.2 |
| Urban | 65 | 26 | 4 | 92.5 | 99.2 | −6.2 | 100.0 | 14.1 | 34.6 |

**Table S8.** As Table 4 of the main text, but on the validation split.

| **Model** | **RMSE** | **NSE** | **Correlation $\rho$** | **Precision** | **Recall** | **CSI** |
|---|---|---|---|---|---|---|
| TG-PFT (ours) | **0.054** | **0.977** | **0.988** | **0.970** | **0.933** | **0.907** |
| Bicubic interpolation | *0.411* | *−0.344* | *0.348* | *0.396* | *0.555* | *0.301* |
| UNet, $L_2$ | 0.080 | 0.950 | 0.975 | 0.859 | 0.911 | 0.793 |
| UNet, our loss | 0.082 | 0.947 | 0.973 | 0.946 | 0.892 | 0.849 |
| SwinFlood, $L_2$ | 0.088 | 0.939 | 0.969 | 0.829 | 0.910 | 0.766 |
| SwinFlood, our loss | 0.098 | 0.924 | 0.961 | 0.874 | 0.875 | 0.777 |
| RSwinUNet, $L_1$ | 0.135 | 0.854 | 0.925 | 0.909 | 0.794 | 0.736 |
| RSwinUNet, our loss | 0.130 | 0.866 | 0.931 | 0.905 | 0.823 | 0.758 |

| **Model** | **Slight flooding** | | | **Severe flooding** | | | **Extreme flooding** | | |
|---|---|---|---|---|---|---|---|---|---|
| | **Precision** | **Recall** | **RMSE** | **Precision** | **Recall** | **RMSE** | **Precision** | **Recall** | **RMSE** |
| TG-PFT (ours) | **0.870** | **0.795** | **0.135** | **0.815** | **0.819** | **0.205** | **0.957** | **0.940** | **0.417** |
| Bicubic interpolation | *0.149* | *0.275* | *0.803* | *0.123* | *0.177* | *1.021* | *0.354* | *0.346* | *2.480* |
| UNet, $L_2$ | 0.580 | 0.692 | 0.176 | 0.644 | 0.674 | 0.270 | 0.928 | 0.877 | 0.632 |
| UNet, our loss | 0.767 | 0.690 | 0.187 | 0.705 | 0.704 | 0.291 | 0.930 | 0.887 | 0.657 |
| SwinFlood, $L_2$ | 0.543 | 0.681 | 0.187 | 0.588 | 0.700 | 0.260 | 0.938 | 0.850 | 0.703 |
| SwinFlood, our loss | 0.594 | 0.678 | 0.179 | 0.639 | 0.658 | 0.306 | 0.944 | 0.811 | 0.805 |
| RSwinUNet, $L_1$ | 0.654 | 0.542 | 0.268 | 0.587 | 0.541 | 0.443 | 0.883 | 0.784 | 1.108 |
| RSwinUNet, our loss | 0.642 | 0.576 | 0.265 | 0.593 | 0.559 | 0.433 | 0.883 | 0.799 | 1.054 |

**Table S9.** As Table 5 of the main text, with the three models also trained with our loss and with the results at the three flooding severity levels. Results at the flooding severity levels are computed as in the middle and lower parts of Table 3 of the main text.

| Model | RMSE | NSE | Correlation $\rho$ | Precision | Recall | CSI |
|---|---|---|---|---|---|---|
| **Water depth** (m) | | | | | | |
| TG-PFT (ours) | **0.154** | **0.804** | **0.905** | **0.857** | **0.878** | **0.766** |
| Bicubic interpolation | *0.619* | *−2.191* | *0.227* | *0.309* | *0.595* | *0.255* |
| UNet, $L_2$ | 0.168 | 0.765 | 0.887 | 0.773 | <u>0.872</u> | 0.694 |
| UNet, our loss | <u>0.163</u> | <u>0.780</u> | <u>0.894</u> | <u>0.836</u> | 0.859 | <u>0.735</u> |
| SwinFlood, $L_2$ | 0.174 | 0.747 | 0.879 | 0.736 | <u>0.872</u> | 0.665 |
| SwinFlood, our loss | 0.179 | 0.733 | 0.869 | 0.774 | 0.841 | 0.675 |
| RSwinUNet, $L_1$ | 0.238 | 0.527 | 0.798 | 0.752 | 0.784 | 0.623 |
| RSwinUNet, our loss | 0.234 | 0.546 | 0.808 | 0.748 | 0.806 | 0.634 |
| **Flow velocity in the $x$ direction** (m/s) | | | | | | |
| TG-PFT (ours) | **0.059** | **0.719** | **0.858** | **0.742** | **0.783** | **0.615** |
| Bicubic interpolation | *0.196* | *−2.163* | *0.114* | *0.165* | *0.337* | *0.124* |
| **Flow velocity in the $y$ direction** (m/s) | | | | | | |
| TG-PFT (ours) | **0.070** | **0.684** | **0.844** | **0.721** | **0.783** | **0.602** |
| Bicubic interpolation | *0.195* | *−1.434* | *0.144* | *0.182* | *0.357* | *0.137* |

| Model | Slight flooding | | | Severe flooding | | | Extreme flooding | | |
|---|---|---|---|---|---|---|---|---|---|
| | **Precision** | **Recall** | **RMSE** | **Precision** | **Recall** | **RMSE** | **Precision** | **Recall** | **RMSE** |
| **Water depth** (m) | | | | | | | | | |
| TG-PFT (ours) | **0.568** | **0.569** | **0.413** | **0.455** | **0.510** | **0.616** | **0.803** | **0.802** | **1.056** |
| Bicubic interpolation | *0.111* | *0.253* | *1.248* | *0.103* | *0.206* | *1.470* | *0.204* | *0.331* | *2.482* |
| UNet, $L_2$ | 0.409 | <u>0.520</u> | 0.451 | 0.380 | 0.454 | 0.666 | 0.776 | 0.770 | 1.149 |
| UNet, our loss | <u>0.521</u> | 0.517 | <u>0.437</u> | <u>0.417</u> | <u>0.478</u> | <u>0.643</u> | 0.784 | <u>0.784</u> | <u>1.122</u> |
| SwinFlood, $L_2$ | 0.358 | 0.510 | 0.453 | 0.346 | 0.462 | 0.654 | 0.785 | 0.737 | 1.229 |
| SwinFlood, our loss | 0.394 | 0.506 | 0.450 | 0.372 | 0.441 | 0.673 | <u>0.791</u> | 0.705 | 1.280 |
| RSwinUNet, $L_1$ | 0.402 | 0.393 | 0.666 | 0.323 | 0.356 | 0.952 | 0.662 | 0.705 | 1.559 |
| RSwinUNet, our loss | 0.397 | 0.422 | 0.664 | 0.326 | 0.361 | 0.948 | 0.668 | 0.717 | 1.517 |

| Model | Slow flow | | | Moderate flow | | | Fast flow | | |
|---|---|---|---|---|---|---|---|---|---|
| | **Precision** | **Recall** | **RMSE** | **Precision** | **Recall** | **RMSE** | **Precision** | **Recall** | **RMSE** |
| **Flow velocity in the $x$ direction** (m/s) | | | | | | | | | |
| TG-PFT (ours) | **0.494** | **0.521** | **0.274** | **0.450** | **0.489** | **0.437** | **0.701** | **0.713** | **0.698** |
| Bicubic interpolation | *0.079* | *0.213* | *0.315* | *0.085* | *0.124* | *0.649* | *0.082* | *0.104* | *1.617* |
| **Flow velocity in the $y$ direction** (m/s) | | | | | | | | | |
| TG-PFT (ours) | **0.465** | **0.509** | **0.307** | **0.408** | **0.452** | **0.502** | **0.684** | **0.720** | **0.749** |
| Bicubic interpolation | *0.085* | *0.232* | *0.311* | *0.092* | *0.136* | *0.646* | *0.122* | *0.129* | *1.664* |

**Table S10.** As Table 6 of the main text, but on the validation split.

| **Configuration** | **RMSE** | **NSE** | **Correlation $\rho$** | **Precision** | **Recall** | **CSI** |
|---|---|---|---|---|---|---|
| TG-PFT (full) | **0.054** | **0.977** | **0.988** | **0.970** | **0.933** | **0.907** |
| **Architecture** | | | | | | |
| PFT | 0.081 | 0.947 | 0.973 | 0.934 | 0.892 | 0.839 |
| w/o PFT blocks | *0.122* | *0.881* | *0.939* | *0.916* | *0.835* | *0.776* |
| w/o multi-scale guidance | 0.071 | 0.960 | 0.980 | 0.953 | 0.906 | 0.867 |
| w/o residual connection | 0.067 | 0.964 | 0.982 | $\underline{0.961}$ | 0.913 | $\underline{0.881}$ |
| w/o AOI gate | $\underline{0.066}$ | $\underline{0.966}$ | $\underline{0.983}$ | 0.959 | $\underline{0.915}$ | $\underline{0.881}$ |
| **Loss function and sampling** | | | | | | |
| w/o classification term | 0.073 | 0.957 | 0.979 | 0.959 | 0.897 | 0.864 |
| w/o balanced sampling | 0.073 | 0.957 | 0.978 | 0.954 | 0.898 | 0.860 |

| **Configuration** | **Slight flooding** | | | **Severe flooding** | | | **Extreme flooding** | | |
|---|---|---|---|---|---|---|---|---|---|
| | **Precision** | **Recall** | **RMSE** | **Precision** | **Recall** | **RMSE** | **Precision** | **Recall** | **RMSE** |
| TG-PFT (full) | **0.870** | **0.795** | **0.135** | **0.815** | **0.819** | **0.205** | **0.957** | **0.940** | **0.417** |
| **Architecture** | | | | | | | | | |
| PFT | 0.726 | 0.678 | 0.192 | 0.663 | 0.689 | 0.295 | 0.931 | 0.865 | 0.653 |
| w/o PFT blocks | *0.671* | *0.590* | *0.243* | *0.597* | *0.582* | *0.400* | *0.890* | *0.810* | *1.001* |
| w/o multi-scale guidance | 0.791 | 0.720 | 0.176 | 0.726 | 0.725 | 0.272 | 0.936 | 0.900 | 0.560 |
| w/o residual connection | $\underline{0.829}$ | 0.746 | 0.163 | $\underline{0.763}$ | $\underline{0.763}$ | $\underline{0.253}$ | $\underline{0.943}$ | 0.915 | 0.529 |
| w/o AOI gate | 0.821 | $\underline{0.747}$ | $\underline{0.161}$ | 0.762 | 0.758 | $\underline{0.253}$ | 0.942 | $\underline{0.917}$ | $\underline{0.515}$ |
| **Loss function and sampling** | | | | | | | | | |
| w/o classification term | 0.816 | 0.718 | 0.171 | 0.754 | 0.740 | 0.272 | 0.940 | 0.904 | 0.581 |
| w/o balanced sampling | 0.786 | 0.697 | 0.180 | 0.714 | 0.709 | 0.280 | 0.932 | 0.900 | 0.574 |

**Table S11.** Performance of TG-PFT at each flooding severity level (upper part) and its computational cost (lower part) at the downscaling factors of 2, 4, 8, and 16 for the water depth on the 100-year test set. The upper part is computed as in the middle part of Table 3 and the lower part as in Table 8 of the main text, and the brackets give the resolution of the coarse grid.

| **Downscaling factor** | **Slight flooding** | | | **Severe flooding** | | | **Extreme flooding** | | |
|---|---|---|---|---|---|---|---|---|---|
| | **Precision** | **Recall** | **RMSE** | **Precision** | **Recall** | **RMSE** | **Precision** | **Recall** | **RMSE** |
| $s = 2$ (16 m) | 0.793 | 0.722 | 0.159 | 0.730 | 0.746 | 0.252 | 0.948 | 0.927 | 0.454 |
| $s = 4$ (32 m) | 0.799 | 0.719 | 0.161 | 0.751 | 0.750 | 0.246 | 0.958 | 0.924 | 0.450 |
| $s = 8$ (64 m) | 0.808 | 0.738 | 0.151 | 0.751 | 0.759 | 0.217 | 0.963 | 0.929 | 0.362 |
| $s = 16$ (128 m) | 0.837 | 0.774 | 0.133 | 0.786 | 0.790 | 0.189 | 0.965 | 0.943 | 0.299 |

| **Downscaling factor** | **Parameters (M)** | **MACs (T)** | **Inference (s)** | **Coarse grid (s)** | **Total (s)** | **Speed-up** |
|---|---|---|---|---|---|---|
| $s = 2$ (16 m) | 2.523 | 1679 | 3116.7 | 24,315 | 27,432 | 2.78 |
| $s = 4$ (32 m) | 2.864 | 788 | 845.2 | 4,701 | 5,546 | 13.75 |
| $s = 8$ (64 m) | 3.270 | 611 | 265.1 | 1,330 | 1,595 | 47.79 |
| $s = 16$ (128 m) | 3.533 | 601 | 102.5 | 424 | 527 | 144.79 |
| Fine-grid simulation | – | – | – | – | 76,234 | 1.00 |

**Table S12.** Comparison of the coarse-grid flood maps with the simulated fine-grid flood map for the water depth on the 100-year test set. In the upper part, the coarse-grid flood map at each downscaling factor is compared with the simulated fine-grid flood map aggregated to the same grid, in which each coarse cell takes the mean water depth of its 8 m cells. A coarse cell is counted as inside the AOI when at least half of its 8 m cells lie within it. Simulated and aggregated are the mean water depths of the two flood maps over the coarse cells inside the AOI, and the flooded-cell ratio is the number of flooded cells in the coarse-grid flood map divided by that in the aggregated flood map. In the lower part, resolution only is the aggregated flood map copied back to its 8 m cells, and bicubic and TG-PFT are the values in Table 7 of the main text, all compared with the simulated fine-grid flood map over the cells inside the AOI.

| Downscaling factor | Precision | Recall | CSI | RMSE (m) | Mean depth on the coarse grid (m) | | Flooded-cell ratio |
|---|---|---|---|---|---|---|---|
| | | | | | **Simulated** | **Aggregated** | |
| $s = 2$ (16 m) | 0.891 | 0.848 | 0.768 | 0.141 | 0.0662 | 0.0658 | 0.952 |
| $s = 4$ (32 m) | 0.843 | 0.718 | 0.633 | 0.335 | 0.0708 | 0.0658 | 0.851 |
| $s = 8$ (64 m) | 0.717 | 0.521 | 0.432 | 0.590 | 0.0774 | 0.0658 | 0.726 |
| $s = 16$ (128 m) | 0.417 | 0.451 | 0.277 | 0.677 | 0.1085 | 0.0658 | 1.081 |

| Downscaling factor | RMSE (m) | | | CSI | | |
|---|---|---|---|---|---|---|
| | **Resolution only** | **Bicubic** | **TG-PFT** | **Resolution only** | **Bicubic** | **TG-PFT** |
| $s = 2$ (16 m) | 0.100 | 0.157 | 0.074 | 0.847 | 0.717 | 0.898 |
| $s = 4$ (32 m) | 0.159 | 0.346 | 0.074 | 0.702 | 0.554 | 0.890 |
| $s = 8$ (64 m) | 0.221 | 0.590 | 0.062 | 0.566 | 0.337 | 0.903 |
| $s = 16$ (128 m) | 0.280 | 0.671 | 0.053 | 0.466 | 0.158 | 0.917 |



\end{document}